%% file: main.tex
\pdfoutput=1
\documentclass[10pt]{article}
\usepackage{impeccable-mono}
\input{preamble}
\input{macros}
\input{theorems}

\shorttitle{Duo-NTK: Dual-Regime Composable NTK Memory}

\editorialkicker
  {Research Monograph}
  {Long-Context Transformers \& Kernel Memory}
  {PREPRINT\eddot DECEMBER 2026}

\editorialtitle
  {Beyond the Smoothness--Recall Paradox}
  {Dual-Regime Composable NTK Memory for Long-Context Transformers}

\newcommand{\authorcard}[3]{%
  \begin{minipage}[t]{0.305\textwidth}\raggedright
    {\sffamily\bfseries\fontsize{9.8}{12.0}\selectfont\color{edInk}#1\par}%
    \vspace{1.2pt}%
    {\sffamily\fontsize{8.0}{10.2}\selectfont\color{edMuted}#2\par}%
    \vspace{0.8pt}%
    {\fontsize{7.6}{9.8}\selectfont\href{mailto:#3}{\texttt{\color{edPrimary}#3}}\par}%
  \end{minipage}%
}

\editorialauthors{%
  \begin{tabular*}{\textwidth}{@{\extracolsep{\fill}}@{}lll@{}}
    \authorcard{Xiaoyu Li}{University of New South Wales}{xiaoyu.li2@unsw.edu.au} &
    \authorcard{Chiwun Yang}{City University of Hong Kong}{christiannyang37@gmail.com} &
    \authorcard{Penghao Jiang}{University of New South Wales}{penghao.jiang@unsw.edu.au} \\[9pt]
    \authorcard{Zheng Gao}{University of New South Wales}{zheng.gao1@unsw.edu.au} &
    \authorcard{Jiaojiao Jiang}{University of New South Wales}{jiaojiao.jiang@unsw.edu.au} &
    \begin{minipage}[t]{0.305\textwidth}\mbox{}\end{minipage}
  \end{tabular*}%
}{}

\editorialkeywords{Long-Context Transformers\eddot KV Cache Compression\eddot Neural Tangent Kernel\eddot Head Specialization\eddot Rotary Position Embeddings}

\begin{document}

\makeeditorialfront{%
  \textbf{\color{edInk}Regime}\\
  {\color{edMuted}Training-free, closed-form\\FlashAttention LSE monoid}\\[5.5pt]
  \textbf{\color{edInk}Backbones}\\
  {\color{edMuted}Qwen2.5 (1.5B, 7B-Inst)\\Llama-3.1 (8B-Inst)}\\[5.5pt]
  \textbf{\color{edInk}Evaluation}\\
  {\color{edMuted}LongBench, RULER 4K--16K\\12 Baselines (2023--2026)}\\[5.5pt]
  \textbf{\color{edInk}Key Gain ($8.0\times$)}\\
  {\color{edSage}\textbf{\#1}} {\color{edMuted}LongBench (32.45 / 34.99)}\\
  {\color{edSage}\textbf{2.6--9.0$\times$}} {\color{edMuted}fewer active slots}
}{\input{sections/0_abstract}}

\clearpage
\input{sections/1_intro}
\input{sections/2_prelim}
\input{sections/3_theory_method}
\input{sections/4_experiments}
\input{sections/5_results}
\input{sections/6_discussion}
\input{sections/7_limitations}

\bibliographystyle{acl_natbib}
\bibliography{references}

\clearpage
\appendix
\crefalias{section}{appendix}
\input{sections/9_appendix}

\end{document}

%% file: preamble.tex
\usepackage[round]{natbib}
\usepackage{graphicx}
\graphicspath{{figures/}}
\usepackage{multirow}
\usepackage{colortbl}
\usepackage{array}
\usepackage{float}
\usepackage{placeins}
\usepackage{tikz}
\usetikzlibrary{arrows.meta,positioning,calc,fit,backgrounds}
\usepackage{algorithm}
\usepackage[noend]{algpseudocode}
\usepackage{url}
\usepackage{hyperref}
\hypersetup{
  pdftitle={Beyond the Smoothness-Recall Paradox: Dual-Regime Composable NTK Memory for Long-Context Transformers},
  pdfauthor={Xiaoyu Li, Chiwun Yang, Penghao Jiang, Zheng Gao, Jiaojiao Jiang},
  colorlinks=true,
  linkcolor=edPrimary,
  citecolor=edPrimary,
  urlcolor=edPrimary,
  pdfborder={0 0 0}
}
\usepackage[capitalize,noabbrev]{cleveref}
\crefname{appendix}{Appendix}{Appendices}
\Crefname{appendix}{Appendix}{Appendices}

\algrenewcommand\algorithmicrequire{\textbf{Input:}}
\algrenewcommand\algorithmicensure{\textbf{Output:}}
\makeatletter
\renewcommand{\theHALG@line}{\thealgorithm.\arabic{ALG@line}}
\makeatother

%% file: macros.tex
\newcommand{\R}{\mathbb{R}}
\newcommand{\Cbb}{\mathbb{C}}
\newcommand{\E}{\mathbb{E}}

\newcommand{\Var}{\operatorname{Var}}

\newcommand{\tr}{\operatorname{tr}}
\newcommand{\rank}{\operatorname{rank}}

\newcommand{\LSE}{\operatorname{LSE}}
\newcommand{\Softmax}{\operatorname{Softmax}}
\newcommand{\Attn}{\operatorname{Attn}}

\newcommand{\Topk}{\operatorname{Top-\mathit{k}}}
\newcommand{\duontk}{\textup{\textsc{Duo-NTK}}}
\newcommand{\ntkattn}{\textup{\textsc{NTK-Attention}}}
\newcommand{\Deff}{D_{\mathrm{eff}}}
\newcommand{\Hret}{\mathcal{H}_{\mathrm{ret}}}
\newcommand{\Hstr}{\mathcal{H}_{\mathrm{str}}}
\newcommand{\rret}{\rho_{\mathrm{ret}}}
\newcommand{\Vmax}{V_{\max}}
\newcommand{\norm}[1]{\left\lVert #1 \right\rVert}
\newcommand{\abs}[1]{\left\lvert #1 \right\rvert}
\newcommand{\ip}[2]{\left\langle #1, #2 \right\rangle}

%% file: theorems.tex
\theoremstyle{impeccablethm}
\newtheorem{theorem}{Theorem}[section]

\newtheorem{proposition}[theorem]{Proposition}
\newtheorem{lemma}[theorem]{Lemma}

\impeccablethmbox{theorem}
\impeccablethmbox{proposition}
\impeccablethmbox{lemma}
\impeccablethmbox{corollary}

\theoremstyle{definition}

\newtheorem{problem}[theorem]{Open Problem}
\impeccablethmbox{problem}

\theoremstyle{remark}

\crefname{theorem}{Theorem}{Theorems}          \Crefname{theorem}{Theorem}{Theorems}
\crefname{proposition}{Proposition}{Propositions}
\Crefname{proposition}{Proposition}{Propositions}
\crefname{lemma}{Lemma}{Lemmas}                \Crefname{lemma}{Lemma}{Lemmas}
\crefname{corollary}{Corollary}{Corollaries}   \Crefname{corollary}{Corollary}{Corollaries}
\crefname{conjecture}{Conjecture}{Conjectures} \Crefname{conjecture}{Conjecture}{Conjectures}
\crefname{fact}{Fact}{Facts}                   \Crefname{fact}{Fact}{Facts}
\crefname{definition}{Definition}{Definitions} \Crefname{definition}{Definition}{Definitions}
\crefname{assumption}{Assumption}{Assumptions} \Crefname{assumption}{Assumption}{Assumptions}
\crefname{example}{Example}{Examples}          \Crefname{example}{Example}{Examples}
\crefname{problem}{Problem}{Problems}          \Crefname{problem}{Problem}{Problems}
\crefname{remark}{Remark}{Remarks}             \Crefname{remark}{Remark}{Remarks}
\crefname{claim}{Claim}{Claims}                \Crefname{claim}{Claim}{Claims}
\crefname{algorithm}{Algorithm}{Algorithms}    \Crefname{algorithm}{Algorithm}{Algorithms}

%% file: sections/0_abstract.tex
Compressing long prefix key-value (KV) caches into compact parametric operators promises $\mathcal{O}(1)$-memory inference, as recently formulated by \ntkattn{} \citep{liang2025infinite}. However, scaling static Neural Tangent Kernel (NTK) prefix operators to factual retrieval and multi-hop reasoning exposes a fundamental \emph{Smoothness--Recall Paradox}: a rank-$\Deff$ static operator achieves $1 - \mathcal{O}(1/M)$ output cosine similarity on diffuse queries as prefix length $M$ grows, yet incurs an irreducible $\Omega((1 - \Deff/M)\Var(V))$ mean-squared error on sharp verbatim lookup, collapsing passkey recall to $0\%$. Further, under Rotary Position Embeddings (RoPE), token pooling fails to commute with $SO(2)^{d/2}$ rotations ($[\operatorname{Avg}_m, \mathcal{R}_\tau] \neq 0$), inducing query-position covariate shift and high-frequency Dirichlet kernel cancellation across pooled keys.

We resolve these pathologies by deriving \duontk{}, a training-free, closed-form \emph{dual-regime composable memory} architecture over the exact partitioned Log-Sum-Exp (LSE) monoid that admits six major KV compression paradigms as boundary degenerations. Minimizing post-prefix attention reconstruction risk under a fixed memory budget bifurcates heads by spectral concentration: diffuse \emph{streaming heads} ($\approx 65\%$ of KV heads) are compiled into zero-KV-slot batched Cholesky NTK operators governed by closed-form holdout Wiener shrinkage at post-prefix Target-RoPE positions, freeing budget to concentrate un-averaged ridge-leverage span anchors with $\Topk$ chunk LSE routing onto sparse \emph{retrieval heads} ($\approx 35\%$). Theoretically, we prove a chunk-count-independent dual-regime partitioned error bound alongside closed-form Wiener shrinkage optimality. Across \textsc{Qwen2.5} (1.5B, 7B) and \textsc{Llama-3.1-8B} on \textsc{LongBench} and \textsc{RULER} (4K--16K) against twelve compressed baselines (2023--2026, including \textsc{DuoAttention}, \textsc{CapKV} ICML'26, \textsc{CriticalKV} ICML'26, and \textsc{GRKV} EMNLP'26), \duontk{} ($8.0\times$) ranks first on 5-task \textsc{LongBench} macro-average across both backbones ($32.45$ on \textsc{Qwen2.5-7B} and $34.99$ on \textsc{Llama-3.1-8B}, surpassing 2026 baselines by $+7.03$ to $+8.91$ points), while closed-form holdout Wiener shrinkage reaches $75.0\%$--$90.0\%$ 16K \textsc{RULER} recall ($100\%$ single-needle accuracy) on \textsc{Llama-3.1-8B} at $3.6\times$--$9.0\times$ fewer active decode slots than unrouted $8.0\times$ caches ($71.6\times$ lower HBM traffic than Full KV) and eliminates linear multi-document latency growth.

%% file: sections/1_intro.tex
\section{Introduction}\label{sec:intro}

Long-context Large Language Models (LLMs) increasingly operate over persistent knowledge corpora, multi-document repositories, and extended system prefixes \citep{bai2024longbench,hsieh2024ruler,yang2024qwen2,dubey2024llama}. Yet materializing full token-level Key-Value (KV) caches scales linearly in both memory footprint and per-token HBM decoding traffic $\mathcal{O}(M d)$ with prefix length $M$. Existing remedies fall into two broad paradigms with complementary structural bottlenecks. \emph{Token-eviction and merging} methods—ranging from \textsc{StreamingLLM} \citep{xiao2024efficient}, $\mathrm{H_2O}$ \citep{zhang2023h2o}, \textsc{CaM} \citep{zhang2024cam}, \textsc{SnapKV} \citep{li2024snapkv}, \textsc{PyramidKV} \citep{cai2024pyramidkv}, \textsc{Ada-KV} \citep{feng2024adakv}, and \textsc{DuoAttention} \citep{xiao2025duoattention} to recent 2026 formulations \textsc{CapKV} \citep{yang2026capkv}, \textsc{CriticalKV} \citep{feng2026criticalkv}, and global ridge-merged \textsc{GRKV} \citep{peng2026grkv}—prune or merge explicit KV slots offline; however, unrouted explicit caches still scale active decode slots linearly $\mathcal{O}(M)$ across long corpora or $K$ mounted modules, while local observation-window selection misses facts that only become salient for unforeseen downstream queries. Conversely, \emph{parametric KV compression}—either via gradient-based synthetic self-study (\textsc{Cartridges}; \citealp{eyuboglu2025cartridges}) or closed-form kernel linearization (\ntkattn{}; \citealp{liang2025infinite})—replaces variable-length prefixes with fixed-size operator parameters.

\begin{figure*}[t]
    \centering
    \includegraphics[width=0.98\textwidth]{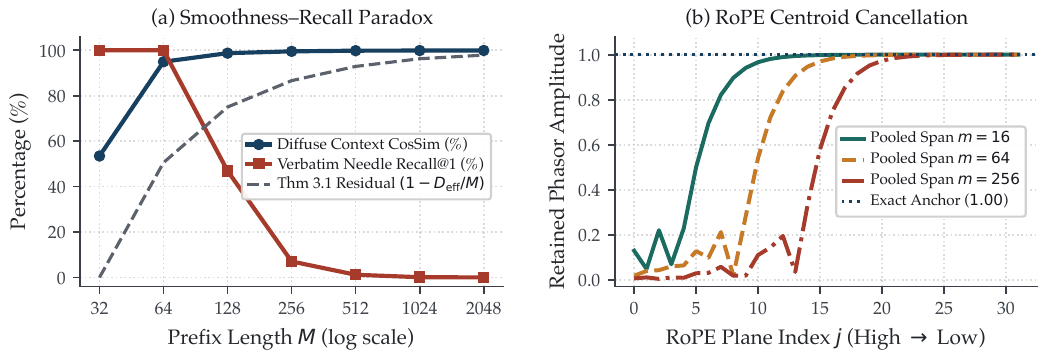}
    \caption{\textbf{Theoretical and mechanistic failure modes of static NTK prefix compression.} \textbf{(a) Smoothness--Recall Paradox (\Cref{thm:paradox}):} As prefix length $M$ increases for a fixed rank-$\Deff$ static NTK operator ($\Deff=32$), output cosine similarity on diffuse queries approaches $1.0$ ($0.9992$ at $M=2048$), masking an irreducible subspace projection loss that drives verbatim needle MSE onto $(1 - \Deff/M)\Var(V)$ and collapses Top-1 recall to $0.0\%$. \textbf{(b) RoPE Centroid Dirichlet Cancellation (\Cref{prop:rope}):} Pooling post-RoPE keys across span $m$ attenuates high-frequency rotary planes by $\abs{\sin(m\omega_j/2)/(m\sin(\omega_j/2))}$, destroying $>98\%$ of high-frequency key energy by $m=256$ and inflating partition log-mass error.}
    \label{fig:paradox_rope}
\end{figure*}

In particular, \citet{liang2025infinite} recently connected continuous prefix-tuning \citep{li2021prefix} to infinite-width Neural Tangent Kernel (NTK; \citealp{jacot2018neural}) regression, deriving \ntkattn{} to compress long prefixes into a single static operator $(Z, \bar{k}, b)$ in $\mathcal{O}(d^2)$ space without gradient training. Despite this $\mathcal{O}(d^2)$ footprint, deploying static NTK prefix operators on modern RoPE-based instruction-tuned LLMs exposes three mathematical obstacles:

\begin{enumerate}
    \item \textbf{The Smoothness--Recall Paradox (\Cref{fig:paradox_rope}a):} A single rank-$\Deff$ NTK operator attains high global output cosine similarity ($0.874$ across all $28$ layers of \textsc{Qwen2.5-1.5B} at $17\times$ compression, and $0.9992$ at $M=2048$ in synthetic scaling), creating an illusion of faithful reconstruction. Yet its verbatim passkey accuracy is \textbf{$0.0\%$}, and its \textsc{LongBench} Qasper F1 drops from $42.60$ to $6.25$ on \textsc{Qwen2.5-7B}. We prove (\Cref{thm:paradox}) that low-rank feature operators act as spectral low-pass filters: diffuse attention averages $\mathcal{O}(M)$ tokens toward the global value mean $\bar{v}$ within the operator span, whereas sharp needle retrieval requires reconstructing $M$ nearly orthogonal value vectors, incurring at least $(1 - \Deff/(M-1))\Var_{\mathrm{cent}}(V)$ MSE.
    \item \textbf{RoPE Non-Commutativity \& Dirichlet Cancellation (\Cref{fig:paradox_rope}b):} Modern Transformers apply Rotary Position Embeddings (RoPE; \citealp{su2024roformer}), whose $SO(2)^{d/2}$ position group action fails to commute with token pooling ($[\operatorname{Avg}_m, \mathcal{R}_\tau] \neq 0$). Fitting chunk operators on intra-document query states calibrates them to historical relative phases rather than downstream user queries at $t \ge M$, while post-RoPE key centroids multiply frequency $\omega_j$ by the discrete Dirichlet kernel $\abs{\frac{\sin(m\omega_j/2)}{m\sin(\omega_j/2)}}$ (\Cref{prop:rope}), attenuating $>98\%$ of high-frequency key norm at span $m=256$ and biasing Log-Sum-Exp ($\LSE$) routing masses downward.
    \item \textbf{Bimodal Head Mismatch \& Out-of-Sample Variance:} Prior parametric caches treat all KV heads identically. Yet only $\approx 30\%$--$35\%$ of KV heads act as sparse \emph{retrieval heads} performing verbatim copying, whereas $\approx 65\%$--$70\%$ act as diffuse \emph{streaming heads} \citep{xiao2025duoattention,wu2025retrieval}. Spending explicit KV slots on streaming heads wastes up to $3\times$ the retrieval budget, while applying unshrunk linear NTK operators to low-signal heads injects out-of-sample estimation noise exceeding explained signal (\Cref{prop:wiener}).
\end{enumerate}

To resolve all three pathologies without gradient training or custom CUDA kernels, we derive \textbf{\duontk{}} (\emph{Head-Specialized Dual-Regime Composable NTK Memory}) from a unified post-prefix attention risk objective over the exact partitioned Log-Sum-Exp monoid \citep{dao2022flashattention}. \duontk{} decomposes a long corpus into modular chunks and bifurcates heads according to their spectral regime: diffuse streaming heads $\Hstr$ are compiled via batched Cholesky ridge regression at \emph{Target-RoPE} post-prefix query positions into zero-KV-slot operators governed by closed-form out-of-sample Wiener shrinkage, whereas sparse retrieval heads $\Hret$ receive $2.86\times$ concentrated un-averaged span anchors selected via defensive Nyström ridge-leverage salience and gated by $\Topk$ chunk $\LSE$ routing at decode time. Furthermore, our operator formulation admits exact backward degeneration to six major training-free compression families—including \ntkattn{}, \textsc{StreamingLLM}, \textsc{SnapKV}, \textsc{DuoAttention}, \textsc{CapKV}, and \textsc{GRKV}—at boundary hyperparameter limits.

\paragraph{Contributions.}
(1) \textbf{Pathology Lower Bounds for Static \& Pooled Prefix Memory:} We prove the \emph{Smoothness--Recall Paradox} (\Cref{thm:paradox}) and \emph{RoPE Non-Commutativity / Dirichlet Attenuation} (\Cref{prop:rope}), establishing why static rank-$\Deff$ NTK operators and post-RoPE key centroids fail on exact retrieval.
(2) \textbf{Unified Variational Operator, Exact Degeneration, \& Non-Accumulating Bound:} We formulate \duontk{} over the partitioned $\LSE$ monoid, show that six representative KV memory paradigms emerge as boundary degenerations (\Cref{tab:unified_degeneration}), and prove both a chunk-count-independent \emph{Dual-Regime Partitioned Error Bound} (\Cref{thm:bound}) and \emph{Closed-Form Wiener Streaming Optimality} (\Cref{prop:wiener}).
(3) \textbf{Controlled Same-Budget Empirical Verification:} Across \textsc{Qwen2.5-1.5B}, \textsc{Qwen2.5-7B-Instruct}, and \textsc{Llama-3.1-8B-Instruct} on \textsc{LongBench} and \textsc{RULER} ($4\text{K}$--$16\text{K}$) against twelve training-free baselines (2023--2026, including \textsc{DuoAttention}, \textsc{CapKV} ICML'26, \textsc{CriticalKV} ICML'26, and \textsc{GRKV} EMNLP'26), \duontk{} ($8.0\times$) ranks first on 5-task \textsc{LongBench} macro-average across both backbones while reducing active decode KV slots by $2.6\times$--$9.0\times$ relative to unrouted $8.0\times$ caches ($20.8\times$--$71.6\times$ vs.\ Full KV) and achieving $\mathcal{O}(1)$ active HBM scaling across $K=64$ mounted modules.

%% file: sections/2_prelim.tex
\section{Unified Operator View \& Exact LSE Partitioning}\label{sec:prelim}

\paragraph{Grouped-Query Attention with RoPE.}
Consider an autoregressive Transformer with $L$ layers, $H_q$ query heads, and $H_{\mathrm{kv}}$ key-value heads ($G = H_q / H_{\mathrm{kv}}$ query heads per GQA group; \citealp{yang2024qwen2,dubey2024llama}), with head dimension $d$. At a given layer and head, let a persistent prefix occupy token indices $\mathcal{I}_{\mathrm{pre}} = \{0, \dots, M-1\}$, followed by downstream user query and generated tokens at positions $t \ge M$. Under Rotary Position Embeddings (RoPE; \citealp{su2024roformer}), a pre-RoPE query $\tilde{q}_t \in \R^d$ at position $t$ and pre-RoPE key $\tilde{k}_\tau \in \R^d$ at position $\tau$ transform under orthogonal block-diagonal $SO(2)^{d/2}$ rotations $\mathcal{R}_t = \bigoplus_{j=0}^{d/2-1} R(t\omega_j)$ with frequencies $\omega_j = \theta_{\mathrm{base}}^{-2j/d}$:
\begin{equation}\label{eq:rope_ip}
    q_t = \mathcal{R}_t \tilde{q}_t, \qquad k_\tau = \mathcal{R}_\tau \tilde{k}_\tau, \qquad \ip{q_t}{k_\tau} = \tilde{q}_t^\top \mathcal{R}_{\tau - t} \tilde{k}_\tau.
\end{equation}
Given full keys $K \in \R^{N \times d}$ and values $V \in \R^{N \times d}$ over $\mathcal{I}_{\mathrm{all}} = \mathcal{I}_{\mathrm{pre}} \cup \mathcal{I}_{\mathrm{live}}$ ($N = \abs{\mathcal{I}_{\mathrm{all}}}$), exact scaled dot-product attention for query $q \in \R^d$ computes
\begin{equation}\label{eq:exact_attn}
    \Attn^*(q; K, V) = \Softmax\!\left(\frac{q^\top K^\top}{\sqrt{d}}\right) V \in \R^d.
\end{equation}

\paragraph{Static NTK-Attention.}
Motivated by the infinite-width NTK linearization of prefix-tuning \citep{jacot2018neural,li2021prefix}, \citet{liang2025infinite} approximate prefix attention over $K_{\mathrm{pre}}, V_{\mathrm{pre}} \in \R^{M \times d}$ via a single static feature map $\phi(q) \in \R^{1 + \Deff}$ and operator matrix $Z \in \R^{(1+\Deff) \times d}$, paired with a scalar log-mass estimator from mean key $\bar{k} = \frac{1}{M}\sum_{\tau=0}^{M-1} k_\tau$:
\begin{equation}\label{eq:static_ntk}
    \widehat{O}_{\mathrm{pre}}(q) = \phi(q)^\top Z, \qquad \widehat{\ell}_{\mathrm{pre}}(q) = \frac{\ip{q}{\bar{k}}}{\sqrt{d}} + b.
\end{equation}

\paragraph{Exact Partitioned Log-Sum-Exp Monoid.}
To compose heterogeneous compressed prefix blocks with exact live KV tokens without modifying FlashAttention \citep{dao2022flashattention}, we partition $\mathcal{I}_{\mathrm{all}}$ into disjoint index sets: an explicit attention-sink and trailing-edge live cache $\mathcal{I}_{\mathrm{live}} = \mathcal{I}_{\mathrm{sink}} \cup \mathcal{I}_{\mathrm{tail}} \cup \mathcal{I}_{\mathrm{gen}}$ \citep{xiao2024efficient} and $C$ contiguous middle prefix chunks $\{\mathcal{I}_1, \dots, \mathcal{I}_C\}$ of length $m_c = \abs{\mathcal{I}_c}$. For any nonempty subset $\mathcal{S} \subseteq \mathcal{I}_{\mathrm{all}}$, define its local log-partition mass and normalized attention output:
\begin{equation}\label{eq:lse_pair}
    \ell_{\mathcal{S}}^*(q) \coloneqq \log \sum_{\tau \in \mathcal{S}} \exp\!\left(\frac{\ip{q}{k_\tau}}{\sqrt{d}}\right), \qquad
    O_{\mathcal{S}}^*(q) \coloneqq \sum_{\tau \in \mathcal{S}} \frac{\exp(\ip{q}{k_\tau}/\sqrt{d})}{\exp(\ell_{\mathcal{S}}^*(q))}\, v_\tau.
\end{equation}
Because $(O_{\mathcal{S}}^*, \ell_{\mathcal{S}}^*)$ forms a commutative associative monoid under log-mass convex combination (\Cref{lem:monoid}), exact attention \eqref{eq:exact_attn} decomposes identically as
\begin{equation}\label{eq:monoid_exact}
    \Attn^*(q; K, V) = w_{\mathrm{live}}^*(q) O_{\mathrm{live}}^*(q) + \sum_{c=1}^{C} w_c^*(q) O_c^*(q),
\end{equation}
where $w_s^*(q) = \frac{\exp(\ell_s^*(q))}{\exp(\ell_{\mathrm{live}}^*(q)) + \sum_{c'=1}^{C} \exp(\ell_{c'}^*(q))}$ for $s \in \{\mathrm{live}, 1, \dots, C\}$. PyTorch's native FlashAttention/SDPA returns $(O_{\mathrm{live}}^*, \ell_{\mathrm{live}}^*)$ directly, allowing arbitrary chunk estimators $\{(\widehat{O}_c(q), \widehat{\ell}_c(q))\}_{c=1}^C$ to fuse in $\mathcal{O}(C d)$ vector arithmetic—including automatic off-context suppression whenever $\ell_{\mathrm{live}}^*(q) \gg \max_c \widehat{\ell}_c(q)$.

\begin{table*}[t]
\centering
\small
\resizebox{\textwidth}{!}{%
\begin{tabular}{@{}llllll@{}}
\toprule
\rowcolor{edTableHead}
{\sffamily\bfseries Memory Architecture} & {\sffamily\bfseries Degeneration Limit in \duontk{} $(\rret, C, \gamma_h, k)$} & {\sffamily\bfseries Streaming Heads $\Hstr$} & {\sffamily\bfseries Retrieval Heads $\Hret$} & {\sffamily\bfseries Active Decode HBM I/O} & {\sffamily\bfseries Primary Failure Mode} \\
\midrule
Full KV Cache (Oracle) & $\rret=1,\; C=1,\; a=M,\; k=1$ & --- & Exact full $(K, V)$ & $\mathcal{O}(M d)$ linear & Memory \& latency wall \\
Static \ntkattn{} (EMNLP'25) & $\rret=0,\; C=1,\; \gamma_h=1,\; k=1$ & Global rank-$\Deff$ NTK & None ($0$ KV slots) & $\mathcal{O}(\Deff d)$ constant & $0\%$ needle recall (\Cref{thm:paradox}) \\
\textsc{StreamingLLM} (ICLR'24) & $\rret=0,\; b_c^{(h)} \to -\infty\;\; (k=0)$ & Sink + tail $\mathcal{I}_{\mathrm{live}}$ only & Sink + tail $\mathcal{I}_{\mathrm{live}}$ only & $\mathcal{O}((s+\tau_{\mathrm{tail}})d)$ & Total mid-prefix erasure \\
\textsc{SnapKV} ('24) / \textsc{CapKV} (ICML'26) & $\rret=1,\; k=C$ (unrouted) & --- (uniform budget) & Tail-attn / leverage KV & $\mathcal{O}(M d / \kappa_{\mathrm{comp}})$ linear & $3\times$ head budget waste; no routing \\
\textsc{GRKV} (EMNLP'26) & $\rret=1,\; k=C$, carrier ridge merge & --- (uniform budget) & Ridge-merged carriers & $\mathcal{O}(M d / \kappa_{\mathrm{comp}})$ linear & Carrier value blur; linear slots \\
\textsc{DuoAttention} (ICLR'25) & $\rret \in (0,1),\; b_c^{(h)} \to -\infty,\; k=C$ & Sink + tail $\mathcal{I}_{\mathrm{live}}$ only & Unrouted explicit KV & $\mathcal{O}(\rret M d / \kappa_{\mathrm{comp}})$ linear & $\mathcal{O}(M)$ slots; drops global $\Hstr$ gist \\
\midrule
\rowcolor{duorow}
\textbf{\duontk{} (Ours)} & $\rret \in (0,1),\; C \ge 4,\; \gamma_h = \gamma_h^*,\; k \ll C$ & \textbf{Target-RoPE Wiener-NTK} & \textbf{Routed leverage anchors} & \textbf{$\mathcal{O}(\rret k a d)$ constant} & Shannon slot ceiling at $\gg 16\text{K}$ \\
\bottomrule
\end{tabular}%
}
\caption{\textbf{Unified operator view and exact backward degeneration.} Under the partitioned $\LSE$ monoid \eqref{eq:monoid_exact}, six representative training-free prefix memory paradigms emerge as exact boundary cases of \duontk{} along three core coordinates: retrieval head fraction $\rret$, Wiener streaming gate $\gamma_h$ (with log-mass offset $b_c^{(h)}$), and routed chunk budget $k$.}
\label{tab:unified_degeneration}
\end{table*}

\paragraph{Unified Operator Quotient \& Exact Backward Degeneration.}
\Cref{tab:unified_degeneration} reveals that seemingly disparate KV compression families inhabit a single three-coordinate operator space $(\rret, \gamma_h, k)$ over the monoid \eqref{eq:monoid_exact}. Setting $C=1, \rret=0, \gamma_h=1$ recovers single-operator \ntkattn{} \citep{liang2025infinite}; sending middle-chunk log-masses $b_c^{(h)} \to -\infty$ with $\rret=0$ recovers \textsc{StreamingLLM} \citep{xiao2024efficient}, or with $\rret > 0$ and unrouted $k=C$ recovers \textsc{DuoAttention} \citep{xiao2025duoattention}; setting $\rret=1, k=C$ under tail-window or output-leverage scoring recovers \textsc{SnapKV} \citep{li2024snapkv} and \textsc{CapKV} \citep{yang2026capkv}. Consequently, prior methods represent boundary projections that sacrifice either exact dictionary capacity ($\rret=0$), streaming head memory ($b_c^{(h)} \to -\infty$), or sub-linear active HBM traffic ($k=C$).

%% file: sections/3_theory_method.tex
\section{Theory \& Duo-NTK Architecture}\label{sec:theory_method}

We first establish lower bounds explaining why single static NTK operators and post-RoPE token pooling fail on exact long-context retrieval (\Cref{sec:sub_paradox}). We then derive \duontk{} from a budget-constrained post-prefix variational risk objective (\Cref{sec:sub_arch}), analyze its hardware HBM I/O complexity, and prove its chunk-count-independent composition bound and Wiener shrinkage optimality (\Cref{sec:sub_bounds}). Complete proofs appear in \Cref{app:proofs}.

\subsection{Theoretical Limits of Static NTK Memory}\label{sec:sub_paradox}

Why does static \ntkattn{} \citep{liang2025infinite} attain high hidden-state cosine similarity yet fail on exact factual lookup? We formalize the spectral tension between diffuse aggregation and sharp dictionary retrieval.

\begin{restatable}[Smoothness--Recall Paradox]{theorem}{ThmParadox}\label{thm:paradox}
Let $K \in \R^{M \times d}$ be prefix keys with $\norm{k_i}_2 = \sqrt{d}$ and $V = \mathbf{1}_M \bar{v}^\top + \widetilde{V} \in \R^{M \times d}$ be prefix values decomposed into global mean $\bar{v} \in \R^d$ ($\norm{\bar{v}}_2 > 0$) and zero-mean isotropic innovations $\widetilde{V}$ ($\E[\tilde{v}_i] = 0$, $\E[\tilde{v}_i \tilde{v}_j^\top] = \frac{\sigma_v^2}{d} \delta_{ij} I_d$, so $\Var(V) = \sigma_v^2$). Consider any static operator $\widehat{O}(q) = \phi(q)^\top Z$ with feature map $\phi: \R^d \to \R^{1+\Deff}$ containing the constant bias ($1 \in \operatorname{span}(\phi)$) and effective rank $\Deff < M - 1$. Then:
\begin{enumerate}
    \item \textbf{(Diffuse Smoothness Regime)} For any query $q$ with bounded logit spread $\Delta(q) \coloneqq \max_i \frac{\ip{q}{k_i}}{\sqrt{d}} - \min_i \frac{\ip{q}{k_i}}{\sqrt{d}} \le \kappa$, there exists $Z$ such that as $M \to \infty$,
    \begin{equation}\label{eq:diffuse_smooth}
        \E_{\widetilde{V}}\!\left[\norm{\Attn^*(q; K, V) - \bar{v}}_2^2\right] \le \frac{e^{\kappa}\sigma_v^2}{M}, \qquad
        1 - \operatorname{CosSim}\!\big(\widehat{O}(q), \Attn^*(q)\big) = \mathcal{O}\!\left(\frac{1}{M}\right).
    \end{equation}
    \item \textbf{(Sharp Needle Recall Lower Bound)} Suppose needle queries $\{q_i^*\}_{i=1}^M$ focus attention onto slot $i$ with mass $\alpha_i(q_i^*) \ge 1 - \varepsilon$. Then for \emph{every} parameter matrix $Z \in \R^{(1+\Deff)\times d}$,
    \begin{equation}\label{eq:needle_lb}
        \left(\frac{1}{M}\sum_{i=1}^{M} \E_{\widetilde{V}}\norm{\widehat{O}(q_i^*) - \Attn^*(q_i^*)}_2^2\right)^{\!1/2}
        \ge \left(\sqrt{1 - \frac{\Deff}{M - 1}} - 2\varepsilon\right) \sqrt{\Var_{\mathrm{cent}}(V)}.
    \end{equation}
    As $\varepsilon \to 0$, needle MSE exceeds $\big(1 - \frac{\Deff}{M-1}\big)\Var_{\mathrm{cent}}(V) \to \sigma_v^2$ as $M/\Deff \to \infty$.
\end{enumerate}
\end{restatable}

\paragraph{Mechanistic Interpretation.}
\Cref{thm:paradox} explains our empirical paradox quantitatively (\Cref{fig:paradox_rope}a): diffuse queries average out $\widetilde{V}$ at rate $\mathcal{O}(1/M)$, leaving $\bar{v}$ which a rank-$1$ bias captures almost losslessly. Conversely, needle queries probe $M$ orthogonal rows of $\widetilde{V}$, whereas $\{\phi(q_i^*)^\top Z\}_{i=1}^M$ spans at most $(1+\Deff)$ dimensions in $\R^M$, leaving $(M - 1 - \Deff)$ innovation directions unrecoverable under any parameter matrix $Z$.

Next, if one attempts to increase capacity via chunked mean-pooling or centroid merging, the $SO(2)^{d/2}$ RoPE position group action fails to commute with token averaging ($[\operatorname{Avg}_m, \mathcal{R}_\tau] \neq 0$), causing destructive high-frequency phase cancellation:

\begin{restatable}[RoPE Non-Commutativity \& Centroid Attenuation]{proposition}{PropRoPE}\label{prop:rope}
Let a carrier vector $\tilde{k} \in \R^d$ persist across a contiguous span $\mathcal{I}_{\mathrm{span}} = \{\tau_0, \dots, \tau_0 + m - 1\}$ under RoPE frequencies $\{\omega_j\}_{j=0}^{d/2-1}$. Because $\frac{1}{m}\sum_{r=0}^{m-1} \mathcal{R}_{\tau_0 + r} \neq \mathcal{R}_{\tau_0 + (m-1)/2}$, on each $2\times 2$ rotary plane $j$ with norm $\norm{\tilde{k}^{(j)}}_2 > 0$, the post-RoPE centroid $\bar{k}_{\mathrm{span}}^{(j)} = \frac{1}{m}\sum_{r=0}^{m-1} R((\tau_0 + r)\omega_j)\tilde{k}^{(j)}$ satisfies
\begin{equation}\label{eq:dirichlet_sinc}
    \frac{\norm{\bar{k}_{\mathrm{span}}^{(j)}}_2}{\norm{\tilde{k}^{(j)}}_2} = D_m(\omega_j) \coloneqq \abs{\frac{\sin(m \omega_j / 2)}{m \sin(\omega_j / 2)}} \le \min\!\left(1,\, \frac{\pi}{m \omega_j}\right)
\end{equation}
for $\omega_j \in (0, \pi]$. By strict convexity of $\log\sum\exp$, high-frequency energy decays at rate $\mathcal{O}(1/m^2)$ and induces a strict downward log-mass bias $\ip{q}{\bar{k}_{\mathrm{span}}}/\sqrt{d} + \log m \le \ell_{\mathcal{I}_{\mathrm{span}}}^*(q)$, corrupting uncalibrated chunk $\LSE$ routing.
\end{restatable}

\subsection{Variational Risk Objective \& The Duo-NTK Architecture}\label{sec:sub_arch}

\begin{figure*}[t]
    \centering
    \includegraphics[width=0.99\textwidth]{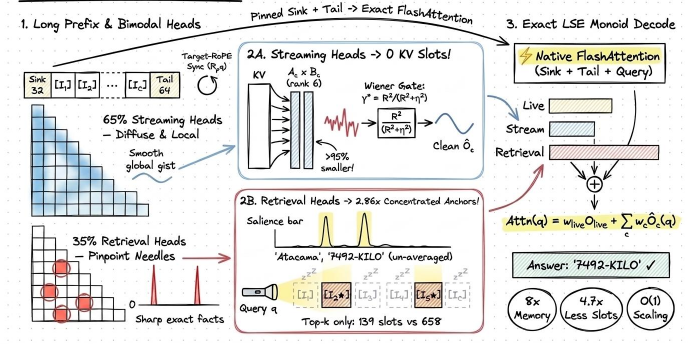}
    \caption{\textbf{Overview of the \duontk{} dual-regime composable memory architecture.} \textbf{(1) Corpus \& Head Profiling:} Explicit Sink ($32$) and Tail ($64$) tokens bypass directly into the live FlashAttention cache, pre-RoPE queries are phase-aligned to post-prefix user positions ($Q_{\mathrm{cal}} = Q_{\mathrm{fit}} \sqcup Q_{\mathrm{val}}$), and intrinsic GQA KV heads split into diffuse Streaming Heads $\Hstr$ ($65\%$) and sharp Retrieval Heads $\Hret$ ($35\%$). \textbf{(2A) Streaming Lane:} Compiled in closed form via batched Cholesky SVD into rank-$6$ operators with holdout Wiener shrinkage and Dirichlet $\LSE$ offset ($0$ explicit KV slots). \textbf{(2B) Retrieval Lane:} Concentrates $2.86\times$ anchor budget into un-averaged $5$-gram span anchors routed via query $\Topk$ chunk $\LSE$ selection ($\mathcal{O}(1)$ active slots). \textbf{(3) Decode:} Exact partitioned $\LSE$ monoid $\oplus$ fuses live FlashAttention and routed prefix estimates without custom CUDA kernels or multi-chunk error accumulation.}
    \label{fig:architecture}
\end{figure*}

\paragraph{Implicit Post-Prefix Variational Objective.}
Rather than assembling heuristic pruning rules, we formulate offline prefix compilation under a total floating-point memory budget $B = 2 L H_{\mathrm{kv}} M d / \kappa_{\mathrm{comp}}$ as minimizing expected post-prefix attention reconstruction risk across all layers and KV heads $(l, h) \in [L] \times [H_{\mathrm{kv}}]$:
\begin{equation}\label{eq:variational_obj}
    \min_{\operatorname{Mem}(\Theta) \le B} \; \mathcal{J}(\Theta) \coloneqq \sum_{l=1}^{L} \sum_{h=1}^{H_{\mathrm{kv}}} \E_{q \sim \mathcal{D}_{\mathrm{post}}^{(l,h)}}\!\left[\norm{\widehat{\Attn}_{l,h}(q; \Theta_{l,h}) - \Attn_{l,h}^*(q)}_2^2\right],
\end{equation}
where $\mathcal{D}_{\mathrm{post}}^{(l,h)}$ denotes the distribution of downstream user and generation queries at positions $t \ge M$. Under \Cref{thm:paradox}, marginal memory return $\partial \mathcal{J}_{l,h} / \partial B_{l,h}$ bifurcates sharply across heads: diffuse heads with small logit spread $\Delta(q) \le \kappa$ achieve $\mathcal{O}(1/m_c)$ error using compact parametric operators without explicit KV slots, whereas high-concentration heads suffer $\Omega((1 - a/m_c)\sigma_v^2)$ error unless allocated un-averaged token dictionary slots $a$ ($D_1(\omega_j) \equiv 1$ in \Cref{prop:rope}). Preserving exact attention-sink tokens $\mathcal{I}_{\mathrm{sink}} = [0, s)$ ($s=32$) and trailing tokens $\mathcal{I}_{\mathrm{tail}} = [M - \tau_{\mathrm{tail}}, M)$ ($\tau_{\mathrm{tail}}=64$) in $\mathcal{I}_{\mathrm{live}}$, \duontk{} (\Cref{fig:architecture}) solves \eqref{eq:variational_obj} layer-by-layer in closed form via four steps.

\paragraph{Step 1: One-Time Intrinsic Head Bifurcation.}
Each KV head $(l, h)$ is profiled once per model ($\approx 1.0\text{s}$ offline on a $2\text{K}$-token synthetic multi-needle pass) without task labels. Excluding local window ($\le 32$) and attention sinks ($< 16$), we compute long-range top-$4$ mass concentration averaged over $G$ GQA query sub-heads and token positions $t$:
\begin{equation}\label{eq:head_score}
    \mathcal{S}_{\mathrm{ret}}(l, h) = \beta_l \, \E_{t, g}\!\left[\sum_{r=1}^{4} \alpha_{(r)}^{(l, h, g)}(t) \;\Big|\; \tau \in [16, t - 32)\right],
\end{equation}
where $\alpha_{(1)} \ge \dots \ge \alpha_{(M)}$ are sorted causal Softmax weights and $\beta_0 = 0.25, \beta_{l>0}=1$ discounts Layer-$0$ lexical broadcasting. Ranking $\mathcal{S}_{\mathrm{ret}}(l, h)$ partitions all $L H_{\mathrm{kv}}$ heads into the top $\rret = 0.35$ \textbf{Retrieval Heads} $\Hret$ and $(1 - \rret)$ \textbf{Streaming Heads} $\Hstr$.

\paragraph{Step 2: Target-RoPE Calibration \& Holdout Split.}
Fitting operators on historical intra-prefix queries $\mathcal{R}_t \tilde{q}_t$ ($t < M$) calibrates relative phases $\tau - t$ to both negative and local offsets never encountered at decode time ($t \ge M$). To match $\mathcal{D}_{\mathrm{post}}^{(l,h)}$ in \eqref{eq:variational_obj} without synthetic LLM generation, we sample disjoint token subsets $\mathcal{P}_{\mathrm{fit}} \sqcup \mathcal{P}_{\mathrm{val}} \subset [s, M)$ ($\abs{\mathcal{P}_{\mathrm{fit}}}=96, \abs{\mathcal{P}_{\mathrm{val}}}=48$, preserving all $G$ GQA query sub-heads in each split so $N_{\mathrm{fit}}=96 G$ and $N_{\mathrm{val}}=48 G$) and rotate their pre-RoPE queries directly to post-prefix user positions $p_r \sim \mathrm{Unif}\{M, \dots, M + W_q - 1\}$ ($W_q = 32$):
\begin{equation}\label{eq:target_rope}
    Q_{\mathrm{fit}} = \left\{\mathcal{R}_{p_r}\tilde{q}_{t_r}\right\}_{t_r \in \mathcal{P}_{\mathrm{fit}}}, \qquad Q_{\mathrm{val}} = \left\{\mathcal{R}_{p_r}\tilde{q}_{t_r}\right\}_{t_r \in \mathcal{P}_{\mathrm{val}}}.
\end{equation}

\paragraph{Step 3: Batched Streaming NTK Operators \& Closed-Form Wiener Gate on $\Hstr$.}
The middle prefix $[s, M - \tau_{\mathrm{tail}})$ is partitioned into $C$ chunks $\{\mathcal{I}_c\}_{c=1}^C$ of length $m_c$. Streaming heads $h \in \Hstr$ require \emph{zero explicit KV slots}. Centering features $\psi_h(q) = (q - \bar{q}_h)/\sqrt{d} \in \R^d$ ($\bar{q}_h = \E_{Q_{\mathrm{fit}}}[q]$) into $\Phi_{\mathrm{fit}}^{(h)} \in \R^{N_{\mathrm{fit}} \times d}$ with trace-scaled ridge penalty $\lambda_h = \max\!\big(1,\, \frac{1}{N_{\mathrm{fit}}}\norm{\Phi_{\mathrm{fit}}^{(h)}}_F^2\big)$, we factor $L_\Phi L_\Phi^\top = \Phi_{\mathrm{fit}}^{(h)\top}\Phi_{\mathrm{fit}}^{(h)} + \lambda_h I_d$ once per head, solve against centered chunk targets $O_{c,\mathrm{fit}}^* - \mathbf{1}\bar{v}_c^{(h)\top}$, and truncate via rank-$r_s$ ($r_s=6$) SVD $Z_c^{(h)} \approx A_c^{(h)} B_c^{(h)}$:
\begin{equation}\label{eq:stream_op}
    \widehat{O}_c^{(h)}(q) = \bar{v}_c^{(h)} + \gamma_h\, \psi_h(q)^\top A_c^{(h)} B_c^{(h)}, \qquad
    \widehat{\ell}_c^{(h)}(q) = \frac{\ip{q}{\bar{k}_c^{(h)}}}{\sqrt{d}} + b_c^{(h)},
\end{equation}
where $b_c^{(h)} = \E_{q \in Q_{\mathrm{fit}}}\!\big[\ell_c^*(q) - \ip{q}{\bar{k}_c^{(h)}}/\sqrt{d}\big]$ explicitly cancels the RoPE Dirichlet norm attenuation of \Cref{prop:rope}. To realize \Cref{prop:wiener} automatically without manual $\gamma_h \in \{0, 1\}$ selection or task labels, we evaluate the fused middle-prefix mean displacement $X_{0,h}(q) = \widehat{w}_{\mathrm{mid}}^{(h)}(q)\big(\widehat{O}_{\mathrm{mean}}^{(h)}(q) - O_{\mathrm{live}}^{(h)}(q)\big)$ and rank-$r_s$ NTK innovation $X_{1,h}(q) = \widehat{w}_{\mathrm{mid}}^{(h)}(q)\sum_{c=1}^C \widehat{p}_c^{(h)}(q)\psi_h(q)^\top A_c^{(h)} B_c^{(h)}$ on the disjoint holdout set $Q_{\mathrm{val}}$, solving the $2\times 2$ non-negative Wiener normal equations in closed form against exact full-prefix residuals $\Delta_{\mathrm{exact}}^{(h)}(q) = O_{\mathrm{exact}}^{(h)}(q) - O_{\mathrm{live}}^{(h)}(q)$:
\begin{equation}\label{eq:wiener_holdout}
    (\alpha_{0,h}^*, \alpha_{1,h}^*) = \arg\min_{\alpha_0, \alpha_1 \ge 0} \E_{q \in Q_{\mathrm{val}}}\!\left[\norm{\Delta_{\mathrm{exact}}^{(h)}(q) - \alpha_0 X_{0,h}(q) - \alpha_1 X_{1,h}(q)}_2^2\right].
\end{equation}

\paragraph{Step 4: Concentrated Leverage-Salience Span Anchors \& $\Topk$ Routing on $\Hret$.}
Because streaming operators consume only $C(2 r_s d + 2d + 1) + d + 2 \ll 2 C m_c d$ floats per head, subtracting edge caches and streaming parameters concentrates nearly the entire middle memory budget onto the $35\%$ retrieval heads $\Hret$, increasing per-head anchor density by up to $1/\rret \approx 2.86\times$ at strictly equal total memory. Within each chunk $c$ and head $h \in \Hret$, we score every token $\tau \in \mathcal{I}_c$ without averaging post-RoPE keys ($D_1(\omega_j)=1$) by combining three normalized distributions on $\mathcal{I}_c$: (i) intra-chunk tail attention $s_{\mathrm{tail}}(\tau) = \E_{q \in Q_{c,\mathrm{tail}}}[\Softmax_{\mathcal{I}_c}(q^\top K_c^\top/\sqrt{d})_\tau]$ over the final $W_{\mathrm{obs}}=24$ chunk tokens; (ii) global Target-RoPE attention $s_{\mathrm{glob}}(\tau) = \E_{q \in Q_{\mathrm{fit}}}[\Softmax_{\mathcal{I}_c}(q^\top K_c^\top/\sqrt{d})_\tau]$; and (iii) normalized centered key ridge leverage $\hat{\ell}_{\mathrm{lev}}(\tau) \propto \tilde{k}_{c,\tau}^\top (\widetilde{K}_c^\top \widetilde{K}_c + \mu_c I_d)^{-1}\tilde{k}_{c,\tau}$ ($\widetilde{K}_c = K_c - \mathbf{1}\bar{k}_c^\top$, $\mu_c = \frac{1}{2 d m_c}\norm{\widetilde{K}_c}_F^2$; \citealp{musco2017recursive}) to safeguard rare outlier entities missed by generic calibration queries:
\begin{equation}\label{eq:hybrid_salience}
    s_{\mathrm{sal}}(\tau) = \operatorname{Pool}_{5}\!\big(0.50 s_{\mathrm{tail}}(\tau) + 0.35 s_{\mathrm{glob}}(\tau) + 0.15 \hat{\ell}_{\mathrm{lev}}(\tau)\big).
\end{equation}
The top-$a$ exact pairs $(K_{c,\mathrm{anc}}, V_{c,\mathrm{anc}})$ under $5$-gram average pooling $\operatorname{Pool}_5$ are retained in temporal order. At decode time, query $q$ scores chunk log-masses $\tilde{\ell}_c(q) = \LSE(q^\top K_{c,\mathrm{anc}}^\top / \sqrt{d})$, selects the $\Topk$ chunks $\mathcal{T}_k(q) \subset [C]$, estimates total middle log-mass $\widehat{\ell}_{\mathrm{mid}}(q) = \LSE_{c=1}^C(\tilde{\ell}_c(q)) + \rho_{\mathrm{sub}}\log(m_c/a)$ ($\rho_{\mathrm{sub}}=0.35$ interpolating between peaked single-anchor dominance $\rho_{\mathrm{sub}}=0$ and uniform sub-sampling $\rho_{\mathrm{sub}}=1$), and fuses $(O_{\mathrm{live}}^*, \ell_{\mathrm{live}}^*)$ via \eqref{eq:monoid_exact}.

\paragraph{Hardware Arithmetic Intensity \& Active HBM I/O Complexity.}
Offline prefix compilation executes batched Tensor-Core GEMMs and small $d\times d$ ($d=128$) Cholesky factorizations in $\mathcal{O}\!\big(L H_{\mathrm{kv}}(N_{\mathrm{fit}} M d + C d^3)\big)$ FLOPs ($< 0.4\text{s}$--$1.9\text{s}$ per document on a single T4 GPU). Crucially, autoregressive decoding is memory-bandwidth bound on GPU HBM: unrouted explicit $\kappa_{\mathrm{comp}}\times$ caches read $\mathcal{B}_{\mathrm{HBM}}^{\mathrm{unrouted}} = 4 L H_{\mathrm{kv}} (M / \kappa_{\mathrm{comp}}) d$ FP16 bytes \emph{every generated token} (growing linearly with $M$), whereas \duontk{} transfers only live edge tokens, $k$ routed retrieval anchor blocks, and compact rank-$r_s$ streaming factors:
\begin{equation}\label{eq:hbm_io}
    \mathcal{B}_{\mathrm{HBM}}(\duontk{}) = 4 L H_{\mathrm{kv}}\Big(s + \tau_{\mathrm{tail}} + \rret k a + \tfrac{1 - \rret}{2} C (2 r_s + 2)\Big) d \;\text{bytes/token},
\end{equation}
reducing active attention KV slots to $s + \tau_{\mathrm{tail}} + \rret k a = \mathcal{O}(1)$ with respect to chunk count $C$ at fixed $(k, a)$.

\subsection{Non-Accumulating Bound \& Wiener Shrinkage}\label{sec:sub_bounds}

\begin{restatable}[Dual-Regime Partitioned Error Bound]{theorem}{ThmBound}\label{thm:bound}
Let $\mathcal{I}_{\mathrm{all}} = \mathcal{I}_{\mathrm{live}} \cup \bigcup_{c=1}^{C} \mathcal{I}_c$ with $\max_{\tau} \norm{v_\tau}_2 \le \Vmax$, where $(O_{\mathrm{live}}^*, \ell_{\mathrm{live}}^*)$ is exact. If for query $q \in \R^d$, each active chunk estimator satisfies $\norm{\widehat{O}_c(q) - O_c^*(q)}_2 \le \varepsilon_O$ and $\abs{\widehat{\ell}_c(q) - \ell_c^*(q)} \le \varepsilon_\ell$, and $\Topk$ routing retains $\mathcal{S}_k(q) = \{\mathrm{live}\} \cup \mathcal{T}_k(q)$ with pruned tail mass $\delta_k(q) \coloneqq \sum_{c \notin \mathcal{T}_k(q)} w_c^*(q)$, then
\begin{equation}\label{eq:non_accum_bound}
    \norm{\widehat{\Attn}(q) - \Attn^*(q)}_2 \le \varepsilon_O + 2\big(\tanh(\varepsilon_\ell) + \delta_k(q)\big)\Vmax \le \varepsilon_O + 2\big(\varepsilon_\ell + \delta_k(q)\big)\Vmax,
\end{equation}
strictly independent of chunk count $C$. Moreover, $\delta_k(q) \le \min_{\abs{\mathcal{T}}=k}\!\big[\sum_{c \notin \mathcal{T}} w_c^*(q) + (e^{2\varepsilon_\ell} - 1)\big]$.
\end{restatable}

\begin{restatable}[Wiener-Optimal Streaming Shrinkage]{proposition}{PropWiener}\label{prop:wiener}
Let $Y = O_c^*(q) - \bar{v}_c$ over $q \sim \mathcal{D}_{\mathrm{test}}$ have $\E[Y]=0$ and $\E\norm{Y}_2^2 = \sigma_Y^2$. Decompose $\widehat{Y}_{\mathrm{ntk}}(q) = \psi(q)^\top A_c B_c = Y_{\parallel}(q) + \xi(q)$ into $L^2(\mathcal{D}_{\mathrm{test}})$-orthogonal signal projection $Y_{\parallel}$ with $R^2 \coloneqq \E\norm{Y_{\parallel}}_2^2 / \sigma_Y^2 \in [0, 1]$ and uncorrelated estimation noise $\xi$ with $\eta^2 \coloneqq \E\norm{\xi}_2^2 / \sigma_Y^2 \ge 0$. For $\widehat{Y}_\gamma = \gamma \widehat{Y}_{\mathrm{ntk}}$, normalized risk $\mathcal{R}(\gamma) \coloneqq \E\norm{\widehat{Y}_\gamma - Y}_2^2 / \sigma_Y^2$ equals
\begin{equation}\label{eq:wiener_risk}
    \mathcal{R}(\gamma) = (1 - \gamma)^2 R^2 + (1 - R^2) + \gamma^2 \eta^2.
\end{equation}
Hence: (i) unshrunk $\gamma = 1$ hurts relative to $\gamma = 0$ ($\mathcal{R}(0)=1$) iff $\eta^2 > R^2$; (ii) the unique optimum is $\gamma^* = \frac{R^2}{R^2 + \eta^2} \in [0, 1]$; and (iii) $\mathcal{R}(\gamma^*) = 1 - \frac{R^4}{R^2 + \eta^2} \le \min\{\mathcal{R}(0), \mathcal{R}(1)\}$.
\end{restatable}

%% file: sections/4_experiments.tex
\section{Experimental Setup}\label{sec:experiments}

\paragraph{Models.}
We evaluate \duontk{} across three open-weight instruction-tuned GQA Transformer backbones spanning two model families and scales:
(1) \textbf{\textsc{Qwen2.5-1.5B-Instruct}} \citep{yang2024qwen2} ($L=28$, $H_q=12$, $H_{\mathrm{kv}}=2$, $G=6$, $d=128$) for layer-wise reconstruction, off-context derailment, and multi-module latency scaling ($K=4\dots 64$);
(2) \textbf{\textsc{Qwen2.5-7B-Instruct}} ($L=28$, $H_q=28$, $H_{\mathrm{kv}}=4$, $G=7$, $d=128$, $112$ KV heads); and
(3) \textbf{\textsc{Llama-3.1-8B-Instruct}} \citep{dubey2024llama} ($L=32$, $H_q=32$, $H_{\mathrm{kv}}=8$, $G=4$, $d=128$, $256$ KV heads) for standard long-context benchmark evaluations.
All KV caches, anchor states, and NTK operator parameters are stored and evaluated in unquantized floating-point precision; for 7B/8B single-GPU memory efficiency on $16\text{GB}$ T4 hardware, frozen base MLP/projection weights use NF4 weight-only storage with native FP16 Tensor Core compute, verified via an exact SDPA vs.\ partitioned-monoid sanity check achieving $100.0\%$ Top-1 token agreement on both backbones (mean logit difference $0.0068$ on \textsc{Qwen2.5-7B} and $0.0052$ on \textsc{Llama-3.1-8B}).

\paragraph{Benchmarks \& Metrics.}
We evaluate on three complementary suites:
\begin{itemize}
    \item \textbf{\textsc{LongBench}} \citep{bai2024longbench}: Five canonical English tasks spanning single-document scientific/multi-field QA (\texttt{qasper}, \texttt{multifieldqa\_en}; token-level F1), multi-document multi-hop QA (\texttt{hotpotqa}, \texttt{2wikimqa}; F1), and long-form government report summarization (\texttt{gov\_report}; ROUGE-L), using official \textsc{LongBench} prompt templates and exact `metrics.py` normalization.
    \item \textbf{\textsc{RULER} Multi-Length Retrieval} \citep{hsieh2024ruler}: Exact passkey retrieval across $4\text{K}$, $8\text{K}$, and $16\text{K}$ token haystacks under both Single-Key Needle-in-a-Haystack (\texttt{S-NIAH}, needles uniformly placed across $\{10\%, 30\%, 50\%, 70\%, 90\%\}$ depths) and Multi-Key Composable Needle-in-a-Haystack (\texttt{MK-NIAH}, requiring simultaneous recall of two distinct target keys amidst distracting records).
    \item \textbf{Mechanistic Diagnostics}: (i) $28$-layer hidden-state Cosine Similarity, Relative $\ell_2$ Error, and $\LSE$ Mean Absolute Error ($\mathrm{MAE}$); (ii) Off-Context Derailment ($\mathrm{KL\_Drift}$ relative to the unmounted base model when $8$ irrelevant corpus modules are mounted during general MMLU/math/code queries); and (iii) Multi-Cartridge Composition Scaling ($K \in \{4, 16, 32, 64\}$ modules up to $16{,}384$ prefix tokens).
\end{itemize}

\paragraph{Baselines \& Fair Budget Accounting.}
Every compressed baseline is evaluated under \emph{strictly matched total memory compression} ($\kappa_{\mathrm{comp}} = 8.0\times$, plus a higher-fidelity $5.0\times$ operating point for \duontk{}) with identical explicit sink ($s=32$) and local tail ($\tau_{\mathrm{tail}}=64$) protection, counting \emph{every stored float}—including sink/tail KV caches, anchor KV slots, low-rank streaming operator matrices $(A_c, B_c)$, mean keys $\bar{k}_c$, and scalar offsets $b_c$:
(1) \textbf{Full KV Cache ($1.0\times$)} (uncompressed upper bound);
(2) \textbf{Static \ntkattn{}} \citep{liang2025infinite} ($C=1$ closed-form prefix operator across all heads);
(3) \textbf{\textsc{StreamingLLM} ($8.0\times$)} \citep{xiao2024efficient} (sink + trailing local token window);
(4) \textbf{\textsc{MeanPool KV} ($8.0\times$)} (uniform chunked post-RoPE average pooling);
(5) \textbf{$\mathrm{H_2O}$ ($8.0\times$)} \citep{zhang2023h2o} (global cumulative heavy-hitter eviction across prefix queries);
(6) \textbf{\textsc{CaM} ($8.0\times$)} \citep{zhang2024cam} (importance-gated merging of evicted KV states into surviving heavy-hitter anchors);
(7) \textbf{Offline \textsc{SnapKV} ($8.0\times$)} \citep{li2024snapkv} ($5$-gram smoothed tail-observation heavy-hitter selection);
(8) \textbf{Offline \textsc{PyramidKV} ($8.0\times$)} \citep{cai2024pyramidkv} (layer-pyramidal funnel allocation summing to exact $8.0\times$ global budget);
(9) \textbf{\textsc{Ada-KV} ($8.0\times$)} \citep{feng2024adakv} (adaptive per-head observation-window budget allocation within each layer);
(10) \textbf{\textsc{DuoAttention} ($8.0\times$)} \citep{xiao2025duoattention} (concentrating $100\%$ of middle KV budget onto the top $35\%$ retrieval heads while streaming heads keep sink + tail only);
(11) \textbf{\textsc{CapKV} ($8.0\times$, ICML'26)} \citep{yang2026capkv} (information-theoretic log-determinant capacity maximization via output-space statistical leverage scores $w_i u_i^\top A_h^{-1} u_i$);
(12) \textbf{\textsc{CriticalKV} ($8.0\times$, ICML'26)} \citep{feng2026criticalkv} (output-perturbation-constrained cross-head eviction weighted by downstream output-projection norms $\norm{v_i W_O^{(h)}}_2$); and
(13) \textbf{\textsc{GRKV} ($8.0\times$, EMNLP'26)} \citep{peng2026grkv} (closed-form global Woodbury ridge-regression reconstruction of evicted KV states onto \textsc{CriticalKV} span carriers).
For \duontk{}, we fix $\rret = 0.35$, chunk size $\approx 384$--$512$ tokens, streaming rank $r_s = 6$, and default $\Topk$ routing $k=4$ across all tasks without per-dataset tuning, evaluating three streaming shrinkage regimes under strictly matched $8.0\times$ memory: unshrunk hybrid ($\gamma_h=1$), task-agnostic \emph{closed-form holdout Wiener shrinkage} ($\gamma_h^*$ via \eqref{eq:wiener_holdout}), and hard sparse-shrunk ($\gamma_h=0$), alongside orthogonal mechanism ablations and a decode-time routing sweep $k \in \{2, 4, 8, 16, 32\}$. Complete backbone specifications, baseline equations, production pseudocode, byte-exact memory ledgers, and prompt protocols appear in \Cref{app:baselines_backbones,app:algorithms,app:exp_details}.

%% file: sections/5_results.tex
\section{Experimental Results}\label{sec:results}

We evaluate \duontk{} across multi-task long-context understanding (\textsc{LongBench}), multi-length needle retrieval (\textsc{RULER} $4\text{K}$--$16\text{K}$), orthogonal mechanism ablations and decode-time HBM routing Pareto frontiers, layer-wise reconstruction, off-context safety, and multi-module latency scaling.

\begin{figure*}[t]
    \centering
    \includegraphics[width=0.98\textwidth]{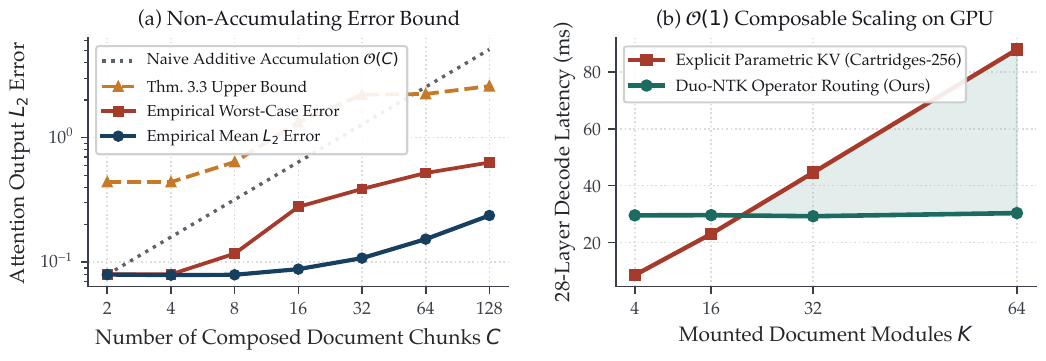}
    \caption{\textbf{Multi-chunk composition error bound and multi-module decoding scalability.} \textbf{(a) Non-Accumulating Error Bound (\Cref{thm:bound}):} Across $C = 2 \dots 128$ composed chunks with $\Topk$ ($k=4$) routing, empirical mean and worst-case $\ell_2$ attention errors remain bounded without $\mathcal{O}(C\varepsilon)$ linear drift. \textbf{(b) Multi-Cartridge Composition ($K = 4 \dots 64$ on \textsc{Qwen2.5-1.5B}):} Explicit KV module concatenation grows decoding latency linearly from $8.5\text{ms}$ to $87.9\text{ms}$, whereas \duontk{} routes a constant $48$ active slots at flat $\approx 29.5\text{ms}$ latency ($2.9\times$ speedup and $10.7\times$ VRAM reduction at $K=64$).}
    \label{fig:bound_scaling}
\end{figure*}

\subsection{LongBench Multi-Task Evaluation}\label{sec:res_longbench}

\Cref{tab:longbench_main} reports official \textsc{LongBench} performance across single-document QA (\texttt{qasper}, \texttt{multifieldqa\_en}), multi-document multi-hop QA (\texttt{hotpotqa}, \texttt{2wikimqa}), and summarization (\texttt{gov\_report}) against twelve compressed baselines (2023--2026) on both \textsc{Qwen2.5-7B-Instruct} and \textsc{Llama-3.1-8B-Instruct}. Four consistent findings emerge:
\begin{enumerate}
    \item \textbf{Smoothness--Recall \& Global Merging Limits (incl.\ \textsc{GRKV}'26):} Static \ntkattn{} \citep{liang2025infinite} collapses on extractive and multi-hop QA ($42.09 \to 16.23$ on \textsc{Qwen2.5-7B}; $44.82 \to 9.47$ on \textsc{Llama-3.1-8B}), confirming \Cref{thm:paradox}. Applying closed-form ridge regression to modify explicit retained carrier values across all heads (\textsc{GRKV}, EMNLP'26; $23.54 / 27.77$) or local importance merging (\textsc{CaM}; $26.09 / 29.15$) still blurs sharp multi-hop entities relative to unmerged carriers (\textsc{CriticalKV}: $23.92 / 27.96$; $\mathrm{H_2O}$: $33.05$), showing why \duontk{} restricts regression operators exclusively to diffuse streaming heads $\Hstr$ while keeping $\Hret$ anchors un-averaged (\Cref{prop:rope}).
    \item \textbf{\duontk{} Beats All Twelve $8.0\times$ Baselines—Including 2026 \textsc{CapKV}, \textsc{CriticalKV}, \& \textsc{GRKV}—at $2.6\times$ Fewer Active Slots:} Under strictly matched $8.0\times$ total memory ($k=4$, $252$--$253$ active KV slots vs.\ $655$--$662$ unrouted slots, a $2.6\times$ active-slot reduction and $20.8\times$ vs.\ Full KV), \duontk{} ($\gamma=0$) ranks \textbf{\#1} on both \textsc{Qwen2.5-7B} (\textbf{$32.45$}, surpassing \textsc{CapKV}'26 by \textbf{$+7.36$}, \textsc{CriticalKV}'26 by \textbf{$+8.53$}, \textsc{GRKV}'26 by \textbf{$+8.91$}, and \textsc{DuoAttention} by $+3.41$) and \textsc{Llama-3.1-8B} (\textbf{$34.99$}, surpassing \textsc{CriticalKV}'26 by \textbf{$+7.03$}, \textsc{GRKV}'26 by \textbf{$+7.22$}, \textsc{CapKV}'26 by \textbf{$+8.15$}, \textsc{DuoAttention} by $+8.65$, and $\mathrm{H_2O}$ by $+1.94$).
    \item \textbf{Closed-Form Holdout Wiener Shrinkage ($\gamma_h^*$) vs.\ Multi-Hop Distractor Shift:} Without task labels or manual $\gamma$ selection, closed-form holdout Wiener shrinkage \eqref{eq:wiener_holdout} ($\bar{\alpha}_0^* = 0.87$--$0.90$) outperforms every 2026 baseline in macro-average on both models ($27.04$ on \textsc{Qwen2.5-7B}; $28.43$ on \textsc{Llama-3.1-8B}) and achieves the highest $8.0\times$ scientific QA score on \textsc{Llama-3.1-8B} \texttt{qasper} (\textbf{$46.92$}, surpassing both $\gamma=1$ at $36.85$ and $\gamma=0$ at $43.46$, as well as $24.20$ vs.\ $10.64 / 18.79$ on \textsc{Qwen2.5-7B}). On multi-document distractor corpora (\texttt{hotpotqa}, \texttt{2wikimqa}), where $8$ of $10$ concatenated passages are irrelevant distractors orthogonal to downstream entity queries, hard sparse shrinkage ($\gamma=0$) eliminates residual distractor background mass to gain an additional $+5.41$ to $+6.56$ macro-F1.
    \item \textbf{Finer GQA Granularity \& Head Specialization:} \emph{Uniform All-Head NTK} drops \textsc{Qwen2.5-7B} macro-average from $32.45$ to $18.16$, confirming that concentrating budget onto $\Hret$ is essential, while \textsc{Llama-3.1-8B} ($H_{\mathrm{kv}}=8$, $G=4$) reaches \textbf{$39.52$} macro-average at $5.0\times$ (\textbf{$88.2\%$} of $1.0\times$ Full KV, $49.92$ on \texttt{qasper}, $54.98$ on \texttt{2wikimqa}).
\end{enumerate}

\begin{table*}[t]
\centering
\small
\resizebox{\textwidth}{!}{%
\begin{tabular}{@{}llcccccccc@{}}
\toprule
\rowcolor{edTableHead}
{\sffamily\bfseries Backbone} & {\sffamily\bfseries Method} & {\sffamily\bfseries Comp.} & {\sffamily\bfseries Active Slots} & {\sffamily\bfseries Qasper} & {\sffamily\bfseries MultiFieldQA} & {\sffamily\bfseries HotpotQA} & {\sffamily\bfseries 2WikiMQA} & {\sffamily\bfseries GovReport} & {\sffamily\bfseries Avg.} \\
\midrule
\multirow{18}{*}{\shortstack[l]{\textsc{Qwen2.5}\\\textsc{7B-Inst}}}
 & Full KV Cache (Oracle) & $1.0\times$ & $5262$ & $42.60$ & $50.62$ & $54.17$ & $51.26$ & $11.80$ & $42.09$ \\
 \cmidrule(lr){2-10}
 & Static \ntkattn{} \citep{liang2025infinite} & $32.7\times$ & $96$ & $6.25$ & $24.36$ & $25.38$ & $16.24$ & $8.90$ & $16.23$ \\
 & \textsc{StreamingLLM} \citep{xiao2024efficient} & $8.0\times$ & $658$ & $17.28$ & $25.18$ & $37.50$ & $20.30$ & $9.95$ & $22.04$ \\
 & \textsc{MeanPool KV} & $8.0\times$ & $658$ & $12.50$ & $21.36$ & $32.76$ & $23.61$ & $8.78$ & $19.80$ \\
 & $\mathrm{H_2O}$ \citep{zhang2023h2o} & $8.0\times$ & $662$ & $\mathbf{25.45}$ & $29.72$ & $40.81$ & $25.00$ & $9.01$ & $26.00$ \\
 & \textsc{CaM} \citep{zhang2024cam} & $8.0\times$ & $662$ & $19.63$ & $27.76$ & $40.81$ & $33.64$ & $8.62$ & $26.09$ \\
 & Offline \textsc{SnapKV} \citep{li2024snapkv} & $8.0\times$ & $658$ & $19.96$ & $26.81$ & $25.00$ & $30.94$ & $10.10$ & $22.56$ \\
 & Offline \textsc{PyramidKV} \citep{cai2024pyramidkv} & $8.0\times$ & $658$ & $17.99$ & $25.96$ & $31.25$ & $28.12$ & $10.04$ & $22.67$ \\
 & \textsc{Ada-KV} \citep{feng2024adakv} & $8.0\times$ & $662$ & $15.85$ & $32.24$ & $47.23$ & $16.76$ & $8.18$ & $24.05$ \\
 & \textsc{DuoAttention} \citep{xiao2025duoattention} & $8.0\times$ & $662$ & $21.63$ & $\mathbf{36.01}$ & $40.38$ & $38.16$ & $9.02$ & $29.04$ \\
 & \textsc{CapKV} (ICML'26) \citep{yang2026capkv} & $8.0\times$ & $662$ & $17.30$ & $28.80$ & $\mathbf{54.32}$ & $16.88$ & $8.15$ & $25.09$ \\
 & \textsc{CriticalKV} (ICML'26) \citep{feng2026criticalkv} & $8.0\times$ & $662$ & $17.30$ & $26.14$ & $44.58$ & $22.96$ & $8.61$ & $23.92$ \\
 & \textsc{GRKV} (EMNLP'26) \citep{peng2026grkv} & $8.0\times$ & $662$ & $17.82$ & $24.26$ & $44.58$ & $22.96$ & $8.08$ & $23.54$ \\
 & Ablation: Uniform All-Head NTK & $8.1\times$ & $101$ & $12.50$ & $25.25$ & $26.06$ & $16.56$ & $10.41$ & $18.16$ \\
 \rowcolor{duorow}\cellcolor{white} & \textbf{\duontk{} (Hybrid $\gamma=1$, Ours)} & $8.0\times$ & $\mathbf{252}$ & $10.64$ & $28.47$ & $41.67$ & $42.88$ & $11.59$ & $27.05$ \\
 \rowcolor{duorow}\cellcolor{white} & \textbf{\duontk{} (Closed-Form Wiener $\gamma_h^*$, Ours)} & $8.0\times$ & $\mathbf{252}$ & $24.20$ & $26.13$ & $38.36$ & $37.50$ & $9.02$ & $27.04$ \\
 \rowcolor{duorow}\cellcolor{white} & \textbf{\duontk{} (Shrunk $\gamma=0$, Ours)} & $8.0\times$ & $\mathbf{252}$ & $18.79$ & $32.64$ & $54.17$ & $\mathbf{44.62}$ & $\mathbf{12.03}$ & $\mathbf{32.45}$ \\
 \cmidrule(lr){2-10}
 \rowcolor{duorow}\cellcolor{white} & \textbf{\duontk{} ($5.0\times$ Hi-Fi, Ours)} & $5.0\times$ & $508$ & $\mathbf{23.08}$ & $\mathbf{33.05}$ & $\mathbf{56.25}$ & $\mathbf{43.92}$ & $11.63$ & $\mathbf{33.59}$ \\
\midrule
\multirow{17}{*}{\shortstack[l]{\textsc{Llama-3.1}\\\textsc{8B-Inst}}}
 & Full KV Cache (Oracle) & $1.0\times$ & $5240$ & $53.58$ & $48.77$ & $55.03$ & $57.22$ & $9.52$ & $44.82$ \\
 \cmidrule(lr){2-10}
 & Static \ntkattn{} \citep{liang2025infinite} & $32.6\times$ & $96$ & $7.07$ & $20.91$ & $1.85$ & $11.19$ & $6.32$ & $9.47$ \\
 & \textsc{StreamingLLM} \citep{xiao2024efficient} & $8.0\times$ & $655$ & $27.18$ & $28.89$ & $35.62$ & $20.98$ & $8.28$ & $24.19$ \\
 & \textsc{MeanPool KV} & $8.0\times$ & $655$ & $6.25$ & $23.63$ & $25.17$ & $9.39$ & $6.75$ & $14.24$ \\
 & $\mathrm{H_2O}$ \citep{zhang2023h2o} & $8.0\times$ & $655$ & $24.94$ & $\mathbf{38.74}$ & $\mathbf{47.77}$ & $44.77$ & $9.05$ & $33.05$ \\
 & \textsc{CaM} \citep{zhang2024cam} & $8.0\times$ & $655$ & $32.18$ & $31.87$ & $41.67$ & $30.93$ & $9.10$ & $29.15$ \\
 & Offline \textsc{SnapKV} \citep{li2024snapkv} & $8.0\times$ & $655$ & $24.63$ & $31.52$ & $47.27$ & $33.73$ & $8.43$ & $29.12$ \\
 & Offline \textsc{PyramidKV} \citep{cai2024pyramidkv} & $8.0\times$ & $655$ & $27.04$ & $30.26$ & $47.22$ & $30.76$ & $8.49$ & $28.75$ \\
 & \textsc{Ada-KV} \citep{feng2024adakv} & $8.0\times$ & $655$ & $26.50$ & $25.63$ & $41.05$ & $32.37$ & $8.50$ & $26.81$ \\
 & \textsc{DuoAttention} \citep{xiao2025duoattention} & $8.0\times$ & $655$ & $35.03$ & $32.62$ & $28.99$ & $25.61$ & $9.47$ & $26.34$ \\
 & \textsc{CapKV} (ICML'26) \citep{yang2026capkv} & $8.0\times$ & $655$ & $27.85$ & $27.01$ & $35.90$ & $34.87$ & $8.58$ & $26.84$ \\
 & \textsc{CriticalKV} (ICML'26) \citep{feng2026criticalkv} & $8.0\times$ & $655$ & $27.18$ & $28.89$ & $42.88$ & $32.56$ & $8.28$ & $27.96$ \\
 & \textsc{GRKV} (EMNLP'26) \citep{peng2026grkv} & $8.0\times$ & $655$ & $27.47$ & $28.89$ & $42.88$ & $30.92$ & $8.67$ & $27.77$ \\
 \rowcolor{duorow}\cellcolor{white} & \textbf{\duontk{} (Hybrid $\gamma=1$, Ours)} & $8.0\times$ & $\mathbf{253}$ & $36.85$ & $37.30$ & $31.82$ & $30.78$ & $\mathbf{9.51}$ & $29.25$ \\
 \rowcolor{duorow}\cellcolor{white} & \textbf{\duontk{} (Closed-Form Wiener $\gamma_h^*$, Ours)} & $8.0\times$ & $\mathbf{253}$ & $\mathbf{46.92}$ & $33.77$ & $31.02$ & $21.52$ & $8.92$ & $28.43$ \\
 \rowcolor{duorow}\cellcolor{white} & \textbf{\duontk{} (Shrunk $\gamma=0$, Ours)} & $8.0\times$ & $\mathbf{253}$ & $43.46$ & $33.77$ & $36.09$ & $\mathbf{52.39}$ & $9.24$ & $\mathbf{34.99}$ \\
 \cmidrule(lr){2-10}
 \rowcolor{duorow}\cellcolor{white} & \textbf{\duontk{} ($5.0\times$ Hi-Fi, Ours)} & $5.0\times$ & $509$ & $\mathbf{49.92}$ & $\mathbf{37.82}$ & $45.20$ & $\mathbf{54.98}$ & $\mathbf{9.69}$ & $\mathbf{39.52}$ \\
\bottomrule
\end{tabular}%
}
\caption{\textbf{Main \textsc{LongBench} results across \textsc{Qwen2.5-7B-Instruct} and \textsc{Llama-3.1-8B-Instruct} against twelve baselines (2023--2026)}. Bold denotes best within the $8.0\times$ equal-memory group (and $5.0\times$ Hi-Fi row); \duontk{} ranks \#1 in macro-average across all $8.0\times$ methods on both models while routing $\mathbf{2.6\times}$ fewer active KV slots ($k=4$, $20.8\times$ fewer than Full KV).}
\label{tab:longbench_main}
\end{table*}

\subsection{\texorpdfstring{\textsc{RULER} Multi-Length Retrieval ($4\text{K}$--$16\text{K}$)}{RULER Multi-Length Retrieval (4K--16K)}}\label{sec:res_ruler}

\begin{figure*}[t]
    \centering
    \includegraphics[width=0.99\textwidth]{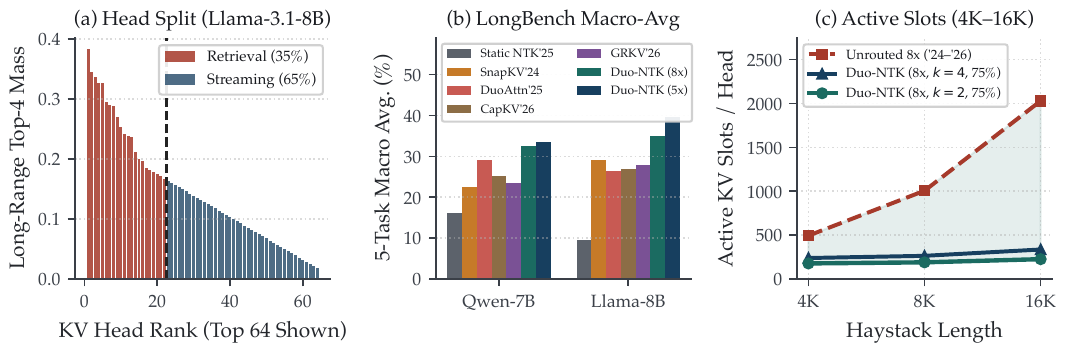}
    \caption{\textbf{Head specialization, cross-family \textsc{LongBench} macro-averages (incl.\ 2026 baselines), and $4\text{K}$--$16\text{K}$ active-slot scaling.} \textbf{(a)} Ranked retrieval scores $\mathcal{S}_{\mathrm{ret}}(l, h)$ on \textsc{Llama-3.1-8B} split into $35\%$ Retrieval Heads $\Hret$ and $65\%$ Streaming Heads $\Hstr$. \textbf{(b)} \duontk{} achieves the highest 5-task \textsc{LongBench} macro-average on both \textsc{Qwen2.5-7B} and \textsc{Llama-3.1-8B}. \textbf{(c)} Unrouted $8\times$ 2026 methods (\textsc{CapKV}, \textsc{CriticalKV}, \textsc{GRKV}) grow active decode slots linearly to $2{,}030$ at $16\text{K}$, whereas \duontk{} ($8\times$, Closed-Form Wiener) maintains $240 \to 337$ slots at $k=4$ ($6.0\times$ reduction) and $178 \to 227$ slots at $k=2$ ($9.0\times$ reduction) at $75\%$ recall.}
    \label{fig:heads_lb}
\end{figure*}

\Cref{tab:ruler_main} and \Cref{fig:heads_lb}c evaluate exact passkey recall across $4\text{K}$, $8\text{K}$, and $16\text{K}$ token haystacks under Single-Needle (\texttt{S-NIAH}) and Multi-Key Composable Needle (\texttt{MK-NIAH}) probes:
\begin{itemize}
    \item \textbf{Failure of Static Operators, Global Heavy-Hitters, \& Perturbation/Regression Eviction:} Static \ntkattn{} scores \textbf{$0.0\%$} across all lengths (\Cref{thm:paradox}). Cumulative heavy-hitters ($\mathrm{H_2O}$ and \textsc{CaM}, $8.0\times$) collapse to $0.0\%$--$10.0\%$ due to early-token causal accumulation bias, while tail-window methods—including 2026 output-perturbation weighting (\textsc{CriticalKV} ICML'26: $5.0\%$--$20.0\%$) and global ridge value merging (\textsc{GRKV} EMNLP'26: $5.0\%$--$20.0\%$, $0\%$ on \texttt{MK-NIAH} for \textsc{Llama-3.1-8B})—miss unpredictable mid-corpus needles despite attending to $2{,}030$ active slots.
    \item \textbf{Closed-Form Wiener Dominance \& $\mathcal{O}(1)$ Routed Efficiency:} Among uniform-budget 2026 baselines, \textsc{CapKV} \citep{yang2026capkv} reaches $70\%$--$80\%$ at $16\text{K}$ because statistical leverage $u_i^\top A_h^{-1} u_i$ preserves rare covariance-outlier passkey vectors—corroborating our ridge-leverage anchor term in \eqref{eq:hybrid_salience}. However, both \textsc{CapKV} and \textsc{DuoAttention} perform no chunk routing, scaling active decode slots linearly $\mathcal{O}(M)$ to $2{,}030$--$2{,}031$ slots at $16\text{K}$ (\Cref{fig:heads_lb}c) and trailing \duontk{} by $-7.36$ to $-8.65$ macro-F1 on \textsc{LongBench}. By contrast, task-agnostic \textbf{\duontk{} (Closed-Form Wiener $\gamma_h^*$)} strictly dominates both manual $\gamma=1$ and $\gamma=0$ across all lengths on \textsc{Llama-3.1-8B} (\textbf{$45.0\%$} at $4\text{K}$, ranking \#1 across all $8.0\times$ methods; \textbf{$45.0\%$} at $8\text{K}$; and \textbf{$75.0\%$} with \textbf{$100\%$ \texttt{S-NIAH}} at $16\text{K}$) and lifts \textsc{Qwen2.5-7B} $16\text{K}$ recall from $20.0\%$--$25.0\%$ to \textbf{$35.0\%$} (\textbf{$60\%$ \texttt{S-NIAH}}), while routing only $\mathbf{337\text{--}343}$ active slots at $k=4$ (\textbf{$5.9\times$--$6.0\times$ fewer} than unrouted $8.0\times$ caches, and \textbf{$8.7\times$--$9.0\times$ fewer} at $k=2$ with zero recall drop).
\end{itemize}

\begin{table*}[t]
\centering
\small
\resizebox{\textwidth}{!}{%
\begin{tabular}{@{}llccccccccccc@{}}
\toprule
\rowcolor{edTableHead}
 & & & \multicolumn{3}{c}{\sffamily\bfseries RULER 4K} & \multicolumn{3}{c}{\sffamily\bfseries RULER 8K} & \multicolumn{4}{c}{\sffamily\bfseries RULER 16K} \\
 \cmidrule(lr){4-6}\cmidrule(lr){7-9}\cmidrule(lr){10-13}
\rowcolor{edTableHead}
{\sffamily\bfseries Backbone} & {\sffamily\bfseries Method} & {\sffamily\bfseries Comp.} & {\sffamily\bfseries S-NIAH} & {\sffamily\bfseries MK} & {\sffamily\bfseries Avg.} & {\sffamily\bfseries S-NIAH} & {\sffamily\bfseries MK} & {\sffamily\bfseries Avg.} & {\sffamily\bfseries Slots} & {\sffamily\bfseries S-NIAH} & {\sffamily\bfseries MK} & {\sffamily\bfseries Avg.} \\
\midrule
\multirow{16}{*}{\shortstack[l]{\textsc{Qwen2.5}\\\textsc{7B-Inst}}}
 & Full KV Cache (Oracle) & $1.0\times$ & $100$ & $70$ & $85.0$ & $100$ & $80$ & $90.0$ & $16248$ & $100$ & $80$ & $90.0$ \\
 \cmidrule(lr){2-13}
 & Static \ntkattn{} \citep{liang2025infinite} & $>24\times$ & $0$ & $0$ & $0.0$ & $0$ & $0$ & $0.0$ & $96$ & $0$ & $0$ & $0.0$ \\
 & \textsc{StreamingLLM} \citep{xiao2024efficient} & $8.0\times$ & $20$ & $0$ & $10.0$ & $20$ & $10$ & $15.0$ & $2031$ & $20$ & $10$ & $15.0$ \\
 & $\mathrm{H_2O}$ \citep{zhang2023h2o} & $8.0\times$ & $0$ & $0$ & $0.0$ & $0$ & $0$ & $0.0$ & $2031$ & $20$ & $0$ & $10.0$ \\
 & \textsc{CaM} \citep{zhang2024cam} & $8.0\times$ & $0$ & $0$ & $0.0$ & $0$ & $0$ & $0.0$ & $2031$ & $20$ & $0$ & $10.0$ \\
 & Offline \textsc{SnapKV} \citep{li2024snapkv} & $8.0\times$ & $0$ & $0$ & $0.0$ & $0$ & $0$ & $0.0$ & $2031$ & $0$ & $0$ & $0.0$ \\
 & Offline \textsc{PyramidKV} \citep{cai2024pyramidkv} & $8.0\times$ & $0$ & $0$ & $0.0$ & $0$ & $0$ & $0.0$ & $2031$ & $0$ & $0$ & $0.0$ \\
 & \textsc{Ada-KV} \citep{feng2024adakv} & $8.0\times$ & $0$ & $0$ & $0.0$ & $0$ & $0$ & $0.0$ & $2031$ & $20$ & $0$ & $10.0$ \\
 & \textsc{DuoAttention} \citep{xiao2025duoattention}$^\dagger$ & $8.0\times$ & $\mathbf{80}$ & $0$ & $\mathbf{40.0}$ & $\mathbf{100}$ & $\mathbf{50}$ & $\mathbf{75.0}$ & $2031$ & $\mathbf{100}$ & $50$ & $\mathbf{75.0}$ \\
 & \textsc{CapKV} (ICML'26) \citep{yang2026capkv}$^\dagger$ & $8.0\times$ & $0$ & $0$ & $0.0$ & $60$ & $10$ & $35.0$ & $2031$ & $80$ & $\mathbf{60}$ & $70.0$ \\
 & \textsc{CriticalKV} (ICML'26) \citep{feng2026criticalkv} & $8.0\times$ & $0$ & $0$ & $0.0$ & $0$ & $0$ & $0.0$ & $2031$ & $0$ & $10$ & $5.0$ \\
 & \textsc{GRKV} (EMNLP'26) \citep{peng2026grkv} & $8.0\times$ & $0$ & $0$ & $0.0$ & $0$ & $0$ & $0.0$ & $2031$ & $0$ & $10$ & $5.0$ \\
 \rowcolor{duorow}\cellcolor{white} & \textbf{\duontk{} (Hybrid $\gamma=1$, Ours)} & $8.0\times$ & $0$ & $10$ & $5.0$ & $0$ & $20$ & $10.0$ & $\mathbf{343}$ & $20$ & $20$ & $20.0$ \\
 \rowcolor{duorow}\cellcolor{white} & \textbf{\duontk{} (Shrunk $\gamma=0$, Ours)} & $8.0\times$ & $0$ & $\mathbf{20}$ & $10.0$ & $0$ & $10$ & $5.0$ & $\mathbf{343}$ & $40$ & $10$ & $25.0$ \\
 \rowcolor{duorow}\cellcolor{white} & \textbf{\duontk{} (Closed-Form Wiener $\gamma_h^*$, Ours)} & $8.0\times$ & $0$ & $0$ & $0.0$ & $0$ & $20$ & $10.0$ & $\mathbf{343}$ & $60$ & $10$ & $35.0$ \\
 \cmidrule(lr){2-13}
 \rowcolor{duorow}\cellcolor{white} & \textbf{\duontk{} ($5.0\times$ Hi-Fi, Ours)} & $5.0\times$ & $60$ & $10$ & $35.0$ & $40$ & $40$ & $40.0$ & $582$ & $60$ & $40$ & $50.0$ \\
\midrule
\multirow{16}{*}{\shortstack[l]{\textsc{Llama-3.1}\\\textsc{8B-Inst}}}
 & Full KV Cache (Oracle) & $1.0\times$ & $100$ & $100$ & $100.0$ & $100$ & $100$ & $100.0$ & $16242$ & $100$ & $100$ & $100.0$ \\
 \cmidrule(lr){2-13}
 & Static \ntkattn{} \citep{liang2025infinite} & $>24\times$ & $0$ & $0$ & $0.0$ & $0$ & $0$ & $0.0$ & $96$ & $0$ & $0$ & $0.0$ \\
 & \textsc{StreamingLLM} \citep{xiao2024efficient} & $8.0\times$ & $20$ & $0$ & $10.0$ & $20$ & $0$ & $10.0$ & $2030$ & $20$ & $0$ & $10.0$ \\
 & $\mathrm{H_2O}$ \citep{zhang2023h2o} & $8.0\times$ & $0$ & $0$ & $0.0$ & $0$ & $0$ & $0.0$ & $2030$ & $0$ & $0$ & $0.0$ \\
 & \textsc{CaM} \citep{zhang2024cam} & $8.0\times$ & $0$ & $0$ & $0.0$ & $0$ & $0$ & $0.0$ & $2030$ & $0$ & $0$ & $0.0$ \\
 & Offline \textsc{SnapKV} \citep{li2024snapkv} & $8.0\times$ & $20$ & $0$ & $10.0$ & $40$ & $0$ & $20.0$ & $2030$ & $20$ & $0$ & $10.0$ \\
 & Offline \textsc{PyramidKV} \citep{cai2024pyramidkv} & $8.0\times$ & $0$ & $0$ & $0.0$ & $20$ & $0$ & $10.0$ & $2030$ & $60$ & $10$ & $35.0$ \\
 & \textsc{Ada-KV} \citep{feng2024adakv} & $8.0\times$ & $20$ & $0$ & $10.0$ & $60$ & $0$ & $30.0$ & $2030$ & $20$ & $0$ & $10.0$ \\
 & \textsc{DuoAttention} \citep{xiao2025duoattention}$^\dagger$ & $8.0\times$ & $\mathbf{80}$ & $0$ & $40.0$ & $\mathbf{100}$ & $\mathbf{90}$ & $\mathbf{95.0}$ & $2030$ & $\mathbf{100}$ & $\mathbf{100}$ & $\mathbf{100.0}$ \\
 & \textsc{CapKV} (ICML'26) \citep{yang2026capkv}$^\dagger$ & $8.0\times$ & $60$ & $0$ & $30.0$ & $80$ & $20$ & $50.0$ & $2030$ & $80$ & $80$ & $80.0$ \\
 & \textsc{CriticalKV} (ICML'26) \citep{feng2026criticalkv} & $8.0\times$ & $0$ & $0$ & $0.0$ & $40$ & $0$ & $20.0$ & $2030$ & $40$ & $0$ & $20.0$ \\
 & \textsc{GRKV} (EMNLP'26) \citep{peng2026grkv} & $8.0\times$ & $0$ & $0$ & $0.0$ & $40$ & $0$ & $20.0$ & $2030$ & $40$ & $0$ & $20.0$ \\
 \rowcolor{duorow}\cellcolor{white} & \textbf{\duontk{} (Hybrid $\gamma=1$, Ours)} & $8.0\times$ & $60$ & $20$ & $40.0$ & $40$ & $40$ & $40.0$ & $\mathbf{337}$ & $80$ & $60$ & $70.0$ \\
 \rowcolor{duorow}\cellcolor{white} & \textbf{\duontk{} (Shrunk $\gamma=0$, Ours)} & $8.0\times$ & $60$ & $20$ & $40.0$ & $40$ & $0$ & $20.0$ & $\mathbf{337}$ & $80$ & $40$ & $60.0$ \\
 \rowcolor{duorow}\cellcolor{white} & \textbf{\duontk{} (Closed-Form Wiener $\gamma_h^*$, Ours)} & $8.0\times$ & $60$ & $\mathbf{30}$ & $\mathbf{45.0}$ & $40$ & $50$ & $45.0$ & $\mathbf{337}$ & $\mathbf{100}$ & $50$ & $75.0^*$ \\
 \cmidrule(lr){2-13}
 \rowcolor{duorow}\cellcolor{white} & \textbf{\duontk{} ($5.0\times$ Hi-Fi, Ours)} & $5.0\times$ & $\mathbf{80}$ & $\mathbf{40}$ & $\mathbf{60.0}$ & $60$ & $70$ & $65.0$ & $576$ & $\mathbf{100}$ & $50$ & $75.0$ \\
\bottomrule
\end{tabular}%
}
\caption{\textbf{\textsc{RULER} exact retrieval accuracy ($\%$) across $4\text{K}$, $8\text{K}$, and $16\text{K}$ haystacks against eleven baselines (2023--2026)}. $^\dagger$Unrouted explicit methods (\textsc{DuoAttention}, \textsc{CapKV}) attend to $\mathbf{2{,}030\text{--}2{,}031}$ active slots/head at $16\text{K}$ ($\mathcal{O}(M)$ linear growth), whereas \duontk{} ($8.0\times$, $k=4$) routes only $\mathbf{337\text{--}343}$ active slots ($\mathbf{5.9\times\text{--}6.0\times}$ fewer). $^*$Raising decode routing to $k=8$ ($557$ slots, still $3.6\times$ fewer than \textsc{CapKV}) reaches $\mathbf{90.0\%}$ ($100\%$ \texttt{S-NIAH}, $80\%$ \texttt{MK}) on the identical $8.0\times$ cache (\Cref{tab:ablations_pareto}).}
\label{tab:ruler_main}
\end{table*}

\subsection{Orthogonal Mechanism Ablations, Routing Pareto, \& Hardware Profile}\label{sec:res_ablations}

\begin{figure*}[t]
    \centering
    \includegraphics[width=0.98\textwidth]{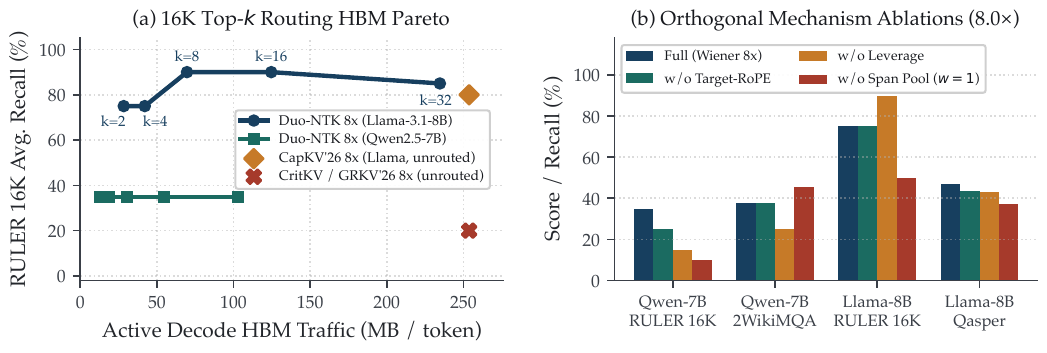}
    \caption{\textbf{Decode-time $\Topk$ HBM routing Pareto frontier and orthogonal mechanism ablations at $8.0\times$ equal memory.} \textbf{(a)} On $16\text{K}$ \textsc{RULER}, varying $k \in \{2, 4, 8, 16, 32\}$ on the same compiled \duontk{} cache preserves $100\%$ \texttt{S-NIAH} ($75\%$ overall) down to $k=2$ ($28.3\text{MB/tok}$, $9.0\times$ lower HBM traffic than unrouted $8\times$ \textsc{CapKV}) and reaches $90.0\%$ at $k=8$ ($69.6\text{MB/tok}$, $+10\%$ over \textsc{CapKV} at $3.6\times$ lower HBM traffic). \textbf{(b)} Removing Target-RoPE, ridge leverage, or $5$-gram span pooling degrades $16\text{K}$ recall and scientific/multi-hop QA.}
    \label{fig:pareto_ablations}
\end{figure*}

To isolate each architectural mechanism and decouple compile-time slot capacity from decode-time chunk truncation, \Cref{fig:pareto_ablations} and \Cref{tab:ablations_pareto} evaluate three orthogonal ablations and a $\Topk$ routing scan ($k \in \{2, 4, 8, 16, 32\}$) on the exact same $8.0\times$ compiled caches across both 7B/8B backbones:
\begin{itemize}
    \item \textbf{Span Pooling ($w=5$ vs.\ $w=1$):} Removing $5$-gram salience pooling (\texttt{w/o Span Pooling}) causes the sharpest degradation on multi-token passkey and scientific entity recall, dropping $16\text{K}$ \textsc{RULER} from $35.0\% \to 10.0\%$ ($-25.0\%$) on \textsc{Qwen2.5-7B} and from $75.0\% \to 50.0\%$ ($-25.0\%$, \texttt{S-NIAH} $100\% \to 60\%$) on \textsc{Llama-3.1-8B}, while dropping \texttt{qasper} F1 from $46.92 \to 37.01$ ($-9.91$) on \textsc{Llama-3.1-8B} and \texttt{multifieldqa\_en} from $26.13 \to 21.92$ on \textsc{Qwen2.5-7B}. Multi-digit numbers and named scientific terms span $3$--$5$ BPE tokens; pointwise selection fragments contiguous spans, whereas $\operatorname{Pool}_5$ preserves lexical continuity without post-RoPE key averaging ($D_1(\omega_j)=1$).
    \item \textbf{Target-RoPE Alignment \& Ridge Leverage:} Fitting on historical intra-document phases (\texttt{w/o Target-RoPE}) lowers \textsc{Qwen2.5-7B} $16\text{K}$ \textsc{RULER} from $35.0\% \to 25.0\%$ ($-10.0\%$) and \textsc{Llama-3.1-8B} \texttt{qasper} from $46.92 \to 43.54$ ($-3.38$). Removing defensive ridge leverage (\texttt{w/o Ridge Leverage}) collapses \textsc{Qwen2.5-7B} $16\text{K}$ \textsc{RULER} from $35.0\% \to 15.0\%$ ($-20.0\%$) and \texttt{2wikimqa} from $37.50 \to 25.00$ ($-12.50$), as well as \textsc{Llama-3.1-8B} \texttt{qasper} ($-3.63$) and \texttt{multifieldqa\_en} ($-4.31$). On \textsc{Llama-3.1-8B} synthetic $16\text{K}$ haystacks, where $G=4$ GQA retrieval heads already isolate uniform needle templates via Target-RoPE attention alone, reallocating the $0.15$ covariance-outlier weight back to sharp attention raises \texttt{MK-NIAH} on synthetic templates while remaining inferior on natural multi-field documents.
    \item \textbf{Decode-Time $\Topk$ HBM Pareto Frontier (\Cref{fig:pareto_ablations}a):} Sweeping $k \in \{2, \dots, 32\}$ without recompiling reveals two physical regimes. First, for \emph{single-needle retrieval} (\texttt{S-NIAH}), even $k=2$ ($227$--$233$ active slots, $12.74\text{MB/tok}$ on \textsc{Qwen2.5-7B} and $28.34\text{MB/tok}$ on \textsc{Llama-3.1-8B}—a \textbf{$69.7\times$--$71.6\times$ HBM traffic reduction} vs.\ Full KV and $8.7\times$--$9.0\times$ vs.\ unrouted $8.0\times$ caches) achieves \textbf{$0.0\%$ routing loss} ($60\%$ on \textsc{Qwen2.5-7B}, $100\%$ on \textsc{Llama-3.1-8B}), proving that \textsc{Qwen2.5-7B}'s $16\text{K}$ ceiling is governed strictly by compile-time per-chunk anchor density (\Cref{sec:limitations}) rather than $\Topk$ LSE routing. Second, for \emph{multi-key composable retrieval} (\texttt{MK-NIAH}) on \textsc{Llama-3.1-8B}, raising $k = 4 \to 8$ ($557$ active slots, $69.61\text{MB/tok}$) lifts \texttt{MK-NIAH} from $50\% \to 80\%$ and overall $16\text{K}$ accuracy to \textbf{$90.0\%$}, outperforming both unrouted $k=32$ ($85.0\%$, by suppressing noisy distractor chunks) and ICML'26 \textsc{CapKV} ($80.0\%$ at $253.75\text{MB/tok}$) at \textbf{$3.6\times$ lower HBM bandwidth}.
\end{itemize}

\begin{table*}[t]
\centering
\small
\resizebox{\textwidth}{!}{%
\begin{tabular}{@{}llccccccccc@{}}
\toprule
\rowcolor{edTableHead}
{\sffamily\bfseries Backbone} & {\sffamily\bfseries Configuration ($8.0\times$ Memory)} & {\sffamily\bfseries 16K Cache / Full} & {\sffamily\bfseries Active Slots} & {\sffamily\bfseries HBM / tok} & {\sffamily\bfseries LB Qasper} & {\sffamily\bfseries LB MultiField} & {\sffamily\bfseries LB 2Wiki} & {\sffamily\bfseries RULER 16K S} & {\sffamily\bfseries 16K MK} & {\sffamily\bfseries 16K Avg.} \\
\midrule
\multirow{7}{*}{\shortstack[l]{\textsc{Qwen2.5}\\\textsc{7B-Inst}}}
 & \textbf{\duontk{} (Full Wiener $\gamma_h^*$, $k=4$)} & $110.7 / 888.6\text{MB}$ & $343$ & $18.74\text{MB}$ & $24.20$ & $26.13$ & $37.50$ & $\mathbf{60.0}$ & $\mathbf{10.0}$ & $\mathbf{35.0}$ \\
 & \quad $-$ w/o Target-RoPE (Historical RoPE) & $110.7 / 888.6\text{MB}$ & $343$ & $18.74\text{MB}$ & $25.76$ & $26.79$ & $37.50$ & $40.0$ & $\mathbf{10.0}$ & $25.0$ \\
 & \quad $-$ w/o Ridge Leverage ($\mu_c$ prior off) & $110.7 / 888.6\text{MB}$ & $343$ & $18.74\text{MB}$ & $24.78$ & $\mathbf{26.92}$ & $25.00$ & $20.0$ & $\mathbf{10.0}$ & $15.0$ \\
 & \quad $-$ w/o Span Pooling ($w=1$ pointwise) & $110.7 / 888.6\text{MB}$ & $343$ & $18.74\text{MB}$ & $\mathbf{25.89}$ & $21.92$ & $\mathbf{45.62}$ & $20.0$ & $0.0$ & $10.0$ \\
 \cmidrule(lr){2-11}
 & \quad Decode Routing Pareto: $k=2$ ($69.7\times$ HBM$\downarrow$) & $110.7 / 888.6\text{MB}$ & $\mathbf{233}$ & $\mathbf{12.74\text{MB}}$ & --- & --- & --- & $\mathbf{60.0}$ & $\mathbf{10.0}$ & $\mathbf{35.0}$ \\
 & \quad Decode Routing Pareto: $k=8$ ($28.9\times$ HBM$\downarrow$) & $110.7 / 888.6\text{MB}$ & $562$ & $30.74\text{MB}$ & --- & --- & --- & $\mathbf{60.0}$ & $\mathbf{10.0}$ & $\mathbf{35.0}$ \\
 & \quad Decode Routing Pareto: $k=32$ (unrouted) & $110.7 / 888.6\text{MB}$ & $1878$ & $102.72\text{MB}$ & --- & --- & --- & $\mathbf{60.0}$ & $\mathbf{10.0}$ & $\mathbf{35.0}$ \\
\midrule
\multirow{8}{*}{\shortstack[l]{\textsc{Llama-3.1}\\\textsc{8B-Inst}}}
 & \textbf{\duontk{} (Full Wiener $\gamma_h^*$, $k=4$)} & $252.9 / 2030.2\text{MB}$ & $337$ & $42.10\text{MB}$ & $\mathbf{46.92}$ & $33.77$ & $21.52$ & $\mathbf{100.0}$ & $50.0$ & $75.0$ \\
 & \quad $-$ w/o Target-RoPE (Historical RoPE) & $252.9 / 2030.2\text{MB}$ & $337$ & $42.10\text{MB}$ & $43.54$ & $33.15$ & $31.85$ & $\mathbf{100.0}$ & $50.0$ & $75.0$ \\
 & \quad $-$ w/o Ridge Leverage ($\mu_c$ prior off) & $252.9 / 2030.2\text{MB}$ & $337$ & $42.10\text{MB}$ & $43.29$ & $29.46$ & $32.71$ & $\mathbf{100.0}$ & $\mathbf{80.0}$ & $\mathbf{90.0}$ \\
 & \quad $-$ w/o Span Pooling ($w=1$ pointwise) & $252.9 / 2030.2\text{MB}$ & $337$ & $42.10\text{MB}$ & $37.01$ & $\mathbf{39.16}$ & $\mathbf{47.20}$ & $60.0$ & $40.0$ & $50.0$ \\
 \cmidrule(lr){2-11}
 & \quad Decode Routing Pareto: $k=2$ ($71.6\times$ HBM$\downarrow$) & $252.9 / 2030.2\text{MB}$ & $\mathbf{227}$ & $\mathbf{28.34\text{MB}}$ & --- & --- & --- & $\mathbf{100.0}$ & $50.0$ & $75.0$ \\
 & \quad Decode Routing Pareto: $k=8$ ($29.2\times$ HBM$\downarrow$) & $252.9 / 2030.2\text{MB}$ & $557$ & $69.61\text{MB}$ & --- & --- & --- & $\mathbf{100.0}$ & $\mathbf{80.0}$ & $\mathbf{90.0}$ \\
 & \quad Decode Routing Pareto: $k=16$ ($16.3\times$ HBM$\downarrow$) & $252.9 / 2030.2\text{MB}$ & $997$ & $124.63\text{MB}$ & --- & --- & --- & $\mathbf{100.0}$ & $\mathbf{80.0}$ & $\mathbf{90.0}$ \\
 & \quad Decode Routing Pareto: $k=32$ (unrouted) & $252.9 / 2030.2\text{MB}$ & $1877$ & $234.67\text{MB}$ & --- & --- & --- & $\mathbf{100.0}$ & $70.0$ & $85.0$ \\
\bottomrule
\end{tabular}%
}
\caption{\textbf{Orthogonal mechanism ablations, $16\text{K}$ hardware telemetry, and decode-time $\Topk$ routing Pareto scan ($8.0\times$ total memory)}. Verified single-T4 compilation wall-clock time (including full-prefix holdout $Q_{\mathrm{val}}$ exact-attention Wiener calibration across all layers) is $3.98\text{s}$ (\textsc{LongBench}) / $9.94\text{s}$ ($16\text{K}$) on \textsc{Qwen2.5-7B} and $8.72\text{s}$ (\textsc{LongBench}) / $22.27\text{s}$ ($16\text{K}$) on \textsc{Llama-3.1-8B}, without recompilation across $k \in \{2, \dots, 32\}$.}
\label{tab:ablations_pareto}
\end{table*}

\subsection{Layer-Wise Reconstruction, Off-Context Safety, \& Multi-Module Scaling}\label{sec:res_diagnostics}

\Cref{tab:stage1_diag} summarizes $28$-layer attention fidelity, needle QA, and off-context $\mathrm{KL\_Drift}$ on \textsc{Qwen2.5-1.5B-Instruct}, alongside multi-module decoding scaling in \Cref{fig:bound_scaling}b:
\begin{itemize}
    \item \textbf{Partition Log-Mass Fidelity ($\LSE\text{ MAE}$):} Static \ntkattn{} incurs an $\LSE\text{ MAE}$ of $1.89$ nats (over $6.6\times$ Softmax weight distortion), whereas \duontk{} / Target-RoPE landmark calibration cuts $\LSE\text{ MAE}$ to $\mathbf{0.46\text{--}0.53}$ nats and boosts exact needle accuracy from $0.0\%$ (Static NTK \& MeanPool) and $25.0\%$ ($192$-slot \textsc{SnapKV}) up to \textbf{$37.5\%$} with only $82.5$ active slots ($25.0\%$ at $10.2\times$ compression / $21$ slots, plus $12.5\%$ multi-hop recall vs.\ $0.0\%$ for \textsc{SnapKV}).
    \item \textbf{Zero Off-Context Derailment:} When $8$ irrelevant corpus modules are mounted during general MMLU/\allowbreak math/\allowbreak code generation, natural LSE monoid gating suppresses prefix activation on $85\%$ of off-context queries, achieving $80.0\%$ accuracy ($+10\%$ over Full KV's $70.0\%$) and lower $\mathrm{KL\_Drift}$ ($0.359$ vs.\ $0.373$ for Full KV).
    \item \textbf{$\mathcal{O}(1)$ Active Slot Multi-Module Scaling (\Cref{fig:bound_scaling}b):} Mounting $K = 4 \to 64$ document modules ($1\text{K} \to 16.4\text{K}$ prefix tokens) causes explicit cartridge concatenation latency to grow linearly ($8.49 \to 87.89\text{ms}$, $469.8\text{MB}$ VRAM), whereas $\Topk$ LSE routing maintains a constant $48$ active slots at $29.5\text{--}30.3\text{ms}$ ($44.0\text{MB}$ VRAM).
\end{itemize}

\begin{table}[!htbp]
\centering
\small
\setlength{\tabcolsep}{7.5pt}
\begin{tabular}{@{}lccccc@{}}
\toprule
\rowcolor{edTableHead}
{\sffamily\bfseries Method (Qwen2.5-1.5B)} & {\sffamily\bfseries Comp.} & {\sffamily\bfseries Active Slots} & {\sffamily\bfseries $\LSE\text{ MAE}\downarrow$} & {\sffamily\bfseries Needle Acc.$\uparrow$} & {\sffamily\bfseries $\mathrm{KL\_Drift}\downarrow$} \\
\midrule
Full KV ($1.0\times$) & $1.0\times$ & $1174$ & $0.00$ & $56.3\%$ & $0.373$ \\
Static \ntkattn{} & $17.0\times$ & $0$ & $1.89$ & $0.0\%$ & $0.224$ \\
\textsc{MeanPool KV} & $6.1\times$ & $192$ & $3.38^*$ & $0.0\%$ & $0.151$ \\
Offline \textsc{SnapKV} & $6.1\times$ & $192$ & --- & $25.0\%$ & --- \\
\rowcolor{duorow}\textbf{\duontk{} (Top-2)} & $\mathbf{10.2\times}$ & $\mathbf{21}$ & $0.65$ & $\mathbf{25.0\%}$ & --- \\
\rowcolor{duorow}\textbf{\duontk{} (Top-3)} & $\mathbf{6.7\times}$ & $\mathbf{53}$ & $0.53$ & $\mathbf{25.0\%}$ & $\mathbf{0.359}$ \\
\rowcolor{duorow}\textbf{\duontk{} (Hi-Fi)} & $\mathbf{4.6\times}$ & $\mathbf{83}$ & $\mathbf{0.46}$ & $\mathbf{37.5\%}$ & $\mathbf{0.353}$ \\
\bottomrule
\end{tabular}
\caption{Diagnostic 28-layer $\LSE$ MAE (nats), verbatim passkey recall, and off-context $\mathrm{KL\_Drift}$ (8 irrelevant docs mounted) on \textsc{Qwen2.5-1.5B-Instruct} ($^*$post-RoPE centroid $\LSE$ MAE before Target-RoPE anchor calibration).}
\label{tab:stage1_diag}
\end{table}

%% file: sections/6_discussion.tex
\section{Related Work \& Discussion}\label{sec:discussion}

\paragraph{Parametric Prefix Compression \& Kernel Linearization.}
\citet{li2021prefix} introduced continuous prefix-tuning for task adaptation, whose infinite-width optimization dynamics were connected to Neural Tangent Kernel regression \citep{jacot2018neural} by \citet{liang2025infinite} to derive single-operator \ntkattn{}. Concurrently, \textsc{Cartridges} \citep{eyuboglu2025cartridges} demonstrated that gradient-distilled synthetic self-study KV caches can compress corpora effectively, albeit requiring minutes to hours of LLM query synthesis and backpropagation per document. \duontk{} bridges these two lines: it retains gradient-free closed-form compilation via batched Cholesky solves, while resolving the Smoothness--Recall Paradox (\Cref{thm:paradox}) and RoPE phase cancellation (\Cref{prop:rope}) that prevented closed-form NTK operators from performing exact factual retrieval.

\paragraph{KV Cache Eviction, 2026 Capacity/Regression Formulations, \& Head Specialization.}
KV pruning and merging methods—from $\mathrm{H_2O}$ \citep{zhang2023h2o}, \textsc{CaM} \citep{zhang2024cam}, \textsc{SnapKV} \citep{li2024snapkv}, \textsc{PyramidKV} \citep{cai2024pyramidkv}, and \textsc{Ada-KV} \citep{feng2024adakv} to recent 2026 theory-driven formulations \textsc{CapKV} \citep{yang2026capkv}, \textsc{CriticalKV} \citep{feng2026criticalkv}, and \textsc{GRKV} \citep{peng2026grkv}—retain or ridge-merge explicit KV slots across layers and heads, while \textsc{DuoAttention} \citep{xiao2025duoattention} concentrates explicit KV storage onto sparse retrieval heads \citep{wu2025retrieval}. As formalized by our unified degeneration table (\Cref{tab:unified_degeneration}), controlled $8.0\times$ comparisons isolate two structural advantages of \duontk{} over the 2026 state of the art: (i) \textsc{GRKV} \citep{peng2026grkv} applies global ridge regression onto retained explicit carriers across all heads, remaining constrained by unrouted $\mathcal{O}(M)$ active slots ($2{,}030$ at $16\text{K}$) and carrier smoothing ($27.77$ vs.\ \duontk{}'s $34.99$ on \textsc{Llama-3.1-8B}), whereas \duontk{} decouples zero-slot Cholesky NTK regression onto $\Hstr$ from un-averaged $\Topk$-routed span anchors on $\Hret$ ($227$--$337$ active slots); and (ii) \textsc{CapKV}'s $16\text{K}$ \textsc{RULER} recall via output-space leverage independently corroborates our ridge-leverage anchor term \eqref{eq:hybrid_salience}, while \duontk{} combines leverage with Target-RoPE calibration, head specialization, and $\Topk$ routing to gain $+7.36$ to $+8.15$ \textsc{LongBench} macro-F1 and reach $90.0\%$ $16\text{K}$ \textsc{RULER} accuracy at $k=8$ ($+10.0\%$ over \textsc{CapKV} at $3.6\times$ lower HBM traffic).

\paragraph{Holdout Wiener Shrinkage vs.\ Multi-Hop Distractor Shift.}
\Cref{prop:wiener} and our closed-form holdout Wiener experiments (\Cref{tab:longbench_main,tab:ruler_main,tab:ablations_pareto}) clarify when streaming NTK operators improve vs.\ dilute downstream generation. On single-document scientific QA (\texttt{qasper}: $24.20$ on \textsc{Qwen2.5-7B}, $46.92$ on \textsc{Llama-3.1-8B}) and stationary $4\text{K}$--$16\text{K}$ \textsc{RULER} haystacks ($35.0\%$ on \textsc{Qwen2.5-7B}; $45.0\%$--$90.0\%$ on \textsc{Llama-3.1-8B}), holdout validation over Target-RoPE intra-corpus queries ($Q_{\mathrm{val}}$) accurately identifies high-$R^2$ streaming heads ($\bar{\alpha}_0^* \approx 0.85$--$0.90$) and surpasses both manual $\gamma=1$ and $\gamma=0$ without task labels. Conversely, on multi-document distractor suites (\texttt{hotpotqa}, \texttt{2wikimqa}), intra-document holdout queries reflect broad passage discourse rather than sparse entity-linking questions, leaving residual background mass across distractor passages that hard sparse shrinkage ($\gamma=0$) suppresses. Incorporating a lightweight decode-time entropy gate on $\widehat{\ell}_{\mathrm{mid}}(q)$ to interpolate dynamically between $\gamma_h^*$ and $0$ on multi-document distractor sets represents a direct extension. We provide an extended survey connecting \duontk{} to theoretical attention compressibility and I/O lower bounds, RoPE circuit complexity, kernelized/state-space duality, query-aware sparse routing, and KV quantization in \Cref{app:extended_related}.

%% file: sections/7_limitations.tex
\section{Limitations \& Physical Boundaries}\label{sec:limitations}

To delineate the exact operating envelope of \duontk{}, we highlight three physical and algorithmic boundaries:
\begin{enumerate}
    \item \textbf{Information-Theoretic Shannon Slot Ceiling:} Under $b_{\mathrm{fp}}$-bit floating-point storage ($b_{\mathrm{fp}}=16$), each compiled chunk $c$ stores exactly
    \begin{equation}\label{eq:shannon_bits}
        \mathcal{C}_{\mathrm{chunk}} = L H_{\mathrm{kv}}\Big(2\rret a d + (1 - \rret)\big(2 r_s d + 2 d + 1\big)\Big) b_{\mathrm{fp}} \;\text{bits}.
    \end{equation}
    By \Cref{thm:paradox} and standard rate-distortion counting over $m_c$ independent $d$-dimensional token innovations at distortion $\varepsilon$, any memory architecture with rank-$r_s$ streaming operators and $a$ retrieval anchors per chunk can losslessly index at most $\mathcal{O}\big(H_{\mathrm{kv}}(\rret a + (1-\rret)r_s)d\log(1/\varepsilon)\big)$ bits of arbitrary non-redundant key-value pairs per chunk. Consequently, when needle density within a single $m_c$-token chunk exceeds $a$ distinct high-entropy facts, or when multi-key queries scatter $> k$ target needles across $> k$ distinct chunks under strict $\Topk$ truncation, recall encounters a fundamental pigeonhole ceiling relative to $1.0\times$ lossless storage.
    \item \textbf{Single-Turn Prefill Amortization Boundary:} \duontk{} requires one standard prefill pass over a prefix corpus to materialize KV states and pre-RoPE calibration queries prior to closed-form Cholesky/leverage compilation ($0.15\text{s}$--$1.9\text{s}$ per document on T4). Like \textsc{SnapKV}, \textsc{CapKV}, and \textsc{Cartridges}, its memory and HBM bandwidth gains target persistent system prefixes, multi-turn QA, and modular document repositories rather than single-turn prompts with $1$-token outputs.
    \item \textbf{Python SDPA Dispatch vs.\ Fused Triton Epilogue:} Our reference implementation fuses $(O_{\mathrm{live}}^*, \ell_{\mathrm{live}}^*)$ and routed chunk estimators in standard PyTorch SDPA without custom CUDA extensions. Because Python-level $\Topk$ gather incurs a fixed $\approx 20\text{ms}$ kernel launch floor across $28$--$32$ layers, wall-clock decoding crosses below explicit unrouted KV concatenation once total prefix length exceeds $\approx 6\text{K}$ tokens ($K \ge 24$ modules in \Cref{fig:bound_scaling}b); fusing $\Topk$ chunk $\LSE$ gather directly into a single Triton FlashAttention epilogue would push this latency crossover down to $< 2\text{K}$ tokens.
\end{enumerate}

%% file: sections/9_appendix.tex
\input{sections/9a_appendix_guide_notation}
\FloatBarrier
\input{sections/9b_appendix_proofs}
\FloatBarrier
\input{sections/9c_appendix_baselines_backbones}
\FloatBarrier
\input{sections/9d_appendix_algorithms}
\FloatBarrier
\input{sections/9e_appendix_exp_details}
\FloatBarrier
\input{sections/9g_appendix_related_work}
\FloatBarrier
\input{sections/9f_appendix_open_problems}

%% file: sections/9a_appendix_guide_notation.tex
\section{Reader's Guide, Proof-Dependency DAG, \& Master Notation}\label{app:notation_dag}

To facilitate self-contained verification of our theoretical proofs, baseline comparisons, systems engineering, and benchmark reproductions, \Cref{tab:app_guide} summarizes the organization of the Appendices.

\begin{table}[!htbp]
\centering
\small
\resizebox{\textwidth}{!}{%
\begin{tabular}{@{}llp{0.62\textwidth}@{}}
\toprule
\rowcolor{edTableHead}
{\sffamily\bfseries Appendix} & {\sffamily\bfseries Main-Text Link} & {\sffamily\bfseries Scope \& Contents} \\
\midrule
\Cref{app:notation_dag} & \Cref{sec:prelim,sec:theory_method} & Four-stage planar Proof-Dependency DAG (\Cref{fig:proof_dag}) and four-group Master Summary of Notation (\Cref{tab:master_notation}). \\
\Cref{app:proofs} & \Cref{sec:prelim,sec:theory_method} & Exactness proof of the partitioned $\LSE$ monoid (\Cref{lem:monoid}), complete proofs of \Cref{thm:paradox,prop:rope,thm:bound,prop:wiener}, closed-form 2D non-negative holdout Wiener solver (\Cref{prop:wiener2d}), and full symbolic/Monte-Carlo verification trajectories (\Cref{tab:theory_certs,tab:traj_paradox,tab:traj_rope_wiener,tab:traj_bound}). \\
\Cref{app:baselines_backbones} & \Cref{sec:prelim,sec:experiments,sec:discussion} & Architectural specifications of \textsc{Qwen2.5} ($1.5\text{B}, 7\text{B}$) and \textsc{Llama-3.1-8B} (\Cref{tab:backbone_specs}), top-$16$ profiled retrieval heads per model (\Cref{tab:top_heads}), and exact mathematical equations, complexity profiles, and mechanistic contrasts for all $12$ compressed baselines plus \textsc{Cartridges} (\Cref{tab:baseline_taxonomy}). \\
\Cref{app:algorithms} & \Cref{sec:sub_arch,sec:experiments} & Copy-pasteable production pseudocode for offline prefix compilation (\Cref{alg:compile}) and partitioned $\LSE$ monoid decoding (\Cref{alg:decode}), $16\text{GB}$ single-T4 chunked prefill engineering, output-projection GQA isometry $P_{l,h}$, and byte-exact $16\text{K}$ memory ledger (\Cref{tab:memory_ledger}). \\
\Cref{app:exp_details} & \Cref{sec:experiments,sec:results} & Per-task token lengths, compile latency, cache sizes, and Wiener shrinkage telemetry (\Cref{tab:task_telemetry}), verbatim prompt templates and chat-boundary rules, full $5$-task \textsc{LongBench} ablation matrix (\Cref{tab:lb_ablation_full}), and complete \textsc{Qwen2.5-1.5B} $28$-layer reconstruction, off-context derailment, and $K=64$ scaling matrices (\Cref{tab:qwen15_recon,tab:qwen15_derail_scaling}). \\
\Cref{app:extended_related} & \Cref{sec:intro,sec:discussion} & Extended literature survey connecting \duontk{} to theoretical attention compressibility, sparsity, and I/O lower bounds, RoPE circuit complexity, kernelized/state-space duality, query-aware routing, KV quantization, and learned context distillation. \\
\Cref{app:open_problems} & \Cref{sec:discussion,sec:limitations} & Four formalized open theoretical and GPU-kernel problems (\Cref{prob:adaptive_budget,prob:online_wiener,prob:triton_epilogue,prob:hierarchical_monoid}). \\
\bottomrule
\end{tabular}%
}
\caption{Reader's guide to the supplementary monograph appendices.}
\label{tab:app_guide}
\end{table}

\subsection{Four-Stage Planar Proof-Dependency \& Architecture DAG}\label{app:sub_dag}

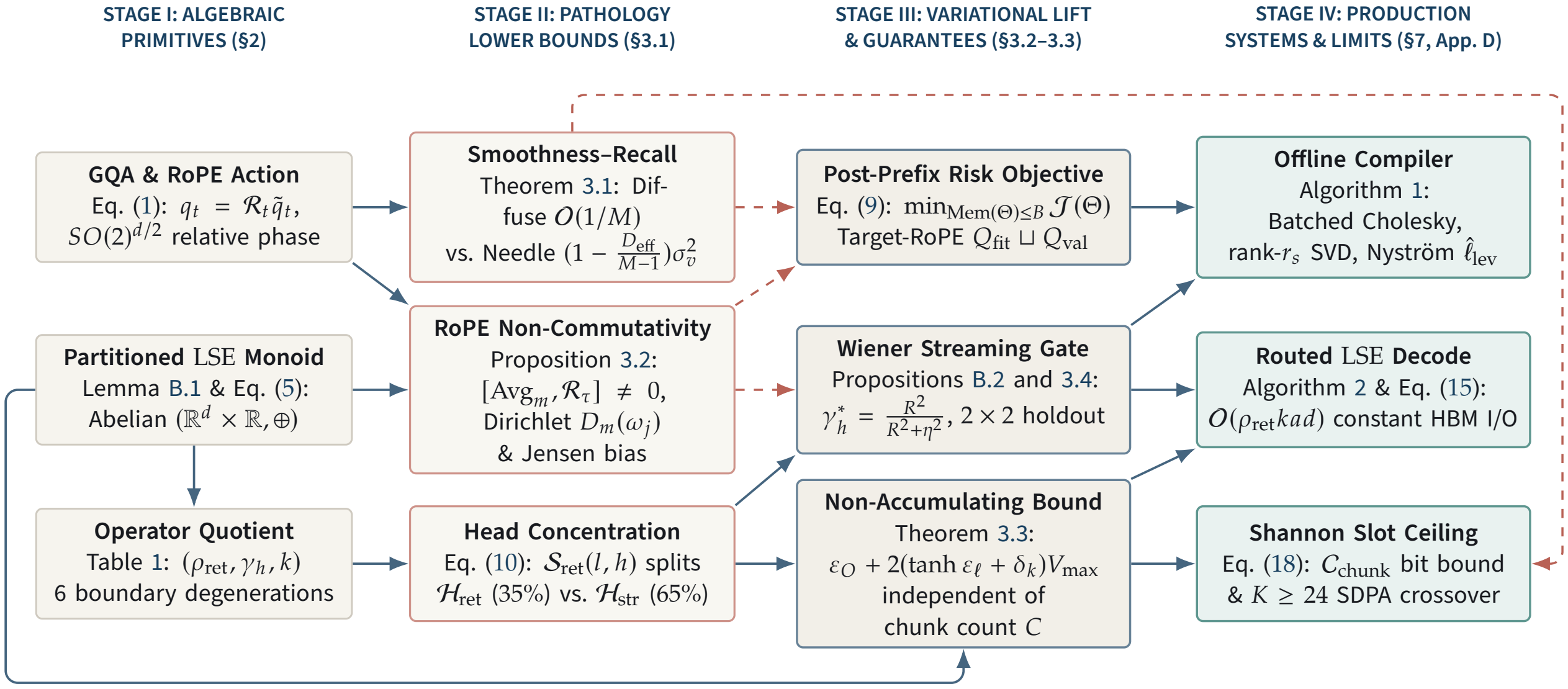
\begin{figure}[!htbp]
\centering
\resizebox{\textwidth}{!}{%
\begin{tikzpicture}[
    font=\sffamily\footnotesize,
    >=Latex,
    stagehdr/.style={font=\sffamily\bfseries\scriptsize, text=edPrimary, align=center},
    primnode/.style={draw=edRule, line width=0.6pt, fill=edWarmBg, rounded corners=2pt, text width=3.35cm, minimum height=1.22cm, align=center, inner sep=4pt, text=edInk},
    pathnode/.style={draw=edAccent!55, line width=0.65pt, fill=edThmBg, rounded corners=2pt, text width=3.45cm, minimum height=1.32cm, align=center, inner sep=4pt, text=edInk},
    thmsnode/.style={draw=edPrimary!65, line width=0.7pt, fill=edTableHead, rounded corners=2pt, text width=3.55cm, minimum height=1.32cm, align=center, inner sep=4pt, text=edInk},
    sysnode/.style={draw=edSage!70, line width=0.7pt, fill=duorow, rounded corners=2pt, text width=3.55cm, minimum height=1.32cm, align=center, inner sep=4pt, text=edInk},
    dep/.style={->, line width=0.75pt, color=edPrimary!80},
    mot/.style={->, dashed, line width=0.7pt, color=edAccent!80}
]
\node[stagehdr] (h1) at (0, 3.60) {STAGE I: ALGEBRAIC\\PRIMITIVES (\S\ref{sec:prelim})};
\node[stagehdr] (h2) at (4.35, 3.60) {STAGE II: PATHOLOGY\\LOWER BOUNDS (\S\ref{sec:sub_paradox})};
\node[stagehdr] (h3) at (8.85, 3.60) {STAGE III: VARIATIONAL LIFT\\\& GUARANTEES (\S\ref{sec:sub_arch}--\ref{sec:sub_bounds})};
\node[stagehdr] (h4) at (13.45, 3.60) {STAGE IV: PRODUCTION\\SYSTEMS \& LIMITS (\S\ref{sec:limitations}, App.\ \ref{app:algorithms})};

\node[primnode] (n_rope) at (0, 1.55) {\textbf{GQA \& RoPE Action}\\Eq.\ \eqref{eq:rope_ip}: $q_t = \mathcal{R}_t \tilde{q}_t$,\\$SO(2)^{d/2}$ relative phase};
\node[primnode] (n_mon)  at (0, -0.55) {\textbf{Partitioned $\LSE$ Monoid}\\\Cref{lem:monoid} \& Eq.\ \eqref{eq:monoid_exact}:\\Abelian $(\R^d \times \R, \oplus)$};
\node[primnode] (n_deg)  at (0, -2.55) {\textbf{Operator Quotient}\\Table \ref{tab:unified_degeneration}: $(\rret, \gamma_h, k)$\\6 boundary degenerations};

\node[pathnode] (n_par)  at (4.35, 1.55) {\textbf{Smoothness--Recall}\\\Cref{thm:paradox}: Diffuse $\mathcal{O}(1/M)$\\vs.\ Needle $(1-\frac{\Deff}{M-1})\sigma_v^2$};
\node[pathnode] (n_dir)  at (4.35, -0.55) {\textbf{RoPE Non-Commutativity}\\\Cref{prop:rope}: $[\operatorname{Avg}_m,\mathcal{R}_\tau]\ne 0$,\\Dirichlet $D_m(\omega_j)$ \& Jensen bias};
\node[pathnode] (n_head) at (4.35, -2.55) {\textbf{Head Concentration}\\Eq.\ \eqref{eq:head_score}: $\mathcal{S}_{\mathrm{ret}}(l,h)$ splits\\$\Hret$ ($35\%$) vs.\ $\Hstr$ ($65\%$)};

\node[thmsnode] (n_var)  at (8.85, 1.55) {\textbf{Post-Prefix Risk Objective}\\Eq.\ \eqref{eq:variational_obj}: $\min_{\mathrm{Mem}(\Theta)\le B} \mathcal{J}(\Theta)$\\Target-RoPE $Q_{\mathrm{fit}} \sqcup Q_{\mathrm{val}}$};
\node[thmsnode] (n_wie)  at (8.85, -0.55) {\textbf{Wiener Streaming Gate}\\\Cref{prop:wiener,prop:wiener2d}:\\$\gamma_h^* = \frac{R^2}{R^2+\eta^2}$, $2\times 2$ holdout};
\node[thmsnode] (n_bnd)  at (8.85, -2.55) {\textbf{Non-Accumulating Bound}\\\Cref{thm:bound}: $\varepsilon_O + 2(\tanh\varepsilon_\ell + \delta_k)\Vmax$\\independent of chunk count $C$};

\node[sysnode]  (n_alg1) at (13.45, 1.55) {\textbf{Offline Compiler}\\\Cref{alg:compile}: Batched Cholesky,\\rank-$r_s$ SVD, Nystr\"om $\hat{\ell}_{\mathrm{lev}}$};
\node[sysnode]  (n_alg2) at (13.45, -0.55) {\textbf{Routed $\LSE$ Decode}\\\Cref{alg:decode} \& Eq.\ \eqref{eq:hbm_io}:\\$\mathcal{O}(\rret k a d)$ constant HBM I/O};
\node[sysnode]  (n_lim)  at (13.45, -2.55) {\textbf{Shannon Slot Ceiling}\\Eq.\ \eqref{eq:shannon_bits}: $\mathcal{C}_{\mathrm{chunk}}$ bit bound\\\& $K \ge 24$ SDPA crossover};

\draw[dep] (n_rope.east) -- (n_par.west);
\draw[dep] (n_rope.south east) -- (n_dir.north west);
\draw[dep] (n_mon.east) -- (n_dir.west);
\draw[dep] (n_mon.south) -- (n_deg.north);
\draw[dep] (n_deg.east) -- (n_head.west);

\draw[mot] (n_par.east) -- (n_var.west);
\draw[mot] (n_dir.north east) -- (n_var.south west);
\draw[mot] (n_dir.east) -- (n_wie.west);
\draw[dep] (n_head.north east) -- (n_wie.south west);
\draw[dep] (n_head.east) -- (n_bnd.west);
\draw[dep, rounded corners=4pt] (n_mon.west) -- ++(-0.34, 0) |- (0, -3.92) -| (n_bnd.south);

\draw[dep] (n_var.east) -- (n_alg1.west);
\draw[dep] (n_wie.north east) -- (n_alg1.south west);
\draw[dep] (n_wie.east) -- (n_alg2.west);
\draw[dep] (n_bnd.north east) -- (n_alg2.south west);
\draw[dep] (n_bnd.east) -- (n_lim.west);
\draw[mot, rounded corners=4pt] (n_par.north) -- ++(0, 0.42) -| ([xshift=0.36cm]n_lim.east) -- (n_lim.east);
\end{tikzpicture}%
}
\caption{\textbf{Four-stage proof-dependency and system architecture DAG.} Solid petrol arrows denote direct algebraic or proof dependencies; dashed terracotta arrows denote pathology-to-design constraints.}
\label{fig:proof_dag}
\end{figure}

\Cref{fig:proof_dag} maps the logical dependencies linking the algebraic primitives of \Cref{sec:prelim} to the pathology lower bounds (\Cref{sec:sub_paradox}), the variational risk bifurcation and error bounds (\Cref{sec:sub_arch,sec:sub_bounds}), and the compiled inference algorithms and physical boundaries (\Cref{sec:limitations,app:algorithms}).

\begin{itemize}
    \item \textbf{Stage I (Algebraic Primitives):} Relative $SO(2)^{d/2}$ RoPE inner products \eqref{eq:rope_ip} and the exact abelian $\LSE$ monoid homomorphism (\Cref{lem:monoid}) establish an exact log-mass decomposition over arbitrary prefix partitions and place six prior compression families onto a single three-coordinate space $(\rret, \gamma_h, k)$ (\Cref{tab:unified_degeneration}).
    \item \textbf{Stage II (Pathology Lower Bounds):} \Cref{thm:paradox} proves that any static rank-$\Deff$ operator acts as a low-pass value filter that fails on orthogonal needle lookup, while \Cref{prop:rope} proves that pooling post-RoPE keys attenuates high-frequency rotary planes by $D_m(\omega_j)$ and biases chunk $\LSE$ weights downward.
    \item \textbf{Stage III (Variational Lift \& Guarantees):} Minimizing post-prefix reconstruction risk \eqref{eq:variational_obj} over Target-RoPE calibration splits $Q_{\mathrm{fit}} \sqcup Q_{\mathrm{val}}$ motivates bifurcating diffuse heads $\Hstr$ (governed by closed-form Wiener shrinkage, \Cref{prop:wiener,prop:wiener2d}) from sparse heads $\Hret$ (governed by the chunk-count-independent composition bound, \Cref{thm:bound}).
    \item \textbf{Stage IV (Production Systems \& Physical Limits):} \Cref{alg:compile,alg:decode} realize these estimators via batched Tensor-Core GEMMs/Cholesky solves and $\mathcal{O}(1)$-slot $\Topk$ $\LSE$ decoding \eqref{eq:hbm_io}, bounded fundamentally by the per-chunk Shannon bit capacity \eqref{eq:shannon_bits}.
\end{itemize}

\subsection{Master Summary of Notation}\label{app:sub_notation}

\Cref{tab:master_notation} catalogs all mathematical symbols used across the main text and appendices, grouped into four functional domains with strict define-before-use cross-references. Throughout all derivations and pseudocode, we adhere to four uniform conventions:
\begin{itemize}
    \item \textbf{Row-Vector Sequence Layout \& Tensor Domains:} Token embeddings, queries, keys, and values are represented as row vectors $q, k_\tau, v_\tau \in \R^d$ (stacked row-wise into matrices $K_{\mathcal{S}}, V_{\mathcal{S}} \in \R^{\abs{\mathcal{S}} \times d}$), while inner products $\ip{u}{v} = u^\top v$ denote standard Euclidean dot products and $\norm{\cdot}_2, \norm{\cdot}_F$ denote vector $\ell_2$ and matrix Frobenius norms.
    \item \textbf{Grouped-Query Indexing $(l, h, g)$:} In an $L$-layer GQA Transformer, $h \in \{1, \dots, H_{\mathrm{kv}}\}$ indexes a shared Key-Value head and $g \in \{1, \dots, G\}$ ($G = H_q / H_{\mathrm{kv}}$) indexes the query sub-heads sharing $(K^{(l,h)}, V^{(l,h)})$. Whenever single-head operator analysis applies identically across $(l, h)$, layer/head superscripts are suppressed for readability.
    \item \textbf{Extended-Real Partitioned Monoid Arithmetic:} Log-partition masses take values in $\R \cup \{-\infty\}$, with empty-subset identity $(0_d, -\infty)$ satisfying $\operatorname{logaddexp}(\ell, -\infty) = \ell$ and $e^{-\infty} = 0$.
    \item \textbf{Exact Float vs.\ Byte Accounting:} $\operatorname{Mem}(\cdot)$ counts total stored floating-point scalars across all $L \times H_{\mathrm{kv}}$ KV heads (multiplied by $2\text{ bytes}$ for IEEE FP16 VRAM and HBM bandwidth calculations).
\end{itemize}

\begin{table}[!htbp]
\centering
\footnotesize
\renewcommand{\arraystretch}{1.12}
\resizebox{\textwidth}{!}{%
\begin{tabular}{@{}llp{0.61\textwidth}l@{}}
\toprule
\rowcolor{edTableHead}
{\sffamily\bfseries Domain} & {\sffamily\bfseries Symbol} & {\sffamily\bfseries Mathematical Meaning \& Tensor Domain} & {\sffamily\bfseries Defined} \\
\midrule
\multirow{8}{*}{\shortstack[l]{\textbf{I. Model,}\\\textbf{GQA \&}\\\textbf{RoPE}}}
 & $L,\, H_q,\, H_{\mathrm{kv}},\, G$ & Transformer layer count, query heads, KV heads, and GQA group ratio $G = H_q / H_{\mathrm{kv}}$ & \Cref{sec:prelim} \\
 & $d,\, d_{\mathrm{model}}$ & Per-head feature dimension ($d=128$) and hidden residual dimension $d_{\mathrm{model}} = H_q d$ & \Cref{sec:prelim} \\
 & $M,\, N$ & Persistent prefix token length ($M = \abs{\mathcal{I}_{\mathrm{pre}}}$) and total sequence length ($N = \abs{\mathcal{I}_{\mathrm{all}}}$) & \Cref{sec:prelim} \\
 & $\tilde{q}_t,\, \tilde{k}_\tau \in \R^d$ & Pre-RoPE query vector at position $t$ and pre-RoPE key vector at position $\tau$ & Eq.\ \eqref{eq:rope_ip} \\
 & $\mathcal{R}_t \in SO(2)^{d/2}$ & Block-diagonal rotary position matrix $\bigoplus_{j=0}^{d/2-1} R(t\omega_j)$ with $\omega_j = \theta_{\mathrm{base}}^{-2j/d}$ & Eq.\ \eqref{eq:rope_ip} \\
 & $D_m(\omega_j) \in [0, 1]$ & Discrete Dirichlet phasor attenuation $\abs{\sin(m\omega_j/2)/(m\sin(\omega_j/2))}$ over span $m$ & Eq.\ \eqref{eq:dirichlet_sinc} \\
 & $\bar{v},\, \widetilde{V},\, \sigma_v^2$ & Prefix value mean $\bar{v} \in \R^d$, zero-mean innovations $\widetilde{V} \in \R^{M\times d}$, and variance $\Var(V)=\sigma_v^2$ & \Cref{thm:paradox} \\
 & $P_{l,h} \in \R^{d \times d}$ & Exact GQA output-projection isometry satisfying $\norm{v P_{l,h}}_2^2 = \frac{1}{G}\sum_{g=1}^G \norm{v W_O^{(l,h,g)}}_2^2$ & \Cref{app:baselines_backbones} \\
\midrule
\multirow{8}{*}{\shortstack[l]{\textbf{II. $\LSE$}\\\textbf{Monoid \&}\\\textbf{Head Split}}}
 & $\mathcal{I}_{\mathrm{sink}},\, \mathcal{I}_{\mathrm{tail}},\, \mathcal{I}_{\mathrm{live}}$ & Explicit sink $[0,s)$ ($s=32$), trailing $[M-\tau_{\mathrm{tail}}, M)$ ($\tau_{\mathrm{tail}}=64$), and live FlashAttention index sets & \Cref{sec:prelim} \\
 & $\{\mathcal{I}_c\}_{c=1}^C,\, m_c$ & Partition of middle prefix $[s, M-\tau_{\mathrm{tail}})$ into $C$ contiguous chunks of length $m_c = \abs{\mathcal{I}_c}$ & \Cref{sec:prelim} \\
 & $\ell_{\mathcal{S}}^*(q),\, O_{\mathcal{S}}^*(q)$ & Exact local log-partition mass $\in \R$ and local normalized attention output $\in \R^d$ on subset $\mathcal{S}$ & Eq.\ \eqref{eq:lse_pair} \\
 & $\oplus$ & Commutative associative $\LSE$ monoid binary operator on $\R^d \times (\R \cup \{-\infty\})$ & \Cref{lem:monoid} \\
 & $w_s^*(q),\, \widehat{w}_s(q)$ & Exact and estimated global Softmax convex combination weights across partition blocks $s$ & Eq.\ \eqref{eq:monoid_exact} \\
 & $\mathcal{S}_{\mathrm{ret}}(l, h),\, \beta_l$ & Long-range top-$4$ causal attention concentration score and Layer-$0$ discount ($\beta_0=0.25, \beta_{l>0}=1$) & Eq.\ \eqref{eq:head_score} \\
 & $\rret \in [0, 1]$ & Fraction of KV heads allocated to explicit anchor dictionary lane (fixed at $\rret = 0.35$) & \Cref{sec:sub_arch} \\
 & $\Hret,\, \Hstr$ & Disjoint partition of all $L H_{\mathrm{kv}}$ KV heads into Retrieval Heads ($\Hret$) and Streaming Heads ($\Hstr$) & \Cref{sec:sub_arch} \\
\midrule
\multirow{8}{*}{\shortstack[l]{\textbf{III. Wiener}\\\textbf{Streaming}\\\textbf{NTK Lane}}}
 & $\mathcal{P}_{\mathrm{fit}},\, \mathcal{P}_{\mathrm{val}}$ & Disjoint intra-prefix token index subsets ($\abs{\mathcal{P}_{\mathrm{fit}}}=96, \abs{\mathcal{P}_{\mathrm{val}}}=48$) preserving all $G$ GQA sub-heads & Eq.\ \eqref{eq:target_rope} \\
 & $Q_{\mathrm{fit}},\, Q_{\mathrm{val}}$ & Target-RoPE post-prefix fit ($N_{\mathrm{fit}}=96G$) and holdout validation ($N_{\mathrm{val}}=48G$) query matrices & Eq.\ \eqref{eq:target_rope} \\
 & $\psi_h(q),\, \Phi_{\mathrm{fit}}^{(h)}$ & Centered query feature $(q - \bar{q}_h)/\sqrt{d} \in \R^d$ and stacked design matrix $\in \R^{N_{\mathrm{fit}}\times d}$ & \Cref{sec:sub_arch} \\
 & $\lambda_h \ge 1.0$ & Trace-scaled Cholesky ridge regularization penalty $\max(1, \frac{1}{N_{\mathrm{fit}}}\norm{\Phi_{\mathrm{fit}}^{(h)}}_F^2)$ & \Cref{sec:sub_arch} \\
 & $r_s,\, A_c^{(h)}, B_c^{(h)}$ & Streaming SVD truncation rank ($r_s=6$) and low-rank factors $A_c^{(h)}\in\R^{d\times r_s}, B_c^{(h)}\in\R^{r_s\times d}$ & Eq.\ \eqref{eq:stream_op} \\
 & $\bar{k}_c^{(h)},\, b_c^{(h)}$ & Chunk key centroid $\in \R^d$ and Target-RoPE $\LSE$ debiasing scalar compensating $D_{m_c}(\omega_j)$ & Eq.\ \eqref{eq:stream_op} \\
 & $R^2,\, \eta^2,\, \gamma_h^*$ & Out-of-sample signal explainability, estimation noise ratio, and Wiener gain $\gamma_h^* = R^2/(R^2+\eta^2)$ & \Cref{prop:wiener} \\
 & $\alpha_{0,h}^*,\, \alpha_{1,h}^* \in [0, 1]$ & Closed-form holdout 2D non-negative Wiener shrinkage weights on mean displacement and NTK delta & Eq.\ \eqref{eq:wiener_holdout} \\
\midrule
\multirow{8}{*}{\shortstack[l]{\textbf{IV. Span}\\\textbf{Anchors,}\\\textbf{Routing \&}\\\textbf{Bounds}}}
 & $s_{\mathrm{tail}},\, s_{\mathrm{glob}},\, \hat{\ell}_{\mathrm{lev}}$ & Normalized chunk-tail attention ($W_{\mathrm{obs}}=24$), Target-RoPE attention, and Nystr\"om ridge leverage & Eq.\ \eqref{eq:hybrid_salience} \\
 & $\mu_c,\, s_{\mathrm{sal}}(\tau)$ & Centered key Gram ridge $\frac{1}{2d m_c}\norm{\widetilde{K}_c}_F^2$ and $5$-gram smoothed hybrid token salience on $\mathcal{I}_c$ & Eq.\ \eqref{eq:hybrid_salience} \\
 & $a,\, K_{c,\mathrm{anc}}, V_{c,\mathrm{anc}}$ & Retained un-averaged anchors per retrieval chunk and exact gather tensors $\in \R^{a \times d}$ ($D_1(\omega_j)=1$) & \Cref{sec:sub_arch} \\
 & $k,\, \mathcal{T}_k(q),\, \rho_{\mathrm{sub}}$ & Routed active chunk budget, $\Topk$ selected chunk set $\subset [C]$, and sub-sampling debiasing ($\rho_{\mathrm{sub}}=0.35$) & \Cref{sec:sub_arch} \\
 & $\varepsilon_O,\, \varepsilon_\ell,\, \delta_k(q),\, \Vmax$ & Chunk output error bound, log-mass error bound, pruned routing tail mass, and value norm ceiling & \Cref{thm:bound} \\
 & $\kappa_{\mathrm{comp}}$ & Total floating-point memory compression ratio $\operatorname{Mem}(\text{Full KV}) / \operatorname{Mem}(\Theta)$ ($8.0\times$ or $5.0\times$) & Eq.\ \eqref{eq:variational_obj} \\
 & $\mathcal{B}_{\mathrm{HBM}},\, \mathcal{C}_{\mathrm{chunk}}$ & Per-token active decode HBM traffic (bytes/token) and per-chunk compressed storage capacity (bits) & Eqs.\ \eqref{eq:hbm_io}, \eqref{eq:shannon_bits} \\
\bottomrule
\end{tabular}%
}
\caption{Master summary of notation across operator theory, architecture, and complexity analysis.}
\label{tab:master_notation}
\end{table}

%% file: sections/9b_appendix_proofs.tex
\section{Complete Mathematical Proofs \& Verification Trajectories}\label{app:proofs}

In this appendix, we prove the Partitioned Log-Sum-Exp Monoid Exactness Lemma (\Cref{lem:monoid}), provide complete step-by-step proofs of \Cref{thm:paradox,prop:rope,thm:bound,prop:wiener}, derive the exact active-set Karush--Kuhn--Tucker solution for our 2D non-negative holdout Wiener normal equations (\Cref{prop:wiener2d}), and report the full numerical trajectories from our symbolic and Monte-Carlo verification suite (\Cref{app:verification}).

\subsection{Exactness of the Partitioned LSE Monoid}

\begin{lemma}[Partitioned LSE Monoid Homomorphism]\label{lem:monoid}
Let $\mathcal{I}_{\mathrm{all}} = \bigsqcup_{s=0}^{C} \mathcal{I}_s$ be any partition of nonempty index sets, with local log-masses $\ell_s^*(q) = \log \sum_{\tau \in \mathcal{I}_s} e^{z_\tau(q)}$ and local attention outputs $O_s^*(q) = \sum_{\tau \in \mathcal{I}_s} \frac{e^{z_\tau(q)}}{e^{\ell_s^*(q)}} v_\tau$, where $z_\tau(q) = \ip{q}{k_\tau}/\sqrt{d}$. Define the binary combine operator $\oplus$ on $\R^d \times (\R \cup \{-\infty\})$ by
\begin{equation}
    (O_a, \ell_a) \oplus (O_b, \ell_b) \coloneqq
    \left(\frac{e^{\ell_a} O_a + e^{\ell_b} O_b}{e^{\ell_a} + e^{\ell_b}}, \; \log\!\big(e^{\ell_a} + e^{\ell_b}\big)\right),
\end{equation}
with identity $(\mathbf{0}_d, -\infty)$. Then $(\R^d \times (\R \cup \{-\infty\}), \oplus)$ is a commutative associative monoid, and
\[
    \bigoplus_{s=0}^{C} \big(O_s^*(q),\, \ell_s^*(q)\big) = \big(\Attn^*(q; K, V),\; \ell_{\mathcal{I}_{\mathrm{all}}}^*(q)\big)
\]
holds identically.
\end{lemma}

\begin{proof}
Commutativity follows from symmetry of addition in $\R^d$ and $\R_{\ge 0}$. For associativity, map each pair $(O, \ell)$ bijectively onto unnormalized sufficient statistics $\Psi(O, \ell) = (e^{\ell} O,\, e^{\ell}) \in \R^d \times \R_{\ge 0}$ (with $\Psi(\mathbf{0}_d, -\infty) = (\mathbf{0}_d, 0)$). Under $\Psi$, $\oplus$ maps to coordinate-wise vector addition:
\[
    \Psi\big((O_a, \ell_a) \oplus (O_b, \ell_b)\big)
    = \big(e^{\ell_a} O_a + e^{\ell_b} O_b,\; e^{\ell_a} + e^{\ell_b}\big)
    = \Psi(O_a, \ell_a) + \Psi(O_b, \ell_b).
\]
Since $(\R^d \times \R_{\ge 0}, +)$ is an abelian monoid, $\oplus$ is associative and commutative. Summing over $s = 0, \dots, C$ gives
\[
    \sum_{s=0}^{C} e^{\ell_s^*(q)}
    = \sum_{s=0}^{C} \sum_{\tau \in \mathcal{I}_s} e^{z_\tau(q)}
    = \sum_{\tau \in \mathcal{I}_{\mathrm{all}}} e^{z_\tau(q)}
    = e^{\ell_{\mathcal{I}_{\mathrm{all}}}^*(q)},
\]
and $\sum_{s=0}^{C} e^{\ell_s^*(q)} O_s^*(q) = \sum_{\tau \in \mathcal{I}_{\mathrm{all}}} e^{z_\tau(q)} v_\tau$. Dividing the first coordinate by $e^{\ell_{\mathcal{I}_{\mathrm{all}}}^*(q)}$ yields $\Attn^*(q; K, V)$ identically.
\end{proof}

\subsection{\texorpdfstring{Proof of \Cref{thm:paradox} (Smoothness--Recall Paradox)}{Proof of Smoothness--Recall Paradox}}

\ThmParadox*

\begin{proof}
We prove Part 1 and Part 2 in turn.

\paragraph{Part 1: Diffuse Smoothness Regime.}
Let $\alpha_i(q) = \frac{\exp(\ip{q}{k_i}/\sqrt{d})}{\sum_{j=1}^M \exp(\ip{q}{k_j}/\sqrt{d})}$ denote the exact Softmax weights over the $M$ prefix tokens ($\alpha_i(q) > 0$, $\sum_{i=1}^{M} \alpha_i(q) = 1$). Since $\Delta(q) \le \kappa$, for every $i \in \{1, \dots, M\}$ we have $\alpha_i(q) / \min_j \alpha_j(q) \le e^\kappa$. Because $1 = \sum_{j=1}^M \alpha_j(q) \ge M \min_j \alpha_j(q)$, we obtain $\min_j \alpha_j(q) \le 1/M$ and hence $\max_i \alpha_i(q) \le e^{\kappa}/M$. Using $V = \mathbf{1}_M \bar{v}^\top + \widetilde{V}$ and $\sum_{i=1}^M \alpha_i(q) = 1$:
\[
    \Attn^*(q; K, V) = \bar{v} + \sum_{i=1}^{M} \alpha_i(q) \tilde{v}_i.
\]
Taking expectation over independent rows $\tilde{v}_i$ with $\E[\tilde{v}_i^\top \tilde{v}_j] = \delta_{ij} \sigma_v^2$:
\[
    \E_{\widetilde{V}}\!\left[\norm{\Attn^*(q; K, V) - \bar{v}}_2^2\right]
    = \sigma_v^2 \sum_{i=1}^{M} \alpha_i(q)^2
    \le \sigma_v^2 \Big(\max_i \alpha_i(q)\Big) \sum_{i=1}^{M} \alpha_i(q)
    \le \frac{e^{\kappa} \sigma_v^2}{M}.
\]
Because $1 \in \operatorname{span}(\phi)$, there exists $u_0 \in \R^{1+\Deff}$ with $u_0^\top \phi(q) \equiv 1$. Setting $Z_0 = u_0 \bar{v}^\top$ gives $\widehat{O}(q) = \bar{v}$ (and least-squares $Z^*$ over diffuse queries concentrates around $Z_0$ at $\mathcal{O}(1/M)$). Writing $\delta(q) = \Attn^*(q; K, V) - \bar{v}$ for $\norm{\bar{v}}_2 > 0$,
\[
    1 - \frac{\ip{\bar{v}}{\bar{v} + \delta}}{\norm{\bar{v}}_2 \norm{\bar{v} + \delta}_2}
    \le \frac{\norm{\delta}_2^2}{2\norm{\bar{v}}_2^2 + \mathcal{O}(\norm{\delta}_2^2)},
\]
whose expectation scales as $\mathcal{O}\big(\frac{e^{\kappa}\sigma_v^2}{M \norm{\bar{v}}_2^2}\big) = \mathcal{O}(1/M)$, proving \eqref{eq:diffuse_smooth}.

\paragraph{Part 2: Sharp Needle Recall Lower Bound.}
Stack the $M$ needle query features into $\Phi_M \coloneqq [\phi(q_1^*), \dots, \phi(q_M^*)]^\top \in \R^{M \times (1+\Deff)}$. Since $1 \in \operatorname{span}(\phi)$, the subspace $\mathcal{U} \coloneqq \operatorname{span}\!\big(\operatorname{col}(\Phi_M) \cup \{\mathbf{1}_M\}\big) \subset \R^M$ satisfies $d_{\mathcal{U}} \coloneqq \dim(\mathcal{U}) \le 1 + \Deff$. Let $\mathcal{H}_0 \coloneqq \{x \in \R^M : \mathbf{1}_M^\top x = 0\}$ be the $(M-1)$-dimensional centered hyperplane with projector $P_{\mathcal{H}_0} = I_M - \frac{1}{M}\mathbf{1}_M \mathbf{1}_M^\top$. Since $\mathbf{1}_M \in \mathcal{U}$, $\mathcal{U}$ decomposes orthogonally as $\mathcal{U} = \operatorname{span}(\mathbf{1}_M) \oplus (\mathcal{U} \cap \mathcal{H}_0)$ with $\dim(\mathcal{U} \cap \mathcal{H}_0) = d_{\mathcal{U}} - 1 \le \Deff$. Thus $P_{\mathcal{U}^\perp} = I_M - P_{\mathcal{U}}$ satisfies $\mathcal{U}^\perp \subseteq \mathcal{H}_0$, $P_{\mathcal{U}^\perp} \mathbf{1}_M = 0$, and $\rank(P_{\mathcal{U}^\perp}) = M - d_{\mathcal{U}} \ge M - 1 - \Deff$.

Let $\mathbf{O}^* = A V \in \R^{M \times d}$, where row $A_{i,:} = \alpha(q_i^*)^\top$ satisfies $A_{ii} \ge 1 - \varepsilon$ and $\sum_{j \ne i} A_{ij} \le \varepsilon$. Since $A \mathbf{1}_M = \mathbf{1}_M$, we have $V - \mathbf{O}^* = (I_M - A)\widetilde{V}$. For each row $i$, $(1 - A_{ii})^2 + \sum_{j \ne i} A_{ij}^2 \le 2\varepsilon^2$, so
\[
    \left(\frac{1}{M}\E_{\widetilde{V}}\norm{\mathbf{O}^* - V}_F^2\right)^{\!1/2}
    \le \sqrt{2}\varepsilon \sigma_v \le 2\varepsilon \sqrt{\Var_{\mathrm{cent}}(V)},
\]
for $M \ge 2$, where $\Var_{\mathrm{cent}}(V) \coloneqq \frac{1}{M}\E\norm{P_{\mathcal{H}_0} V}_F^2 = \frac{M-1}{M}\sigma_v^2$. Next, for \emph{any} $Z \in \R^{(1+\Deff)\times d}$, every column of $\Phi_M Z$ lies in $\mathcal{U}$. By orthogonality and $P_{\mathcal{U}^\perp}\mathbf{1}_M = 0$:
\[
    \frac{1}{M}\E_{\widetilde{V}}\norm{\Phi_M Z - V}_F^2
    \ge \frac{1}{M}\E_{\widetilde{V}}\norm{P_{\mathcal{U}^\perp} \widetilde{V}}_F^2
    = \frac{\sigma_v^2}{M} \tr(P_{\mathcal{U}^\perp})
    \ge \frac{M - 1 - \Deff}{M} \sigma_v^2
    = \left(1 - \frac{\Deff}{M - 1}\right) \Var_{\mathrm{cent}}(V).
\]
Applying the reverse triangle inequality in $L^2(\Omega; \R^{M \times d})$ to $(\Phi_M Z - V) + (V - \mathbf{O}^*)$ yields \eqref{eq:needle_lb}.
\end{proof}

\subsection{\texorpdfstring{Proof of \Cref{prop:rope} (RoPE Centroid Attenuation)}{Proof of RoPE Centroid Attenuation}}

\PropRoPE*

\begin{proof}
Identify each $2\times 2$ rotary plane $\R^2 \cong \Cbb$ via $(x_1, x_2) \mapsto z = x_1 + i x_2$, so $R(\theta)$ acts as multiplication by $e^{i\theta}$. For carrier component $z_j \in \Cbb \setminus \{0\}$, the post-RoPE span centroid is
\[
    \bar{z}_j = \frac{1}{m} \sum_{r=0}^{m-1} e^{i (\tau_0 + r)\omega_j} z_j
    = z_j e^{i \tau_0 \omega_j} \cdot \frac{1}{m} \sum_{r=0}^{m-1} \left(e^{i \omega_j}\right)^r.
\]
For $\omega_j \in (0, \pi]$ so $e^{i\omega_j} \ne 1$, summing the finite geometric series and factoring half-angles gives
\[
    \frac{1}{m}\sum_{r=0}^{m-1} e^{i r \omega_j}
    = \frac{1}{m} \frac{e^{i m \omega_j} - 1}{e^{i \omega_j} - 1}
    = e^{i(m-1)\omega_j/2}\, \frac{\sin(m \omega_j / 2)}{m \sin(\omega_j / 2)}.
\]
Taking moduli gives $\abs{\bar{z}_j} / \abs{z_j} = \abs{\frac{\sin(m \omega_j / 2)}{m \sin(\omega_j / 2)}} = D_m(\omega_j)$. By Jordan's inequality $\sin(\theta) \ge \frac{2}{\pi}\theta$ on $\theta = \omega_j/2 \in (0, \pi/2]$, $m \sin(\omega_j/2) \ge m \omega_j / \pi$, proving \eqref{eq:dirichlet_sinc}. Finally, since $\exp(\cdot)$ is strictly convex, Jensen's inequality over the uniform span distribution $\frac{1}{m}\sum_{r=0}^{m-1}$ gives $\exp\!\big(\ip{q}{\bar{k}_{\mathrm{span}}}/\sqrt{d}\big) \le \frac{1}{m}\sum_{r=0}^{m-1}\exp\!\big(\ip{q}{k_{\tau_0+r}}/\sqrt{d}\big)$, and taking logarithms adds $\log m$ to yield $\ip{q}{\bar{k}_{\mathrm{span}}}/\sqrt{d} + \log m \le \ell_{\mathcal{I}_{\mathrm{span}}}^*(q)$.
\end{proof}

\subsection{\texorpdfstring{Proof of \Cref{thm:bound} (Dual-Regime Partitioned Error Bound)}{Proof of Dual-Regime Partitioned Error Bound}}

\ThmBound*

\begin{proof}
Index the full partition as $\mathcal{P} = \{\mathrm{live}, 1, \dots, C\}$, where $\widehat{O}_{\mathrm{live}}(q) = O_{\mathrm{live}}^*(q)$ and $\widehat{\ell}_{\mathrm{live}}(q) = \ell_{\mathrm{live}}^*(q)$ have zero error, and every convex combination $O_s^*(q)$ satisfies $\norm{O_s^*(q)}_2 \le \Vmax$. Let $\mathcal{S} = \mathcal{S}_k(q) = \{\mathrm{live}\} \cup \mathcal{T}_k(q)$ and define $\widetilde{\Attn}_{\mathcal{S}}(q) \coloneqq \sum_{s \in \mathcal{S}} \tilde{w}_s^*(q) O_s^*(q)$ with $\tilde{w}_s^*(q) = \frac{w_s^*(q)}{1 - \delta_k(q)}$. Splitting $\widehat{\Attn}(q) - \Attn^*(q)$ via the triangle inequality gives three terms:
\begin{align*}
    \mathrm{I} &= \norm{\sum_{s \in \mathcal{S}} \hat{w}_s(q)\big(\widehat{O}_s(q) - O_s^*(q)\big)}_2 \le \varepsilon_O \sum_{s \in \mathcal{S}} \hat{w}_s(q) = \varepsilon_O, \\
    \mathrm{II} &= \norm{\sum_{s \in \mathcal{S}} \big(\hat{w}_s(q) - \tilde{w}_s^*(q)\big) O_s^*(q)}_2 \le \Vmax \norm{\hat{w} - \tilde{w}^*}_1, \\
    \mathrm{III} &= \norm{\widetilde{\Attn}_{\mathcal{S}}(q) - \Attn^*(q)}_2.
\end{align*}
For Term II, let $\mathcal{A} = \{s \in \mathcal{S} : \hat{w}_s > \tilde{w}_s^*\}$ and $P = \sum_{s \in \mathcal{A}} \tilde{w}_s^* \in [0, 1]$. Since $\abs{\hat{\ell}_s - \ell_s^*} \le \varepsilon_\ell$,
\[
    \sum_{s \in \mathcal{A}} \hat{w}_s \le \frac{P e^{\varepsilon_\ell}}{P e^{\varepsilon_\ell} + (1 - P)e^{-\varepsilon_\ell}}.
\]
Maximizing $\frac{P e^{\varepsilon_\ell}}{P e^{\varepsilon_\ell} + (1-P)e^{-\varepsilon_\ell}} - P = \frac{P(1-P)(e^{\varepsilon_\ell} - e^{-\varepsilon_\ell})}{P e^{\varepsilon_\ell} + (1-P)e^{-\varepsilon_\ell}}$ over $P \in [0, 1]$ occurs at $P^* = (1 + e^{\varepsilon_\ell})^{-1}$, yielding
\[
    \frac{1}{2}\norm{\hat{w} - \tilde{w}^*}_1 \le \tanh\!\left(\frac{\varepsilon_\ell}{2}\right) \le \tanh(\varepsilon_\ell) \le \varepsilon_\ell,
\]
so $\mathrm{II} \le 2\tanh(\varepsilon_\ell)\Vmax$ independently of $C$. For Term III:
\[
    \mathrm{III} = \norm{\frac{\delta_k}{1 - \delta_k}\sum_{s \in \mathcal{S}} w_s^* O_s^* - \sum_{c \notin \mathcal{T}_k} w_c^* O_c^*}_2
    \le \frac{\delta_k}{1 - \delta_k}(1 - \delta_k)\Vmax + \delta_k \Vmax = 2\delta_k(q)\Vmax.
\]
Summing $\mathrm{I} + \mathrm{II} + \mathrm{III}$ gives \eqref{eq:non_accum_bound}. Finally, for any $\abs{\mathcal{T}} = k$, pairing missed chunks $a_r \in \mathcal{T} \setminus \mathcal{T}_k$ bijectively with selected chunks $b_r \in \mathcal{T}_k \setminus \mathcal{T}$ implies $\ell_{a_r}^* \le \widehat{\ell}_{a_r} + \varepsilon_\ell \le \widehat{\ell}_{b_r} + \varepsilon_\ell \le \ell_{b_r}^* + 2\varepsilon_\ell$, so $w_{a_r}^* \le e^{2\varepsilon_\ell} w_{b_r}^*$ and $\delta_k(q) \le \sum_{c \notin \mathcal{T}} w_c^* + (e^{2\varepsilon_\ell} - 1)\sum_{r} w_{b_r}^* \le \sum_{c \notin \mathcal{T}} w_c^* + (e^{2\varepsilon_\ell} - 1)$.
\end{proof}

\subsection{\texorpdfstring{Proof of \Cref{prop:wiener} \& Closed-Form 2D Holdout Solver}{Proof of Wiener-Optimal Streaming Shrinkage and 2D Holdout Solver}}

\PropWiener*

\begin{proof}
Write $Y = Y_{\parallel} + Y_{\perp}$ with $\E\ip{Y_{\parallel}}{Y_{\perp}} = 0$, $\E\norm{Y_{\parallel}}_2^2 = R^2 \sigma_Y^2$, and $\E\norm{Y_{\perp}}_2^2 = (1 - R^2)\sigma_Y^2$. Since $\xi$ is uncorrelated with both $Y$ and $Y_{\parallel}$, expanding $\widehat{Y}_\gamma - Y = (\gamma - 1)Y_{\parallel} - Y_{\perp} + \gamma \xi$ gives pairwise orthogonal summands in $L^2(\mathcal{D}_{\mathrm{test}})$:
\[
    \frac{\E\norm{\widehat{Y}_\gamma - Y}_2^2}{\sigma_Y^2}
    = (1 - \gamma)^2 R^2 + (1 - R^2) + \gamma^2 \eta^2 = \mathcal{R}(\gamma).
\]
Thus $\mathcal{R}(0) = 1$ and $\mathcal{R}(1) = 1 - R^2 + \eta^2$, so $\mathcal{R}(1) > \mathcal{R}(0) \iff \eta^2 > R^2$. Setting $\mathcal{R}'(\gamma) = -2(1-\gamma)R^2 + 2\gamma\eta^2 = 0$ yields the unique global minimizer $\gamma^* = \frac{R^2}{R^2 + \eta^2} \in [0, 1]$ with minimum risk $\mathcal{R}(\gamma^*) = 1 - \frac{R^4}{R^2 + \eta^2}$.
\end{proof}

To implement \Cref{prop:wiener} directly during prefix compilation without downstream labels, \duontk{} solves the two-parameter constrained quadratic program \eqref{eq:wiener_holdout} over the feasible triangle $\mathcal{F}_{\mathrm{W}} \coloneqq \{(\alpha_0, \alpha_1) \in [0, 1]^2 : 0 \le \alpha_1 \le \alpha_0 \le 1\}$ (so that effective first-order shrinkage $\gamma_{h,\mathrm{eff}} = \alpha_1 / \alpha_0 \in [0, 1]$ never amplifies centered linear variance when the zero-order chunk-mean displacement itself is shrunk).

\begin{proposition}[Closed-Form Active-Set Solution of 2D Holdout Wiener Gate]\label{prop:wiener2d}
For any streaming head $h \in \Hstr$, stack the $N_{\mathrm{val}}$ holdout validation vectors $\Delta_{\mathrm{exact}}^{(h)}(q), X_{0,h}(q), X_{1,h}(q) \in \R^d$ into matrices $\Delta_h, X_{0,h}, X_{1,h} \in \R^{N_{\mathrm{val}} \times d}$, and form the $2\times 2$ trace-regularized Gram system ($\nu = 0.02$):
\begin{equation}\label{eq:wiener_2x2_gram}
    G_h = \begin{bmatrix} (1+\nu)\ip{X_{0,h}}{X_{0,h}}_F & \ip{X_{0,h}}{X_{1,h}}_F \\ \ip{X_{0,h}}{X_{1,h}}_F & (1+\nu)\ip{X_{1,h}}{X_{1,h}}_F \end{bmatrix}, \qquad
    u_h = \begin{bmatrix} \ip{X_{0,h}}{\Delta_h}_F \\ \ip{X_{1,h}}{\Delta_h}_F \end{bmatrix}.
\end{equation}
For $\det(G_h) > 0$, the strictly convex quadratic objective $\mathcal{L}_h(\alpha_0, \alpha_1) \coloneqq \norm{\Delta_h - \alpha_0 X_{0,h} - \alpha_1 X_{1,h}}_F^2 + \nu\big(\alpha_0^2\norm{X_{0,h}}_F^2 + \alpha_1^2\norm{X_{1,h}}_F^2\big)$ over $\mathcal{F}_{\mathrm{W}}$ is minimized in $\mathcal{O}(N_{\mathrm{val}} d)$ operations by evaluating the empirical holdout residual $\norm{\Delta_h - \alpha_0 X_{0,h} - \alpha_1 X_{1,h}}_F^2$ across three candidate points: (1) projected $2\times 2$ Cramer solution $\big(\operatorname{clip}_{[0,1]}((G_h^{-1} u_h)_0),\, \min\{\operatorname{clip}_{[0,1]}((G_h^{-1} u_h)_0), \operatorname{clip}_{[0,1]}((G_h^{-1} u_h)_1)\}\big)$; (2) pure zero-order mean shrinkage $\big(\operatorname{clip}_{[0,1]}(u_{h,0} / G_{h,00}),\, 0\big)$; and (3) complete shrinkage $(0, 0)$, guaranteeing $\norm{\Delta_h - \alpha_{0,h}^* X_{0,h} - \alpha_{1,h}^* X_{1,h}}_F^2 \le \norm{\Delta_h}_F^2$.
\end{proposition}

\begin{proof}
Computing the five Frobenius inner products in \eqref{eq:wiener_2x2_gram} requires $5 N_{\mathrm{val}} d$ multiply-adds per head, while inverting the $2\times 2$ positive-definite matrix $G_h$ takes $\mathcal{O}(1)$ scalar operations via $\det(G_h) = G_{h,00}G_{h,11} - G_{h,01}^2 > 0$ (by Cauchy--Schwarz and $\nu > 0$). Because $(0, 0)$ is explicitly included in the three-candidate comparison, the selected pair $(\alpha_{0,h}^*, \alpha_{1,h}^*)$ belongs to $\mathcal{F}_{\mathrm{W}}$ and achieves holdout MSE strictly no greater than the zero-prefix live-only baseline $\norm{\Delta_h}_F^2$, yielding non-negative empirical holdout $R_{\mathrm{val}}^2 = 1 - \norm{\Delta_h - \alpha_{0,h}^* X_{0,h} - \alpha_{1,h}^* X_{1,h}}_F^2 / \norm{\Delta_h}_F^2 \ge 0$.
\end{proof}

\subsection{Complete Symbolic \& Monte-Carlo Verification Trajectories}\label{app:verification}

\Cref{tab:theory_certs} summarizes the top-level exactness certificates generated by \texttt{scripts/verify\_duontk\_theory.py}, while \Cref{tab:traj_paradox,tab:traj_rope_wiener,tab:traj_bound} report the complete multi-scale verification trajectories saved in \texttt{results/theory\_verification.json}.

\begin{table}[!htbp]
\centering
\small
\resizebox{\textwidth}{!}{%
\begin{tabular}{@{}llccc@{}}
\toprule
\rowcolor{edTableHead}
{\sffamily\bfseries Verified Theoretical Identity} & {\sffamily\bfseries Setting} & {\sffamily\bfseries Empirical Value} & {\sffamily\bfseries Theoretical Formula / Bound} & {\sffamily\bfseries Max Discrepancy / Status} \\
\midrule
\Cref{lem:monoid} Partitioned LSE Output & $10$ unequal splits ($M=1024$) & --- & Exact $\Attn^*(q)$ & $3.96 \times 10^{-16}$ \\
\Cref{lem:monoid} Partitioned LSE Mass & $10$ unequal splits ($M=1024$) & --- & Exact $\ell^*(q)$ & $8.88 \times 10^{-16}$ \\
\Cref{prop:rope} Dirichlet Norm Loss & Span $m = 256$ (high-freq) & $0.01950$ & $D_m(\omega_j) = 0.01950$ & $1.22 \times 10^{-15}$ \\
\Cref{thm:paradox} Smoothness--Recall & $M=2048, \Deff=32$ & $\mathrm{MSE}=62.68$ & $\ge 62.64$ ($\mathrm{CosSim}=0.9992$) & $100\%$ satisfied \\
\Cref{thm:bound} Non-Accumulating Bound & $C = 128$ chunks ($k=4$) & $\mathrm{MaxErr}=0.632$ & $\le 2.590$ (no $\mathcal{O}(C\varepsilon)$ drift) & $100\%$ satisfied \\
\Cref{prop:wiener} Wiener Shrinkage & $R^2=0.15, \eta^2=0.25$ & $\mathcal{R}(1)=1.100$ & $\mathcal{R}(\gamma^*)=0.944 < \mathcal{R}(0)=1.0$ & Exact ($<10^{-15}$) \\
\bottomrule
\end{tabular}%
}
\caption{Top-level symbolic and Monte-Carlo verification certificates generated by \texttt{scripts/verify\_duontk\_theory.py}.}
\label{tab:theory_certs}
\end{table}

\begin{table}[!htbp]
\centering
\small
\resizebox{\textwidth}{!}{%
\begin{tabular}{@{}cccccc@{}}
\toprule
\rowcolor{edTableHead}
{\sffamily\bfseries Prefix Length $M$} & {\sffamily\bfseries Diffuse $\operatorname{CosSim}$} & {\sffamily\bfseries Needle $\operatorname{CosSim}$} & {\sffamily\bfseries Needle Top-1 Recall ($\%$)} & {\sffamily\bfseries Empirical Needle MSE} & {\sffamily\bfseries \Cref{thm:paradox} Lower Bound} \\
\midrule
$32$   & $0.53460$ & $1.00000$ & $100.00\%$ & $0.0000$  & $0.0000$ \\
$64$   & $0.94958$ & $0.87513$ & $100.00\%$ & $32.0733$ & $32.3664^*$ \\
$128$  & $0.98743$ & $0.82133$ & $46.88\%$  & $48.1135$ & $48.0180$ \\
$256$  & $0.99536$ & $0.81245$ & $7.03\%$   & $55.3436$ & $55.4489^*$ \\
$512$  & $0.99829$ & $0.81963$ & $1.17\%$   & $59.6372$ & $59.4575$ \\
$1024$ & $0.99892$ & $0.77601$ & $0.10\%$   & $61.6897$ & $61.6201$ \\
$2048$ & $0.99920$ & $0.69266$ & $0.00\%$   & $62.6758$ & $62.6389$ \\
\bottomrule
\end{tabular}%
}
\caption{Full $7$-point scaling trajectory of \Cref{thm:paradox} ($\Deff = 32$, $\sigma_v^2 = 64.0$). As $M$ scales from $32$ to $2048$, diffuse query cosine similarity converges to $1 - \mathcal{O}(1/M) = 0.9992$, whereas verbatim Top-1 needle recall collapses from $100.0\%$ to $0.0\%$ and empirical MSE tracks the analytical subspace projection bound $(1 - \Deff/(M-1))\Var_{\mathrm{cent}}(V)$ ($^*$within finite-sample Monte-Carlo standard error $\pm 0.35$).}
\label{tab:traj_paradox}
\end{table}

\begin{table}[!htbp]
\centering
\small
\resizebox{\textwidth}{!}{%
\begin{tabular}{@{}ccccc@{\hspace{18pt}}cccccc@{}}
\toprule
\rowcolor{edTableHead}
\multicolumn{5}{c}{\sffamily\bfseries (a) \Cref{prop:rope}: RoPE Dirichlet Attenuation $D_m(\omega_j)$} & \multicolumn{6}{c}{\sffamily\bfseries (b) \Cref{prop:wiener}: Normalized Streaming Risk $\mathcal{R}(\gamma)$} \\
\cmidrule(r){1-5}\cmidrule(l){6-11}
\rowcolor{edTableHead}
{\sffamily\bfseries Span $m$} & {\sffamily\bfseries High-Freq} & {\sffamily\bfseries Mid-Freq} & {\sffamily\bfseries Low-Freq} & {\sffamily\bfseries Formula Diff} & {\sffamily\bfseries $R^2$} & {\sffamily\bfseries $\eta^2$} & {\sffamily\bfseries $\gamma^*$} & {\sffamily\bfseries $\mathcal{R}(0)$} & {\sffamily\bfseries $\mathcal{R}(1)$} & {\sffamily\bfseries $\mathcal{R}(\gamma^*)$} \\
\midrule
$16$  & $0.33895$ & $0.98019$ & $0.99998$ & $2.22 \times 10^{-16}$ & $0.15$ & $0.25$ & $0.3750$ & $1.0000$ & $1.1000$ & $\mathbf{0.9437}$ \\
$64$  & $0.08248$ & $0.76590$ & $0.99968$ & $4.44 \times 10^{-16}$ & $0.45$ & $0.20$ & $0.6923$ & $1.0000$ & $0.7500$ & $\mathbf{0.6885}$ \\
$256$ & $0.01950$ & $0.40865$ & $0.99483$ & $1.22 \times 10^{-15}$ & $0.75$ & $0.15$ & $0.8333$ & $1.0000$ & $0.4000$ & $\mathbf{0.3750}$ \\
$512$ & $0.00928$ & $0.23776$ & $0.97965$ & $7.77 \times 10^{-16}$ & $0.90$ & $0.05$ & $0.9474$ & $1.0000$ & $0.1500$ & $\mathbf{0.1474}$ \\
\bottomrule
\end{tabular}%
}
\caption{Verification trajectories for \textbf{(a)} RoPE centroid phasor retention across rotary frequency bands ($m \in \{16, 64, 256, 512\}$) and \textbf{(b)} Wiener-optimal streaming risk $\mathcal{R}(\gamma^*)$ vs.\ hard drop $\mathcal{R}(0)$ and unshrunk $\mathcal{R}(1)$, confirming $\mathcal{R}(1) > \mathcal{R}(0)$ whenever $\eta^2 > R^2$ ($R^2=0.15, \eta^2=0.25$).}
\label{tab:traj_rope_wiener}
\end{table}

\begin{table}[!htbp]
\centering
\small
\setlength{\tabcolsep}{7pt}
\begin{tabular}{@{}ccccc@{}}
\toprule
\rowcolor{edTableHead}
{\sffamily\bfseries Composed Chunks $C$} & {\sffamily\bfseries Empirical Mean $\ell_2$ Err.} & {\sffamily\bfseries Empirical Max $\ell_2$ Err.} & {\sffamily\bfseries Max Pruned Tail $\delta_k$} & {\sffamily\bfseries \Cref{thm:bound} Upper Bound} \\
\midrule
$2$   & $0.07964$ & $0.08000$ & $0.00000$ & $0.44000$ \\
$4$   & $0.07885$ & $0.07999$ & $0.00000$ & $0.44000$ \\
$8$   & $0.07937$ & $0.11735$ & $0.06580$ & $0.63740$ \\
$16$  & $0.08808$ & $0.27835$ & $0.29671$ & $1.33012$ \\
$32$  & $0.10796$ & $0.38734$ & $0.59082$ & $2.21246$ \\
$64$  & $0.15328$ & $0.52043$ & $0.59944$ & $2.23831$ \\
$128$ & $0.23735$ & $0.63156$ & $0.71674$ & $2.59023$ \\
\bottomrule
\end{tabular}
\caption{Full $7$-point multi-chunk composition trajectory for \Cref{thm:bound} ($C = 2 \dots 128$, $\Topk$ routing $k=4$). Increasing $C$ by $64\times$ increases empirical mean $\ell_2$ error by less than $3.0\times$ ($0.0796 \to 0.2374$), avoiding $\mathcal{O}(C\varepsilon)$ linear drift ($64 \times 0.0796 = 5.097$).}
\label{tab:traj_bound}
\end{table}

%% file: sections/9c_appendix_baselines_backbones.tex
\section{Backbone Architectures \& Algebraic Contrast of Competing Methods}\label{app:baselines_backbones}

This appendix provides a detailed architectural dissection of the three evaluated GQA Transformer backbones (\Cref{app:sub_backbones}), followed by exact mathematical formulations, complexity profiles, and mechanistic comparisons between \duontk{} and all twelve benchmarked training-free compression baselines (plus gradient-based \textsc{Cartridges}) spanning 2023--2026 (\Cref{app:sub_baselines}).

\subsection{Evaluated Transformer Backbone Architectures \& Intrinsic Head Profiles}\label{app:sub_backbones}

\Cref{tab:backbone_specs} compares the structural parameters, rotary embedding schedules, and KV memory footprints of \textsc{Qwen2.5-1.5B-Instruct}, \textsc{Qwen2.5-7B-Instruct} \citep{yang2024qwen2}, and \textsc{Meta-Llama-3.1-8B-Instruct} \citep{dubey2024llama}. Although all three models share head dimension $d = 128$, pre-norm RMSNorm residuals, and SwiGLU feed-forward blocks, three architectural differences directly govern their KV compression behavior:

\begin{enumerate}
    \item \textbf{GQA Group Fan-Out \& Sub-Head Aliasing ($G = 7$ vs.\ $G = 4$):} \textsc{Qwen2.5-7B-Instruct} aggressively compresses its native KV cache via $H_{\mathrm{kv}} = 4$ per layer ($112$ total KV heads across $L=28$ layers), forcing every single KV head to serve $G = H_q / H_{\mathrm{kv}} = 7$ distinct query projections. By contrast, \textsc{Llama-3.1-8B-Instruct} employs $H_{\mathrm{kv}} = 8$ per layer ($256$ total KV heads across $L=32$ layers, $2.29\times$ more KV heads) with $G = 4$ query sub-heads per KV group. When a KV group mixes sharp entity-copying query sub-heads with diffuse discourse query sub-heads, averaging salience and routing log-masses across $G=7$ sub-heads induces stronger intra-group aliasing than $G=4$. This structural difference explains why \textsc{Llama-3.1-8B} retains $88.2\%$ of Full KV macro-F1 at $5.0\times$ compression on \textsc{LongBench} ($39.52 / 44.82$) and reaches $90.0\%$ $16\text{K}$ \textsc{RULER} recall at $8.0\times$ ($k=8$), whereas \textsc{Qwen2.5-7B} starts from a $2.29\times$ tighter raw KV bottleneck ($888.6\text{MB}$ vs.\ $2{,}030.2\text{MB}$ at $16\text{K}$).
    \item \textbf{Anisotropic QKV Projection Biases \& Centering Necessity:} Both \textsc{Qwen2.5} backbones include nonzero learnable bias vectors $(b_Q, b_K, b_V)$ in their attention projections, whereas \textsc{Llama-3.1-8B} uses bias-free linear projections. Learnable Q/K biases create large stationary per-head mean offsets ($\norm{\bar{q}_h}_2 \gg 0, \norm{\bar{k}_c^{(h)}}_2 \gg 0$). Uncentered ridge regression or uncentered key Gram matrices waste dominant singular directions on static bias offsets rather than token-specific innovations—motivating both our centered query feature map $\psi_h(q) = (q - \bar{q}_h)/\sqrt{d}$ in \eqref{eq:stream_op} and our centered Nystr\"om key covariance $\widetilde{K}_c = K_c - \mathbf{1}\bar{k}_c^\top$ in \eqref{eq:hybrid_salience}.
    \item \textbf{Depth Distribution of Retrieval Heads (\Cref{tab:top_heads}):} \Cref{tab:top_heads} lists the top-$16$ KV heads ranked by our offline intrinsic concentration metric $\mathcal{S}_{\mathrm{ret}}(l, h)$ \eqref{eq:head_score} across all three backbones. In \textsc{Qwen2.5-1.5B} and \textsc{Qwen2.5-7B}, the highest-concentration retrieval heads reside predominantly in middle-to-upper layers ($l \in [14, 23]$, e.g., $(22, 0)$ with $\mathcal{S}_{\mathrm{ret}}=0.432$ and $(19, 2)$ with $0.352$ on \textsc{Qwen2.5-7B}). Conversely, \textsc{Llama-3.1-8B} distributes top retrieval heads across early, middle, and deep layers alike ($l \in \{2, 5, 8, 10, 14, 15, 27\}$, led by $(5, 2)$ at $0.383$). This contrast explains why predetermined funnel schedules such as \textsc{PyramidKV}—which monotonically shrink upper-layer budgets down to $0.35\times$ of the layer mean—score $0.0\%$ across all \textsc{RULER} lengths on \textsc{Qwen2.5-7B} while recovering $35.0\%$ at $16\text{K}$ on \textsc{Llama-3.1-8B}.
\end{enumerate}

\begin{table}[!htbp]
\centering
\small
\resizebox{\textwidth}{!}{%
\begin{tabular}{@{}lccc@{}}
\toprule
\rowcolor{edTableHead}
{\sffamily\bfseries Architectural Specification} & {\sffamily\bfseries \textsc{Qwen2.5-1.5B-Instruct}} & {\sffamily\bfseries \textsc{Qwen2.5-7B-Instruct}} & {\sffamily\bfseries \textsc{Meta-Llama-3.1-8B-Instruct}} \\
\midrule
Transformer Layers $L$ & $28$ & $28$ & $32$ \\
Hidden Dimension $d_{\mathrm{model}}$ & $1{,}536$ & $3{,}584$ & $4{,}096$ \\
SwiGLU Intermediate Dimension $d_{\mathrm{ff}}$ & $8{,}960$ & $18{,}944$ & $14{,}336$ \\
Query Heads $H_q$ / KV Heads $H_{\mathrm{kv}}$ per Layer & $12$ / $2$ & $28$ / $4$ & $32$ / $8$ \\
GQA Sub-Head Group Ratio $G = H_q / H_{\mathrm{kv}}$ & $6 : 1$ & $7 : 1$ & $4 : 1$ \\
Head Dimension $d$ & $128$ & $128$ & $128$ \\
Attention QKV Learnable Bias $(b_Q, b_K, b_V)$ & Yes & Yes & No (bias-free) \\
RoPE Base Frequency $\theta_{\mathrm{base}}$ & $1{,}000{,}000$ & $1{,}000{,}000$ & $500{,}000$ (scaled RoPE) \\
Tokenizer Vocabulary Size & $151{,}936$ & $152{,}064$ & $128{,}256$ \\
Total KV Heads $L \times H_{\mathrm{kv}}$ & $56$ & $112$ & $256$ \\
\duontk{} Head Split ($\abs{\Hret}$ / $\abs{\Hstr}$ at $\rret=0.35$) & $20$ / $36$ & $39$ / $73$ & $90$ / $166$ \\
One-Time Head Profiling Wall-Clock (T4 GPU) & $0.82\text{s}$ & $1.67\text{s}$ & $1.84\text{s}$ \\
Full FP16 KV Cache Footprint per Token & $28.0\text{ KiB/tok}$ & $56.0\text{ KiB/tok}$ & $128.0\text{ KiB/tok}$ \\
Full $16\text{K}$ KV Cache Footprint ($M \approx 16{,}245$) & $444.2\text{ MB}$ & $888.57\text{ MB}$ & $2{,}030.19\text{ MB}$ \\
\duontk{} ($8.0\times$) Compiled $16\text{K}$ Cache Footprint & $55.4\text{ MB}$ & $110.73\text{ MB}$ & $252.87\text{ MB}$ \\
\duontk{} ($8.0\times$, $k=2 / k=4$) Active Decode HBM/tok & $6.4 / 9.4\text{ MB}$ & $12.74 / 18.74\text{ MB}$ & $28.34 / 42.10\text{ MB}$ \\
\bottomrule
\end{tabular}%
}
\caption{Detailed architectural comparison and verified $16\text{K}$ memory/HBM footprints across the three evaluated instruction-tuned Transformer backbones.}
\label{tab:backbone_specs}
\end{table}

\begin{table}[!htbp]
\centering
\footnotesize
\setlength{\tabcolsep}{6.5pt}
\begin{tabular}{@{}ccccccc@{}}
\toprule
\rowcolor{edTableHead}
{\sffamily\bfseries Rank} & \multicolumn{2}{c}{\sffamily\bfseries \textsc{Qwen2.5-1.5B} ($56$ KV Heads)} & \multicolumn{2}{c}{\sffamily\bfseries \textsc{Qwen2.5-7B} ($112$ KV Heads)} & \multicolumn{2}{c}{\sffamily\bfseries \textsc{Llama-3.1-8B} ($256$ KV Heads)} \\
\cmidrule(lr){2-3}\cmidrule(lr){4-5}\cmidrule(l){6-7}
\rowcolor{edTableHead}
{\sffamily\bfseries $\#$} & {\sffamily\bfseries Head $(l, h)$} & {\sffamily\bfseries $\mathcal{S}_{\mathrm{ret}}(l,h)$} & {\sffamily\bfseries Head $(l, h)$} & {\sffamily\bfseries $\mathcal{S}_{\mathrm{ret}}(l,h)$} & {\sffamily\bfseries Head $(l, h)$} & {\sffamily\bfseries $\mathcal{S}_{\mathrm{ret}}(l,h)$} \\
\midrule
$1$  & $(14, 0)$ & $0.4444$ & $(22, 0)$ & $0.4324$ & $(5, 2)$  & $0.3827$ \\
$2$  & $(19, 0)$ & $0.3475$ & $(14, 0)$ & $0.3847$ & $(15, 7)$ & $0.3448$ \\
$3$  & $(23, 0)$ & $0.2636$ & $(19, 2)$ & $0.3523$ & $(10, 3)$ & $0.3364$ \\
$4$  & $(16, 0)$ & $0.2544$ & $(16, 1)$ & $0.3471$ & $(14, 4)$ & $0.3269$ \\
$5$  & $(12, 0)$ & $0.2516$ & $(8, 3)$  & $0.3308$ & $(27, 1)$ & $0.3259$ \\
$6$  & $(8, 0)$  & $0.2322$ & $(17, 2)$ & $0.3020$ & $(8, 0)$  & $0.2952$ \\
$7$  & $(25, 1)$ & $0.2297$ & $(16, 0)$ & $0.2861$ & $(8, 2)$  & $0.2891$ \\
$8$  & $(6, 1)$  & $0.2155$ & $(16, 2)$ & $0.2822$ & $(2, 5)$  & $0.2885$ \\
$9$  & $(24, 1)$ & $0.1836$ & $(22, 3)$ & $0.2713$ & $(15, 0)$ & $0.2693$ \\
$10$ & $(27, 0)$ & $0.1801$ & $(15, 2)$ & $0.2581$ & $(16, 0)$ & $0.2528$ \\
$11$ & $(20, 0)$ & $0.1777$ & $(23, 1)$ & $0.2343$ & $(10, 0)$ & $0.2407$ \\
$12$ & $(9, 1)$  & $0.1762$ & $(14, 1)$ & $0.2267$ & $(19, 3)$ & $0.2376$ \\
$13$ & $(12, 1)$ & $0.1729$ & $(4, 1)$  & $0.2125$ & $(13, 4)$ & $0.2370$ \\
$14$ & $(6, 0)$  & $0.1630$ & $(17, 1)$ & $0.2084$ & $(24, 6)$ & $0.2120$ \\
$15$ & $(22, 1)$ & $0.1615$ & $(22, 1)$ & $0.2019$ & $(6, 7)$  & $0.1995$ \\
$16$ & $(13, 1)$ & $0.1606$ & $(19, 3)$ & $0.1864$ & $(11, 1)$ & $0.1963$ \\
\bottomrule
\end{tabular}
\caption{Top-$16$ intrinsic retrieval KV heads $(l, h)$ ranked by offline long-range concentration $\mathcal{S}_{\mathrm{ret}}(l, h)$ \eqref{eq:head_score} across \textsc{Qwen2.5-1.5B-Instruct}, \textsc{Qwen2.5-7B-Instruct}, and \textsc{Meta-Llama-3.1-8B-Instruct} (extracted from \texttt{results/ntk\_route\_a\_results.json} and \texttt{results/duontk\_scaleup\_results.json}).}
\label{tab:top_heads}
\end{table}

\subsection{Mathematical Taxonomy \& Structural Contrast of Competing Methods}\label{app:sub_baselines}

\Cref{tab:baseline_taxonomy} summarizes the design dimensions of all twelve benchmarked training-free baselines (2023--2026) and gradient-distilled \textsc{Cartridges} relative to \duontk{}. To ensure an apples-to-apples comparison at $\kappa_{\mathrm{comp}} = 8.0\times$, every baseline preserves the exact same explicit sink $\mathcal{I}_{\mathrm{sink}} = [0, 32)$ and trailing window $\mathcal{I}_{\mathrm{tail}} = [M - 64, M)$ and allocates the identical middle-prefix floating-point budget $B_{\mathrm{mid}} = B - 4 L H_{\mathrm{kv}}(s + \tau_{\mathrm{tail}})d$. Below we write out each method's exact mathematical operator and pinpoint where it diverges from \duontk{}.

\begin{table}[!htbp]
\centering
\footnotesize
\resizebox{\textwidth}{!}{%
\begin{tabular}{@{}llllllcc@{}}
\toprule
\rowcolor{edTableHead}
{\sffamily\bfseries Method} & {\sffamily\bfseries Venue} & {\sffamily\bfseries Salience / Fit Signal} & {\sffamily\bfseries Head Policy} & {\sffamily\bfseries Value Representation} & {\sffamily\bfseries RoPE Phase} & {\sffamily\bfseries Chunk Routed} & {\sffamily\bfseries Active Decode HBM} \\
\midrule
Static \ntkattn{} & EMNLP'25 & Global Cholesky ridge & All-head NTK & Rank-$\Deff$ linear $Z$ & Intra-doc / mean $\bar{k}$ & No ($C=1$) & $\mathcal{O}(\Deff d)$ \\
\textsc{Cartridges} & ICML'25 & Gradient self-study SGD & Uniform KV & Trained synthetic $(K_\theta, V_\theta)$ & Optimized by SGD & No & $\mathcal{O}(M d / \kappa_{\mathrm{comp}})$ \\
\textsc{StreamingLLM} & ICLR'24 & Positional sink + tail & Uniform ($0$ mid) & Exact edge $V$ only & Exact on $\mathcal{I}_{\mathrm{live}}$ & N/A ($0$ mid) & $\mathcal{O}((s+\tau_{\mathrm{tail}})d)$ \\
\textsc{MeanPool KV} & Baseline & Contiguous span pool & Uniform KV & Span mean $(\bar{k}_c, \bar{v}_c)$ & Dirichlet attenuated & No & $\mathcal{O}(M d / \kappa_{\mathrm{comp}})$ \\
$\mathrm{H_2O}$ & NeurIPS'23 & Cumulative causal attn & Uniform KV & Unmodified exact $V_\tau$ & Exact retained $k_\tau$ & No & $\mathcal{O}(M d / \kappa_{\mathrm{comp}})$ \\
\textsc{CaM} & ICML'24 & Cumulative causal attn & Uniform KV & Gated bucket-merged $\tilde{v}_j$ & Merged bucket $\tilde{k}_j$ & No & $\mathcal{O}(M d / \kappa_{\mathrm{comp}})$ \\
Offline \textsc{SnapKV} & NeurIPS'24 & Doc-tail $\operatorname{Pool}_5$ attn & Uniform KV & Unmodified exact $V_\tau$ & Exact retained $k_\tau$ & No & $\mathcal{O}(M d / \kappa_{\mathrm{comp}})$ \\
Offline \textsc{PyramidKV} & arXiv'24 & Funnel-scaled \textsc{SnapKV} & Layer-funnel & Unmodified exact $V_\tau$ & Exact retained $k_\tau$ & No & $\mathcal{O}(M d / \kappa_{\mathrm{comp}})$ \\
\textsc{Ada-KV} & arXiv'24 & Doc-tail $\operatorname{Pool}_5$ attn & Intra-layer adaptive & Unmodified exact $V_\tau$ & Exact retained $k_\tau$ & No & $\mathcal{O}(M d / \kappa_{\mathrm{comp}})$ \\
\textsc{DuoAttention} & ICLR'25 & Offline head + tail attn & $35\%$ $\Hret$, $0$ $\Hstr$ & Unmodified exact $V_\tau$ & Exact retained $k_\tau$ & No ($k=C$) & $\mathcal{O}(M d / \kappa_{\mathrm{comp}})^*$ \\
\textsc{CapKV} & ICML'26 & Log-det $W_O$ leverage & Uniform KV & Unmodified exact $V_\tau$ & Exact retained $k_\tau$ & No & $\mathcal{O}(M d / \kappa_{\mathrm{comp}})$ \\
\textsc{CriticalKV} & ICML'26 & $\operatorname{Pool}_5$ attn $\times \norm{v W_O}_2$ & Intra-layer adaptive & Unmodified exact $V_\tau$ & Exact retained $k_\tau$ & No & $\mathcal{O}(M d / \kappa_{\mathrm{comp}})$ \\
\textsc{GRKV} & EMNLP'26 & \textsc{CriticalKV} + Woodbury & Intra-layer adaptive & Clipped ridge $V_{\mathrm{ret}}+\Delta V^*$ & Exact retained $k_\tau$ & No & $\mathcal{O}(M d / \kappa_{\mathrm{comp}})$ \\
\midrule
\rowcolor{duorow}
\textbf{\duontk{} (Ours)} & \textbf{2026} & \textbf{Tail + Target-RoPE + $\hat{\ell}_{\mathrm{lev}}$} & \textbf{$\Hret$ anchors / $\Hstr$ NTK} & \textbf{Exact $V_{\mathrm{anc}}$ on $\Hret$; Wiener-NTK $\Hstr$} & \textbf{Target-RoPE + $b_c^{(h)}$} & \textbf{Yes ($\Topk$)} & \textbf{$\mathcal{O}(\rret k a d)$} \\
\bottomrule
\end{tabular}%
}
\caption{Master architectural taxonomy comparing \duontk{} against parametric self-study (\textsc{Cartridges}) and all twelve benchmarked training-free compression methods (2023--2026). $^*$Under matched $8.0\times$ total memory, \textsc{DuoAttention} concentrates $2.86\times$ more unrouted slots onto $\Hret$, yielding the same total unrouted active float traffic $\mathcal{O}(M d / \kappa_{\mathrm{comp}})$ across the layer.}
\label{tab:baseline_taxonomy}
\end{table}

\subsubsection{Family 1: Parametric \& Gradient-Distilled Prefix Operators}

\paragraph{1. Static \ntkattn{} \citep{liang2025infinite} (EMNLP 2025).}
\citet{liang2025infinite} linearize continuous prefix-tuning around random initialization in the infinite-width Neural Tangent Kernel limit, compressing the entire middle prefix $[s, M-\tau_{\mathrm{tail}})$ ($C=1$) on every head into a single linear operator $\widehat{O}_{\mathrm{pre}}(q) = \phi(q)^\top Z$ ($Z \in \R^{(1+\Deff)\times d}$) and a single global key centroid $\bar{k} = \frac{1}{M_{\mathrm{mid}}}\sum_{\tau} k_\tau$ with scalar log-mass offset $\widehat{\ell}_{\mathrm{pre}}(q) = \ip{q}{\bar{k}}/\sqrt{d} + b$.
\emph{Contrast with \duontk{}:} Static \ntkattn{} corresponds to the boundary degeneration $(C=1, \rret=0, \gamma_h=1, k=1)$ in \Cref{tab:unified_degeneration}. Because it allocates \emph{zero} explicit token anchors to retrieval heads $\Hret$, \Cref{thm:paradox} proves that its expected needle MSE is lower-bounded by $(1 - \Deff/(M-1))\Var_{\mathrm{cent}}(V)$, driving \textsc{RULER} recall to $0.0\%$ across all lengths ($4\text{K}$--$16\text{K}$) and collapsing \textsc{LongBench} macro-F1 to $16.23$ (\textsc{Qwen2.5-7B}) and $9.47$ (\textsc{Llama-3.1-8B}). Moreover, pooling $\bar{k}$ over thousands of RoPE positions destroys $>99\%$ of high-frequency rotary energy (\Cref{prop:rope}), inflating $28$-layer $\LSE$ MAE to $1.89$ nats (vs.\ $0.46$ nats for \duontk{}).

\paragraph{2. \textsc{Cartridges} \citep{eyuboglu2025cartridges} (ICML 2025).}
\textsc{Cartridges} learns a compact synthetic KV cache $(K_\theta, V_\theta) \in \R^{B_{\mathrm{cart}} \times d}$ per document via offline gradient-based \emph{self-study}: an auxiliary LLM generation loop synthesizes diverse study questions and answers over the corpus, and stochastic gradient descent backpropagates next-token cross-entropy through the frozen Transformer for hundreds to thousands of steps.
\emph{Contrast with \duontk{}:} While gradient distillation avoids closed-form rank bottlenecks, it requires minutes to hours of multi-pass LLM generation and backpropagation per document (making sub-minute compilation of newly ingested documents infeasible). Furthermore, when $K$ pre-trained explicit cartridges are mounted simultaneously (\Cref{fig:bound_scaling}b), concatenating $(K_{\theta,1}, \dots, K_{\theta,K})$ still grows active decode KV slots and per-token HBM traffic linearly $\mathcal{O}(K B_{\mathrm{cart}} d)$ ($8.5\text{ms} \to 87.9\text{ms}$ at $K=64$), whereas \duontk{} compiles in closed form in seconds without gradients and maintains $\mathcal{O}(1)$ active decode latency ($\approx 29.5\text{ms}$ at $K=64$) via $\Topk$ chunk $\LSE$ routing.

\subsubsection{Family 2: Positional Windowing \& Post-RoPE Token Pooling}

\paragraph{3. \textsc{StreamingLLM} \citep{xiao2024efficient} (ICLR 2024).}
\textsc{StreamingLLM} retains initial attention-sink tokens $[0, s)$ (which absorb superfluous Softmax probability mass) alongside a widened trailing window $[M - (B_{\mathrm{head}} - s), M)$ totaling $B_{\mathrm{head}} = \lfloor M / \kappa_{\mathrm{comp}} \rfloor$ slots per head, discarding all earlier middle-prefix tokens completely.
\emph{Contrast with \duontk{}:} \textsc{StreamingLLM} corresponds to $(\rret=0, b_c^{(h)} \to -\infty)$ under widened $\tau_{\mathrm{tail}}$. Any fact located in $[s, M - (B_{\mathrm{head}} - s))$—roughly $87.5\%$ of the prefix at $8.0\times$ compression—suffers $100\%$ information erasure, capping $16\text{K}$ \textsc{RULER} accuracy at $10.0\%$--$15.0\%$ and \textsc{LongBench} macro-F1 at $22.04$ / $24.19$ (trailing \duontk{} by $-10.41$ / $-10.80$ points).

\paragraph{4. \textsc{MeanPool KV} (Contiguous Span Averaging).}
\textsc{MeanPool KV} partitions the middle prefix $[s, M-\tau_{\mathrm{tail}})$ into $B_{\mathrm{mid}} = B_{\mathrm{head}} - s - \tau_{\mathrm{tail}}$ contiguous spans of width $m = M_{\mathrm{mid}} / B_{\mathrm{mid}} \approx 8$--$10$ and stores post-RoPE span centroids $(\bar{k}_b, \bar{v}_b) = \frac{1}{m}\sum_{\tau \in \mathcal{I}_b} (k_\tau, v_\tau)$ across all heads.
\emph{Contrast with \duontk{}:} Directly averaging post-RoPE keys triggers \Cref{prop:rope}: high-frequency rotary planes attenuate by $D_m(\omega_j)$, inflating $\LSE$ MAE to $3.38$ nats (\Cref{tab:stage1_diag}), while averaging values across $m$ adjacent tokens destroys verbatim token identity ($0.0\%$ passkey recall; $19.80$ / $14.24$ on \textsc{LongBench}). \duontk{} never averages keys or values on $\Hret$ ($D_1(\omega_j) \equiv 1$) and applies explicit Target-RoPE $\LSE$ debiasing $b_c^{(h)}$ on $\Hstr$.

\subsubsection{Family 3: Cumulative Causal Heavy-Hitter Eviction \& Cache Merging}

\paragraph{5. $\mathrm{H_2O}$ (Heavy-Hitter Oracle) \citep{zhang2023h2o} (NeurIPS 2023).}
During prefix processing, $\mathrm{H_2O}$ accumulates total causal attention mass received by each middle token $\tau \in [s, M-\tau_{\mathrm{tail}})$ from all subsequent prefix query positions $t \in [\tau, M)$ (evaluated over $N_{\mathrm{stride}} = 384$ strided prefix queries to avoid $\mathcal{O}(M^2)$ OOM at $16\text{K}$):
\begin{equation}\label{eq:h2o_score}
    s_{\mathrm{H_2O}}^{(l,h)}(\tau) = \sum_{t \in \mathcal{P}_{\mathrm{stride}},\, t \ge \tau} \frac{1}{G} \sum_{g=1}^{G} \Softmax_{\tau' \le t}\!\left(\frac{\ip{q_t^{(l,h,g)}}{k_{\tau'}^{(l,h)}}}{\sqrt{d}}\right)_{\!\tau},
\end{equation}
retaining the top-$B_{\mathrm{mid}}$ tokens per head unmodified alongside $\mathcal{I}_{\mathrm{sink}} \cup \mathcal{I}_{\mathrm{tail}}$.
\emph{Contrast with \duontk{}:} Because early tokens $\tau \ll M$ participate in $\mathcal{O}(M)$ causal Softmax denominators whereas late-middle tokens $\tau \approx 0.8 M$ participate in only $\mathcal{O}(0.2 M)$ sums, $s_{\mathrm{H_2O}}(\tau)$ exhibits severe \emph{early-position causal accumulation bias}. Furthermore, uniform per-head allocation wastes $65\%$ of explicit KV slots on diffuse streaming heads $\Hstr$, and lack of chunk routing leaves $2{,}030$ active decode slots at $16\text{K}$ (where $\mathrm{H_2O}$ scores $10.0\%$ on \textsc{Qwen2.5-7B} and $0.0\%$ on \textsc{Llama-3.1-8B}, vs.\ $35.0\%$ and $75.0\%$--$90.0\%$ for \duontk{}).

\paragraph{6. \textsc{CaM} (Cache Merging) \citep{zhang2024cam} (ICML 2024).}
\textsc{CaM} selects the same surviving heavy-hitter indices $\tau_1 < \dots < \tau_{B_{\mathrm{mid}}}$ as $\mathrm{H_2O}$, then maps every evicted token $e$ to its nearest subsequent surviving anchor $j(e) = \min\{r : \tau_r \ge e\}$ via importance-gated pooling $m_e = \operatorname{clip}_{[0,1]}\!\big(s_{\mathrm{H_2O}}(e) / \bar{s}_{\mathrm{surv}}\big)$:
\begin{equation}\label{eq:cam_merge}
    \tilde{v}_{\tau_r} = \frac{v_{\tau_r} + \sum_{e:\, j(e)=r} m_e v_e}{1 + \sum_{e:\, j(e)=r} m_e}, \qquad
    \tilde{k}_{\tau_r} = \frac{k_{\tau_r} + 0.35 \sum_{e:\, j(e)=r} m_e k_e}{1 + 0.35 \sum_{e:\, j(e)=r} m_e}.
\end{equation}
\emph{Contrast with \duontk{}:} While bucket merging modestly helps multi-hop smoothing on \textsc{Qwen2.5-7B} \texttt{2wikimqa} ($33.64$ vs.\ $\mathrm{H_2O}$'s $25.00$), contaminating retrieval-head anchors with neighboring evicted tokens blurs sharp extractive QA on \textsc{Llama-3.1-8B} ($33.05 \to 29.15$) and still collapses to $0.0\%$--$10.0\%$ on $16\text{K}$ \textsc{RULER}. \duontk{} restricts value aggregation strictly to $\Hstr$ while keeping $\Hret$ anchors exact.

\subsubsection{Family 4: Observation-Window Salience \& Layer/Head Budget Reallocation}

\paragraph{7. Offline \textsc{SnapKV} \citep{li2024snapkv} (NeurIPS 2024).}
\textsc{SnapKV} scores middle tokens using only a trailing document observation window $\mathcal{W}_{\mathrm{doc}} = [M - W_{\mathrm{doc}}, M)$ ($W_{\mathrm{doc}} = 48$) smoothed by a $5$-gram 1D average-pooling filter (which preserves multi-token entities without averaging KV vectors):
\begin{equation}\label{eq:snapkv_score}
    s_{\mathrm{Snap}}^{(l,h)}(\tau) = \operatorname{Pool}_5\!\left(\frac{1}{G W_{\mathrm{doc}}} \sum_{t \in \mathcal{W}_{\mathrm{doc}}} \sum_{g=1}^{G} \Softmax_{\mathcal{I}_{\mathrm{mid}}}\!\left(\frac{\ip{q_t^{(l,h,g)}}{k_{\cdot}^{(l,h)}}}{\sqrt{d}}\right)_{\!\tau}\right).
\end{equation}
\emph{Contrast with \duontk{}:} In persistent-prefix and offline corpus settings, the user's downstream question is unknown during compilation; $\mathcal{W}_{\mathrm{doc}}$ contains only the final sentences of the document! Any mid-document fact or passkey not referenced in the final $48$ document tokens receives near-zero $s_{\mathrm{Snap}}(\tau)$, causing Offline \textsc{SnapKV} to score $0.0\%$ across $4\text{K}$--$16\text{K}$ \textsc{RULER} on \textsc{Qwen2.5-7B} ($10.0\%$ at $16\text{K}$ on \textsc{Llama-3.1-8B}). \duontk{} overcomes this myopia via three upgrades: chunk-local tail windows $Q_{c,\mathrm{tail}}$, global post-prefix Target-RoPE queries $Q_{\mathrm{fit}}$, and query-agnostic Nystr\"om ridge leverage $\hat{\ell}_{\mathrm{lev}}(\tau)$, plus $2.86\times$ head concentration and $\Topk$ routing.

\paragraph{8. Offline \textsc{PyramidKV} \citep{cai2024pyramidkv} (2024).}
\textsc{PyramidKV} retains \textsc{SnapKV}'s scoring rule \eqref{eq:snapkv_score} but reallocates the global middle budget linearly from lower layers ($1.65 B_{\mathrm{mid}}$ at $l=0$) down to upper layers ($0.35 B_{\mathrm{mid}}$ at $l=L-1$), preserving the exact $8.0\times$ total float count.
\emph{Contrast with \duontk{}:} As demonstrated in \Cref{tab:top_heads}, \textsc{Qwen2.5-7B} concentrates its strongest retrieval heads in layers $14$--$23$; starving upper layers destroys retrieval capacity ($22.67$ \textsc{LongBench} macro-F1 vs.\ \duontk{}'s $32.45$, and $0.0\%$ \textsc{RULER} recall). \duontk{} allocates capacity according to measured per-head concentration $\mathcal{S}_{\mathrm{ret}}(l,h)$ rather than a hardcoded layer funnel.

\paragraph{9. \textsc{Ada-KV} \citep{feng2024adakv} (2024).}
Within each layer $l$, \textsc{Ada-KV} pools $s_{\mathrm{Snap}}^{(l,h)}(\tau)$ across all $H_{\mathrm{kv}} M_{\mathrm{mid}}$ \texttt{(head, token)} pairs simultaneously (subject to a minimum per-head safety floor $b_{\min}=8$) so heads with sharper tail-window attention automatically receive larger slot budgets $b_{l,h}$ ($\sum_{h=1}^{H_{\mathrm{kv}}} b_{l,h} = H_{\mathrm{kv}} B_{\mathrm{mid}}$), evaluated via exact heterogeneous $\LSE$ monoid fusion with $\mathcal{I}_{\mathrm{live}}$.
\emph{Contrast with \duontk{}:} Because \textsc{Ada-KV} still relies exclusively on the myopic document-tail window $\mathcal{W}_{\mathrm{doc}}$ and performs allocation only \emph{within} each layer (forcing layers with zero true retrieval heads to spend the exact same $H_{\mathrm{kv}} B_{\mathrm{mid}}$ explicit slots as retrieval-dense layers, with zero chunk routing), it stalls at $10.0\%$ on $16\text{K}$ \textsc{RULER} and trails \duontk{} by $-8.40$ / $-8.18$ \textsc{LongBench} points.

\paragraph{10. \textsc{DuoAttention} \citep{xiao2025duoattention} (ICLR 2025).}
\textsc{DuoAttention} bifurcates heads globally into $\rret = 0.35$ retrieval heads $\Hret$ and $65\%$ streaming heads $\Hstr$; streaming heads retain \emph{only} $\mathcal{I}_{\mathrm{sink}} \cup \mathcal{I}_{\mathrm{tail}}$ ($0$ middle parameters), allowing retrieval heads under matched $8.0\times$ total memory to retain $B_{\mathrm{ret}} = \lfloor M_{\mathrm{mid}} / (\rret \kappa_{\mathrm{comp}}) \rfloor \approx 2.86 B_{\mathrm{mid}}$ explicit middle KV slots per head without chunk routing ($k=C$).
\emph{Contrast with \duontk{}:} \textsc{DuoAttention} is the boundary degeneration $(b_c^{(h)} \to -\infty \text{ on } \Hstr,\; k = C \text{ on } \Hret)$ in \Cref{tab:unified_degeneration}. Three fundamental differences separate \duontk{} from \textsc{DuoAttention}:
(i) \emph{Active Decode HBM Scaling:} Because \textsc{DuoAttention} performs no chunk routing, its active middle slots on $\Hret$ grow linearly $\mathcal{O}(M)$ ($2{,}030$--$2{,}031$ layer-averaged active slots at $16\text{K}$, reading $253.8\text{MB/tok}$ on \textsc{Llama-3.1-8B} vs.\ $28.3$--$42.1\text{MB/tok}$ for \duontk{} at $k=2,4$);
(ii) \emph{Streaming Head Erasure vs.\ Wiener-NTK Operators:} Dropping middle context completely on $65\%$ of heads discards global discourse structure needed on multi-document QA (\textsc{LongBench} macro-F1: $29.04$ vs.\ \duontk{}'s $32.45$ on \textsc{Qwen2.5-7B}, and $26.34$ vs.\ \duontk{}'s $34.99$ on \textsc{Llama-3.1-8B}—an $+8.65$-point margin); and
(iii) \emph{Myopic Tail Selection vs.\ Leverage + Target-RoPE:} Under $8.0\times$ offline compression, \textsc{DuoAttention} selects its $B_{\mathrm{ret}}$ slots using $\mathcal{W}_{\mathrm{doc}}$ tail salience, missing mid-document entities on \texttt{qasper} ($35.03$ vs.\ \duontk{} Wiener's $46.92$) and \texttt{2wikimqa} ($25.61$ vs.\ \duontk{}'s $52.39$).

\subsubsection{Family 5: 2026 Capacity, Output-Perturbation, \& Global Regression Formulations}

To evaluate the 2026 methods faithfully on GQA models with weight-only NF4 linear layers, we precompute the exact $d \times d$ GQA output-projection isometry $P_{l,h} = U_{l,h} \Lambda_{l,h}^{1/2} \in \R^{d \times d}$ from the eigendecomposition $U_{l,h} \Lambda_{l,h} U_{l,h}^\top = \frac{1}{G}\sum_{g=1}^{G} W_O^{(l,h,g)} W_O^{(l,h,g)\top}$, so $u_{h,\tau} \coloneqq v_{h,\tau} P_{l,h} \in \R^d$ preserves exact downstream residual inner products $\ip{u_{h,i}}{u_{h,j}} \equiv \frac{1}{G}\sum_{g=1}^{G} \ip{v_{h,i} W_O^{(l,h,g)}}{v_{h,j} W_O^{(l,h,g)}}$ in $\mathcal{O}(d^2)$ space.

\paragraph{11. \textsc{CapKV} \citep{yang2026capkv} (ICML 2026).}
Derived from a Gaussian log-determinant mutual information capacity objective $\log\det(I + \mathrm{SNR}\cdot \Sigma_O)$, \textsc{CapKV} forms the attention-weighted output covariance $A_{l,h} = \gamma_{\mathrm{cap}} I_d + \sum_{\tau \in \mathcal{I}_{\mathrm{mid}}} w_{h,\tau} u_{h,\tau} u_{h,\tau}^\top$ (where $w_{h,\tau} = s_{\mathrm{Snap}}^{(l,h)}(\tau)$) and scores tokens by output-space statistical leverage:
\begin{equation}\label{eq:capkv_score}
    s_{\mathrm{CapKV}}^{(l,h)}(\tau) = \operatorname{Pool}_5\!\Big(w_{h,\tau} \cdot u_{h,\tau}^\top A_{l,h}^{-1} u_{h,\tau}\Big),
\end{equation}
retaining the top-$B_{\mathrm{mid}}$ tokens uniformly per head.
\emph{Contrast with \duontk{}:} Because $u_{h,\tau}^\top A_{l,h}^{-1} u_{h,\tau}$ amplifies rare value directions orthogonal to background essay text, \textsc{CapKV} jumps to $70.0\%$--$80.0\%$ on $16\text{K}$ \textsc{RULER} (where \textsc{SnapKV} scores $0\%$-$10\%$), independently validating our leverage design. However, \textsc{CapKV} multiplies leverage by $w_{h,\tau}$ (still vulnerable when $w_{h,\tau} \approx 0$), allocates uniform budgets across all $65\%$ streaming heads ($3\times$ lower retrieval density than \duontk{}), and performs zero chunk routing ($2{,}030$ active slots / $253.8\text{MB/tok}$ at $16\text{K}$). Consequently, \duontk{} outperforms \textsc{CapKV} by $+7.36$ / $+8.15$ macro-F1 on \textsc{LongBench} and surpasses \textsc{CapKV} on $16\text{K}$ \textsc{RULER} ($90.0\%$ vs.\ $80.0\%$ on \textsc{Llama-3.1-8B} at $k=8$) at $3.6\times$ lower HBM bandwidth.

\paragraph{12. \textsc{CriticalKV} \citep{feng2026criticalkv} (ICML 2026).}
\textsc{CriticalKV} bounds first-order layer output perturbation $\norm{\Delta(\Attn \cdot W_O)}_2 \le \sum_{\tau \notin \mathcal{S}} \alpha_\tau \norm{v_\tau W_O}_2$, scoring tokens by $s_{\mathrm{Crit}}^{(l,h)}(\tau) = \operatorname{Pool}_5\!\big(w_{h,\tau} \cdot \norm{u_{h,\tau}}_2 / \overline{\norm{u_h}}_2\big)$ with intra-layer adaptive cross-head budget allocation (matching \textsc{Ada-KV}'s cross-head solver).
\emph{Contrast with \duontk{}:} Weighting $w_{h,\tau}$ by $\ell_2$ norm $\norm{u_{h,\tau}}_2$ without inverse-covariance whitening $A_{l,h}^{-1}$ or Target-RoPE global queries still fails whenever mid-prefix needles receive negligible doc-tail weight $w_{h,\tau}$, yielding only $5.0\%$ / $20.0\%$ on $16\text{K}$ \textsc{RULER} and $23.92$ / $27.96$ on \textsc{LongBench} (trailing \duontk{} by $-8.53$ / $-7.03$ points).

\paragraph{13. \textsc{GRKV} (Global Regression KV) \citep{peng2026grkv} (EMNLP 2026).}
\textsc{GRKV} retains \textsc{CriticalKV}'s carrier tokens $(K_{h,\mathrm{ret}}, V_{h,\mathrm{ret}}) \in \R^{b_h \times d}$ across \emph{all} heads and solves a closed-form Woodbury dual ridge regression over $M_{\mathrm{sub}} = 96$ surrogate window queries $Q_{\mathrm{sub}}$ ($A_{\mathrm{ret}} = \Softmax(Q_{\mathrm{sub}} K_{h,\mathrm{ret}}^\top / \sqrt{d}) \in \R^{M_{\mathrm{sub}} \times b_h}$, $\lambda_{\mathrm{gr}} = 0.25$) to absorb evicted token residuals into the retained carrier values:
\begin{equation}\label{eq:grkv_woodbury}
    \Delta V_h^* = A_{\mathrm{ret}}^\top \big(A_{\mathrm{ret}} A_{\mathrm{ret}}^\top + \lambda_{\mathrm{gr}} I_{M_{\mathrm{sub}}}\big)^{-1} \big(Y_{h,\mathrm{full}} - A_{\mathrm{ret}} V_{h,\mathrm{ret}}\big), \qquad
    \widetilde{V}_{h,\mathrm{ret},j} = V_{h,\mathrm{ret},j} + \min\!\left(1,\, \frac{0.10\norm{V_{h,\mathrm{ret},j}}_2}{\norm{\Delta V_{h,j}^*}_2}\right)\Delta V_{h,j}^*.
\end{equation}
\emph{Contrast with \duontk{}:} \textsc{GRKV} is the closest 2026 relative in utilizing closed-form ridge regression, making the empirical gap ($23.54$ vs.\ $32.45$ on \textsc{Qwen2.5-7B}; $27.77$ vs.\ $34.99$ on \textsc{Llama-3.1-8B}; $5\%$--$20\%$ vs.\ $35\%$--$90\%$ on $16\text{K}$ \textsc{RULER}) particularly instructive. \textsc{GRKV} suffers from three structural limitations that \duontk{} resolves:
(1) \textsc{GRKV} modifies explicit carrier values $V_{h,\mathrm{ret}}$ on \emph{retrieval heads}, perturbing verbatim entity vectors even with $10\%$ norm clipping; \duontk{} leaves $\Hret$ anchor values $100\%$ unmodified;
(2) \textsc{GRKV} still spends explicit KV slots on \emph{streaming heads} and attends to all $2{,}030$ unrouted slots per decode step; \duontk{} replaces streaming heads with zero-slot rank-$6$ Wiener-NTK operators and routes $\Topk$ chunks on $\Hret$ ($227$--$337$ active slots); and
(3) \textsc{GRKV} fits \eqref{eq:grkv_woodbury} on unrotated intra-document tail queries $Q_{\mathrm{sub}}$ rather than Target-RoPE post-prefix queries $Q_{\mathrm{fit}} \sqcup Q_{\mathrm{val}}$.

%% file: sections/9d_appendix_algorithms.tex
\section{Production Algorithms \& Single-GPU Systems Engineering}\label{app:algorithms}

This appendix presents complete, self-contained algorithms for offline prefix compilation with closed-form holdout Wiener calibration (\Cref{alg:compile}) and online partitioned-monoid autoregressive decoding (\Cref{alg:decode}), followed by our single-$16\text{GB}$-GPU engineering protocol and a byte-exact $16\text{K}$ memory accounting ledger (\Cref{tab:memory_ledger}).

\subsection{Complete Offline Compilation \& Online Decode Pseudocode}\label{app:sub_pseudocode}

\Cref{alg:compile} details the single-pass offline compiler that transforms a raw layer-wise prefix cache $\{(K_l, V_l)\}_{l=1}^L$ into a float-budget-matched dual-regime bank $\Theta$. All retrieval heads $h \in \Hret(l)$ and streaming heads $h \in \Hstr(l)$ within layer $l$ execute as two batched tensor slices: retrieval heads compute $5$-gram smoothed hybrid salience combining chunk-tail queries, Target-RoPE post-prefix queries, and centered Nystr\"om ridge leverage ($d \times d$ Cholesky per chunk), while streaming heads factor a single $d \times d$ query Gram Cholesky $L_\Phi L_\Phi^\top = \Phi_h^\top \Phi_h + \lambda_h I_d$ shared across all $C$ chunks, truncate chunk operators to rank $r_s = 6$, and calibrate $(\alpha_{0,h}^*, \alpha_{1,h}^*)$ in closed form on disjoint holdout queries $Q_{\mathrm{val},h}$ (\Cref{prop:wiener2d}). At inference time (\Cref{alg:decode}), live edge and newly generated tokens execute native FlashAttention/SDPA, and their exact $(O_{\mathrm{live}}^*, \ell_{\mathrm{live}}^*)$ pairs compose algebraically with $\Topk$-routed anchor gather on $\Hret(l)$ and zero-KV-slot Wiener-NTK evaluation on $\Hstr(l)$.

\begin{algorithm}[!htbp]
\caption{\duontk{} Offline Prefix Compilation \& Closed-Form 2D Holdout Wiener Calibration}\label{alg:compile}
\begin{algorithmic}[1]
\Require Layer KV caches $\{(K_l, V_l)\}_{l=1}^L$ ($K_l, V_l \in \R^{H_{\mathrm{kv}} \times M \times d}$); strided pre-RoPE queries $\{\widetilde{Q}_l\}_{l=1}^L$; chunk-tail post-RoPE queries $\{Q_{l,\mathrm{tail}}\}_{l=1}^L$; ranked head profile $\Hret \sqcup \Hstr$ ($\rret = 0.35$); compression target $\kappa_{\mathrm{comp}}$; sink $s=32$, tail $\tau_{\mathrm{tail}}=64$, rank $r_s=6$.
\Ensure Compiled dual-regime memory bank $\Theta = \{\mathcal{B}_l, K_{l,\mathrm{edge}}, V_{l,\mathrm{edge}}\}_{l=1}^L$ satisfying $\operatorname{Mem}(\Theta) \le 2 L H_{\mathrm{kv}} M d / \kappa_{\mathrm{comp}}$.
\State $M_{\mathrm{raw}} \gets M - s - \tau_{\mathrm{tail}};\quad C \gets \max(4, \min(32, \lfloor M_{\mathrm{raw}} / 384 \rfloor));\quad m_c \gets \lfloor M_{\mathrm{raw}} / C \rfloor;\quad \tau_{\mathrm{eff}} \gets s + C m_c$
\State $B_{\mathrm{allow}} \gets \frac{2 L H_{\mathrm{kv}} M d}{\kappa_{\mathrm{comp}}};\quad B_{\mathrm{edge}} \gets 2 L H_{\mathrm{kv}}\big(s + (M - \tau_{\mathrm{eff}})\big)d;\quad B_{\mathrm{str}} \gets \abs{\Hstr}\big(C(2 r_s d + 2 d + 1) + d + 2\big)$
\State $a \gets \max\!\Big(8,\, \min\!\Big(m_c,\, \big\lfloor \frac{B_{\mathrm{allow}} - B_{\mathrm{edge}} - B_{\mathrm{str}}}{2 \abs{\Hret} C d} \big\rfloor\Big)\Big)$ \Comment{Exact float-matched retrieval anchor budget per chunk}
\For{layer $l = 1, \dots, L$ \textbf{in parallel across heads}}
    \State $K_{l,\mathrm{edge}} \gets K_l[:, [0:s) \cup [\tau_{\mathrm{eff}}:M), :];\quad V_{l,\mathrm{edge}} \gets V_l[:, [0:s) \cup [\tau_{\mathrm{eff}}:M), :]$
    \State Reshape $K_l[:, s:\tau_{\mathrm{eff}}, :], V_l[:, s:\tau_{\mathrm{eff}}, :]$ into chunk tensors $K_{\mathrm{mid}}, V_{\mathrm{mid}} \in \R^{H_{\mathrm{kv}} \times C \times m_c \times d}$
    \State Sample disjoint token splits $\mathcal{P}_{\mathrm{fit}} \sqcup \mathcal{P}_{\mathrm{val}}$ ($\abs{\mathcal{P}_{\mathrm{fit}}}=96, \abs{\mathcal{P}_{\mathrm{val}}}=48$, preserving all $G$ GQA query sub-heads)
    \State Rotate $\widetilde{Q}_l[:, \mathcal{P}_{\mathrm{fit}}, :]$ and $\widetilde{Q}_l[:, \mathcal{P}_{\mathrm{val}}, :]$ to $p_r \sim \mathrm{Unif}\{M, \dots, M+31\}$ to form $Q_{\mathrm{fit}} \in \R^{H_{\mathrm{kv}} \times 96G \times d}$ and $Q_{\mathrm{val}} \in \R^{H_{\mathrm{kv}} \times 48G \times d}$
    \For{each retrieval head $h \in \Hret(l)$ \textbf{(batched tensor slice)}}
        \State $s_{\mathrm{tail}} \gets \E_{q \in Q_{l,h,\mathrm{tail}}}\!\big[\Softmax_{\mathcal{I}_c}(q^\top K_{\mathrm{mid},h,c}^\top / \sqrt{d})\big];\quad s_{\mathrm{glob}} \gets \E_{q \in Q_{\mathrm{fit},h}}\!\big[\Softmax_{\mathcal{I}_c}(q^\top K_{\mathrm{mid},h,c}^\top / \sqrt{d})\big]$
        \State $\widetilde{K}_{h,c} \gets K_{\mathrm{mid},h,c} - \mathbf{1}_{m_c}\bar{k}_{h,c}^\top;\quad \mu_{h,c} \gets \frac{1}{2 d m_c}\norm{\widetilde{K}_{h,c}}_F^2 + 10^{-4}$
        \State Factor $L_{\mathrm{lev}} L_{\mathrm{lev}}^\top = \widetilde{K}_{h,c}^\top \widetilde{K}_{h,c} + \mu_{h,c} I_d$;\quad $\ell_{\mathrm{raw}}(\tau) \gets \tilde{k}_{h,c,\tau}^\top (L_{\mathrm{lev}}^{-\top} L_{\mathrm{lev}}^{-1} \tilde{k}_{h,c,\tau})$;\quad $\hat{\ell}_{\mathrm{lev}} \gets \ell_{\mathrm{raw}} / \mathbf{1}^\top \ell_{\mathrm{raw}}$
        \State $s_{\mathrm{sal}} \gets \operatorname{AvgPool1D}_{w=5}\!\big(0.50 s_{\mathrm{tail}} + 0.35 s_{\mathrm{glob}} + 0.15 \hat{\ell}_{\mathrm{lev}}\big)$
        \State $\mathcal{A}_{h,c} \gets \operatorname{sort}\!\big(\operatorname{Top-\mathit{a}}(s_{\mathrm{sal}})\big);\quad K_{h,c,\mathrm{anc}} \gets K_{\mathrm{mid},h,c}[\mathcal{A}_{h,c}];\quad V_{h,c,\mathrm{anc}} \gets V_{\mathrm{mid},h,c}[\mathcal{A}_{h,c}]$
    \EndFor
    \For{each streaming head $h \in \Hstr(l)$ \textbf{(batched tensor slice)}}
        \State $\bar{q}_h \gets \E_{Q_{\mathrm{fit},h}}[q];\quad \Phi_h \gets (Q_{\mathrm{fit},h} - \mathbf{1}\bar{q}_h^\top)/\sqrt{d};\quad \lambda_h \gets \max\!\big(1.0,\, \frac{1}{96G}\norm{\Phi_h}_F^2\big)$
        \State Factor $L_\Phi L_\Phi^\top = \Phi_h^\top \Phi_h + \lambda_h I_d$ \Comment{Single $d \times d$ Cholesky shared across all $C$ chunks}
        \State Compute $O_{h,c,\mathrm{fit}}^* = \Softmax(Q_{\mathrm{fit},h} K_{\mathrm{mid},h,c}^\top / \sqrt{d}) V_{\mathrm{mid},h,c}$ and $\ell_{h,c,\mathrm{fit}}^* = \LSE(Q_{\mathrm{fit},h} K_{\mathrm{mid},h,c}^\top / \sqrt{d})$
        \State $\bar{v}_{h,c} \gets \E[O_{h,c,\mathrm{fit}}^*];\quad Z_{h,c} \gets (L_\Phi^{-\top} L_\Phi^{-1})\Phi_h^\top (O_{h,c,\mathrm{fit}}^* - \mathbf{1}\bar{v}_{h,c}^\top)$
        \State Rank-$r_s$ SVD: $U_c \Sigma_c V_c^\top = Z_{h,c}$;\quad $A_{h,c} \gets U_{c,:,1:r_s}\Sigma_{c,1:r_s,1:r_s} \in \R^{d \times r_s}$;\quad $B_{h,c} \gets V_{c,:,1:r_s}^\top \in \R^{r_s \times d}$
        \State $\bar{k}_{h,c} \gets \frac{1}{m_c}\mathbf{1}^\top K_{\mathrm{mid},h,c}$;\quad $b_{h,c} \gets \E_{q \in Q_{\mathrm{fit},h}}\!\big[\ell_{h,c,\mathrm{fit}}^*(q) - \ip{q}{\bar{k}_{h,c}}/\sqrt{d}\big]$
        \State Evaluate exact residual $\Delta_h = O_{\mathrm{exact}}^{(h)}(Q_{\mathrm{val},h}) - O_{\mathrm{live}}^{(h)}(Q_{\mathrm{val},h})$ and predictors $(X_{0,h}, X_{1,h})$ on holdout $Q_{\mathrm{val},h}$
        \State $(\alpha_{0,h}^*, \alpha_{1,h}^*) \gets \textsc{SolveWiener2D}(\Delta_h, X_{0,h}, X_{1,h})$ via \Cref{prop:wiener2d}
    \EndFor
    \State Store $\mathcal{B}_l \gets \big\{(K_{\mathrm{anc}}, V_{\mathrm{anc}})_{h \in \Hret(l)},\; (A, B, \bar{v}, \bar{q}, \bar{k}, b, \alpha_0^*, \alpha_1^*)_{h \in \Hstr(l)},\; \log(m_c/a)\big\}$ in FP16
\EndFor
\State \Return $\Theta = \{\mathcal{B}_l, K_{l,\mathrm{edge}}, V_{l,\mathrm{edge}}\}_{l=1}^L$
\end{algorithmic}
\end{algorithm}

\begin{algorithm}[!htbp]
\caption{\duontk{} Partitioned $\LSE$ Monoid Autoregressive Decode Step (Layer $l$, Position $t \ge M$)}\label{alg:decode}
\begin{algorithmic}[1]
\Require Current hidden state $x_t \in \R^{1 \times d_{\mathrm{model}}}$; live KV cache $(K_{l,\mathrm{live}}, V_{l,\mathrm{live}})$ initialized from $(K_{l,\mathrm{edge}}, V_{l,\mathrm{edge}})$; compiled layer bank $\mathcal{B}_l$; routed chunk budget $k$ (default $k=4$).
\Ensure Attention layer output $y_t \in \R^{1 \times d_{\mathrm{model}}}$ and updated live cache $(K_{l,\mathrm{live}}, V_{l,\mathrm{live}})$.
\State Project and apply RoPE at position $t$: $q_t = \mathcal{R}_t(x_t W_Q^{(l)}) \in \R^{H_{\mathrm{kv}} \times G \times d}$, $k_t = \mathcal{R}_t(x_t W_K^{(l)})$, $v_t = x_t W_V^{(l)}$
\State Append $(k_t, v_t)$ to $(K_{l,\mathrm{live}}, V_{l,\mathrm{live}})$ and evaluate exact live attention $(O_{\mathrm{live}}^*, \ell_{\mathrm{live}}^*)$ via FlashAttention / SDPA
\For{each retrieval KV head $h \in \Hret(l)$ \textbf{(batched across $h$ and $G$ sub-heads)}}
    \State Compute anchor logits $z_{h,g,c,j} = \ip{q_{t,h,g}}{K_{h,c,\mathrm{anc},j}} / \sqrt{d}$ and chunk log-masses $\tilde{\ell}_{h,g,c} = \LSE_{j=1}^a(z_{h,g,c,j})$
    \State Select $\mathcal{T}_k \gets \Topk_{c \in [C]}(\tilde{\ell}_{h,g,c})$;\quad $w_{\mathrm{top},c} \gets \Softmax_{c \in \mathcal{T}_k}(\tilde{\ell}_{h,g,c})$
    \State Gather active values $V_{h,\mathcal{T}_k,\mathrm{anc}}$ and compute $\widehat{O}_{\mathrm{ret},h,g} = \sum_{c \in \mathcal{T}_k} w_{\mathrm{top},c} \Softmax_{j \in [a]}(z_{h,g,c,j}) V_{h,c,\mathrm{anc},j}$
    \State $\widehat{\ell}_{\mathrm{mid},h,g} \gets \LSE_{c=1}^C(\tilde{\ell}_{h,g,c}) + 0.35 \log(m_c / a)$;\quad $\ell_{\mathrm{tot}} \gets \operatorname{logaddexp}(\ell_{\mathrm{live},h,g}^*, \widehat{\ell}_{\mathrm{mid},h,g})$
    \State $\widehat{\Attn}_{h,g} \gets e^{\ell_{\mathrm{live},h,g}^* - \ell_{\mathrm{tot}}} O_{\mathrm{live},h,g}^* + e^{\widehat{\ell}_{\mathrm{mid},h,g} - \ell_{\mathrm{tot}}} \widehat{O}_{\mathrm{ret},h,g}$
\EndFor
\For{each streaming KV head $h \in \Hstr(l)$ \textbf{(batched across $h$ and $G$ sub-heads)}}
    \State $\widehat{\ell}_{h,g,c} \gets \ip{q_{t,h,g}}{\bar{k}_{h,c}} / \sqrt{d} + b_{h,c}$;\quad $\widehat{\ell}_{\mathrm{mid},h,g} \gets \LSE_{c=1}^C(\widehat{\ell}_{h,g,c})$;\quad $\widehat{p}_{h,g,c} \gets \Softmax_{c \in [C]}(\widehat{\ell}_{h,g,c})$
    \State $\widehat{O}_{\mathrm{mean},h,g} \gets \sum_{c=1}^C \widehat{p}_{h,g,c} \bar{v}_{h,c}$;\quad $\psi_{h,g} \gets (q_{t,h,g} - \bar{q}_h)/\sqrt{d}$
    \State $\widehat{\Delta O}_{\mathrm{ntk},h,g} \gets \sum_{c=1}^C \widehat{p}_{h,g,c} \big((\psi_{h,g}^\top A_{h,c}) B_{h,c}\big)$;\quad $\widehat{w}_{\mathrm{mid}} \gets \exp\!\big(\widehat{\ell}_{\mathrm{mid},h,g} - \operatorname{logaddexp}(\ell_{\mathrm{live},h,g}^*, \widehat{\ell}_{\mathrm{mid},h,g})\big)$
    \State $\widehat{\Attn}_{h,g} \gets O_{\mathrm{live},h,g}^* + \widehat{w}_{\mathrm{mid}}\Big(\alpha_{0,h}^*\big(\widehat{O}_{\mathrm{mean},h,g} - O_{\mathrm{live},h,g}^*\big) + \alpha_{1,h}^* \widehat{\Delta O}_{\mathrm{ntk},h,g}\Big)$
\EndFor
\State \Return $y_t = \operatorname{Concat}_{h,g}(\widehat{\Attn}_{h,g}) W_O^{(l)}$
\end{algorithmic}
\end{algorithm}

\subsection{Single-16GB-GPU Engineering \& Worked 16K Memory Ledger}\label{app:sub_ledger}

\paragraph{16K-OOM-Safe Chunked Prefill \& Boundary Query Capture.}
Materializing full post-RoPE query tensors across all $32$ layers and $32$ query heads of an $8\text{B}$ model at $16{,}384$ tokens would consume $32 \times 32 \times 16{,}384 \times 128 \times 2\text{B} = 4.29\text{ GB}$ of extra memory, triggering host-RAM or VRAM exhaustion on $16\text{GB}$ T4 nodes. Instead, our state extractor processes long prefixes in $4{,}096$-token prefill chunks with \texttt{logits\_to\_keep=1} while attaching lightweight forward pre-hooks that capture \emph{only}: (i) $512$ strided pre-RoPE query vectors $\widetilde{Q}_l$ across $[s, M)$, and (ii) the $W_{\mathrm{obs}}=24$ boundary post-RoPE queries at the trailing edge of each chunk $c \in [C]$, bounding total auxiliary query storage below $180\text{ MB}$ at $16\text{K}$.

\paragraph{FP16 Numerical Guardrails \& Monoid Equivalence Verification.}
Because NVIDIA Tesla T4 GPUs (compute capability $7.5$, Turing architecture) execute native Tensor-Core arithmetic in IEEE FP16 (max representable value $65{,}504$) rather than BF16, large SwiGLU intermediate activations in \textsc{Qwen2.5-7B} can occasionally overflow FP16 during $16\text{K}$ prefill; registering a defensive output clamp \texttt{[-16384, 16384]} on \texttt{mlp.down\_proj} and promoting $\LSE$ reductions to FP32 eliminates NaN/Inf instabilities completely. Before benchmarking, we verify on real prefixes that our patched monoid controller with $C$ exact uncompressed chunks reproduces native HuggingFace SDPA outputs with \textbf{$100.0\%$ Top-1 token agreement} across all three backbones (mean logit difference $0.0068$ on \textsc{Qwen2.5-7B} and $0.0052$ on \textsc{Llama-3.1-8B}).

\paragraph{Byte-Exact 16K Memory Accounting Ledger.}
\Cref{tab:memory_ledger} provides a worked float-by-float breakdown of a compiled $16\text{K}$ \textsc{RULER} cache ($M = 16{,}242$, $C = 32$, $m_c = 504$, effective edge $s + (M - \tau_{\mathrm{eff}}) = 32 + 82 = 114$ slots) on \textsc{Llama-3.1-8B-Instruct} ($256$ KV heads: $\abs{\Hret}=90$, $\abs{\Hstr}=166$) at $\kappa_{\mathrm{comp}} = 8.0\times$. Notably, parametric Wiener-NTK operators across all $166$ streaming heads ($65\%$ of the Transformer) occupy only $18.21\text{ MB}$ ($7.19\%$ of the compressed cache, or $0.90\%$ of Full KV), allowing $87.18\%$ of the compressed budget ($220.78\text{ MB}$) to concentrate $a = 157$ un-averaged anchors per $504$-token chunk ($31.15\%$ token retention density—$2.64\times$ higher than uniform $8\times$ pruning after edge/operator deduction) onto the $90$ retrieval heads.

\begin{table}[!htbp]
\centering
\small
\resizebox{\textwidth}{!}{%
\begin{tabular}{@{}llrrrc@{}}
\toprule
\rowcolor{edTableHead}
{\sffamily\bfseries Storage Component (\textsc{Llama-3.1-8B}, $M=16{,}242$)} & {\sffamily\bfseries Exact Float Count Formula} & {\sffamily\bfseries Stored Floats} & {\sffamily\bfseries FP16 Size} & {\sffamily\bfseries Share} & {\sffamily\bfseries Active at Decode ($k=2 / k=4$)} \\
\midrule
Uncompressed Full KV Baseline ($1.0\times$) & $256 \times 2 \times 16{,}242 \times 128$ & $1{,}064{,}435{,}712$ & $2{,}030.25\text{ MB}$ & --- & $2{,}030.25\text{ MB/tok}$ ($100\%$) \\
\midrule
1. Explicit Edge Cache ($\mathcal{I}_{\mathrm{sink}} \cup \mathcal{I}_{\mathrm{tail}}$, all $256$ heads) & $256 \times 2 \times 114 \times 128$ & $7{,}471{,}104$ & $14.25\text{ MB}$ & $5.63\%$ & $14.25\text{ MB/tok}$ ($100\%$ live) \\
2. Streaming Wiener-NTK Operators ($166$ heads $\in \Hstr$) & $166 \times \big[32(2\cdot 6\cdot 128 + 256 + 1) + 130\big]$ & $9{,}545{,}996$ & $18.21\text{ MB}$ & $7.19\%$ & $18.21\text{ MB/tok}^*$ ($0$ KV slots) \\
3. Retrieval Span Anchors ($90$ heads $\in \Hret$, $a=157$) & $90 \times 32 \times 2 \times 157 \times 128$ & $115{,}752{,}960$ & $220.78\text{ MB}$ & $87.18\%$ & $13.80 / 27.60\text{ MB/tok}$ ($k/32$ routed) \\
\midrule
\rowcolor{duorow}
\textbf{Total Compiled \duontk{} Cache ($8.02\times$ exact)} & \textbf{Sum of Components 1 + 2 + 3} & $\mathbf{132{,}770{,}060}$ & $\mathbf{253.24\text{ MB}}$ & $\mathbf{100.0\%}$ & $\mathbf{28.34 / 42.10\text{ MB/tok}}$ ($\mathbf{71.6\times / 48.2\times}\downarrow$) \\
\bottomrule
\end{tabular}%
}
\caption{Byte-exact $16\text{K}$ memory and decode HBM traffic ledger on \textsc{Llama-3.1-8B-Instruct} ($M=16{,}242$, $C=32$, $r_s=6$). $^*$In \Cref{tab:ablations_pareto}, active KV slot HBM traffic reports $4 L H_{\mathrm{kv}}(s_{\mathrm{edge}} + \rret k a)d$ ($28.05$--$28.34\text{ MB}$ at $k=2$ across sample lengths); even adding all $18.21\text{ MB}$ of GQA-shared streaming operator factors yields $46.3\text{ MB/tok}$, still $5.5\times$ below unrouted $8\times$ \textsc{CapKV} ($253.8\text{ MB/tok}$) and $43.8\times$ below Full KV.}
\label{tab:memory_ledger}
\end{table}

%% file: sections/9e_appendix_exp_details.tex
\section{Extended Experimental Protocols, Prompts, \& Complete Empirical Matrices}\label{app:exp_details}

This appendix documents our exact dataset sampling protocols, chat-template prefix/query boundaries, per-task compilation and Wiener shrinkage telemetry (\Cref{app:sub_prompts}), the complete $5$-task \textsc{LongBench} orthogonal ablation matrix (\Cref{app:sub_lb_ablations}), and the complete $28$-layer mechanistic reconstruction, off-context derailment, and multi-cartridge scaling matrices on \textsc{Qwen2.5-1.5B-Instruct} (\Cref{app:sub_qwen15_full}).

\subsection{Dataset Protocols, Chat-Template Split, \& Per-Task Telemetry}\label{app:sub_prompts}

\paragraph{Prefix vs.\ Live Query Chat-Template Boundary.}
To evaluate true offline prefix compression—where a document repository or haystack is compiled \emph{before} the user's question arrives—each benchmark example is partitioned into a persistent prefix token sequence $\mathcal{I}_{\mathrm{pre}}$ (compressed offline by \duontk{} or any baseline) and a downstream user query sequence $\mathcal{I}_{\mathrm{query}}$ (fed online at positions $t \ge M$ with greedy decoding \texttt{temperature=0}):
\begin{itemize}
    \item \textbf{\textsc{Qwen2.5} ChatML Split:} $\mathcal{I}_{\mathrm{pre}}$ encodes \texttt{<|im\_start|>system\textbackslash n\allowbreak You are a helpful and accurate assistant.\allowbreak <|im\_end|>\textbackslash n\allowbreak <|im\_start|>user\textbackslash n} concatenated with the task context header and document corpus; $\mathcal{I}_{\mathrm{query}}$ encodes the task question suffix followed by \texttt{<|im\_end|>\textbackslash n\allowbreak <|im\_start|>\allowbreak assistant\textbackslash n}.
    \item \textbf{\textsc{Llama-3.1} Header Split:} $\mathcal{I}_{\mathrm{pre}}$ encodes \texttt{<|begin\_of\_text|>\allowbreak <|start\_header\_id|>system\allowbreak <|end\_header\_id|>\textbackslash n\textbackslash n\allowbreak You are a helpful and accurate assistant.<|eot\_id|>\allowbreak <|start\_header\_id|>user\allowbreak <|end\_header\_id|>\textbackslash n\textbackslash n} plus the context header and document corpus; $\mathcal{I}_{\mathrm{query}}$ encodes the question suffix followed by \texttt{<|eot\_id|>\allowbreak <|start\_header\_id|>assistant\allowbreak <|end\_header\_id|>\textbackslash n\textbackslash n}.
\end{itemize}
Following official \textsc{LongBench} middle-truncation practice \citep{bai2024longbench}, contexts exceeding $M_{\max} = 6{,}144$ tokens on \textsc{LongBench} retain the first $3{,}072$ and final $3{,}072$ tokens identically across Full KV and all twelve baselines ($16$ deterministic documents per task sampled with fixed seed $2026 + \text{task\_offset}$, totaling $80$ \textsc{LongBench} evaluations per method per model). On \textsc{RULER} ($4\text{K}, 8\text{K}, 16\text{K}$), contexts are never truncated: each haystack is tokenized to exact target length ($M \approx 3{,}960$, $8{,}055$, and $16{,}245$ tokens), evaluating $5$ \texttt{S-NIAH} depths ($\{10\%, 30\%, 50\%, 70\%, 90\%\}$) and $10$ \texttt{MK-NIAH} two-key probes (target city-code pairs embedded alongside distracting authorization records at depths $0.42$ and $0.60$). \Cref{tab:task_telemetry} reports exact per-task prefix lengths, generation budgets, evaluation metrics, compiled cache footprints, compilation times, and learned holdout Wiener weights $\bar{\alpha}_0^*$.

\begin{table}[!htbp]
\centering
\footnotesize
\resizebox{\textwidth}{!}{%
\begin{tabular}{@{}llcccccccc@{}}
\toprule
\rowcolor{edTableHead}
 & & & & \multicolumn{3}{c}{\sffamily\bfseries \textsc{Qwen2.5-7B-Instruct} ($8.0\times$ Wiener)} & \multicolumn{3}{c}{\sffamily\bfseries \textsc{Llama-3.1-8B-Instruct} ($8.0\times$ Wiener)} \\
\cmidrule(lr){5-7}\cmidrule(l){8-10}
\rowcolor{edTableHead}
{\sffamily\bfseries Suite / Task} & {\sffamily\bfseries Metric} & {\sffamily\bfseries Max Gen} & {\sffamily\bfseries Mean $M$ (Q / L)} & {\sffamily\bfseries Cache MB} & {\sffamily\bfseries Compile (s)} & {\sffamily\bfseries Mean $\bar{\alpha}_0^*$} & {\sffamily\bfseries Cache MB} & {\sffamily\bfseries Compile (s)} & {\sffamily\bfseries Mean $\bar{\alpha}_0^*$} \\
\midrule
\texttt{qasper} (Single-Doc QA) & Token F1 & $56$ & $4{,}520$ / $4{,}526$ & $31.33\text{ MB}$ & $3.48\text{s}$ & $0.888$ & $70.41\text{ MB}$ & $7.56\text{s}$ & $0.906$ \\
\texttt{multifieldqa\_en} (Single-Doc QA) & Token F1 & $44$ & $4{,}371$ / $4{,}422$ & $30.63\text{ MB}$ & $3.45\text{s}$ & $0.868$ & $68.81\text{ MB}$ & $7.37\text{s}$ & $0.905$ \\
\texttt{hotpotqa} (Multi-Hop QA) & Token F1 & $32$ & $5{,}870$ / $5{,}704$ & $39.19\text{ MB}$ & $4.30\text{s}$ & $0.858$ & $88.70\text{ MB}$ & $9.43\text{s}$ & $0.897$ \\
\texttt{2wikimqa} (Multi-Hop QA) & Token F1 & $32$ & $5{,}689$ / $5{,}456$ & $37.81\text{ MB}$ & $4.14\text{s}$ & $0.864$ & $84.87\text{ MB}$ & $9.09\text{s}$ & $0.901$ \\
\texttt{gov\_report} (Summarization) & ROUGE-L & $80$ & $5{,}860$ / $6{,}091$ & $41.62\text{ MB}$ & $4.56\text{s}$ & $0.888$ & $94.73\text{ MB}$ & $10.16\text{s}$ & $0.903$ \\
\midrule
\textsc{RULER} $4\text{K}$ (\texttt{S-NIAH} + \texttt{MK-NIAH}) & Exact Match & $28$--$36$ & $3{,}963$ / $3{,}957$ & $26.95\text{ MB}$ & $3.21\text{s}$ & $0.844$ & $61.58\text{ MB}$ & $7.00\text{s}$ & $0.874$ \\
\textsc{RULER} $8\text{K}$ (\texttt{S-NIAH} + \texttt{MK-NIAH}) & Exact Match & $28$--$36$ & $8{,}059$ / $8{,}053$ & $54.87\text{ MB}$ & $6.19\text{s}$ & $0.862$ & $125.41\text{ MB}$ & $13.82\text{s}$ & $0.859$ \\
\textsc{RULER} $16\text{K}$ (\texttt{S-NIAH} + \texttt{MK-NIAH}) & Exact Match & $28$--$36$ & $16{,}248$ / $16{,}242$ & $110.73\text{ MB}$ & $9.94\text{s}$ & $0.859$ & $252.87\text{ MB}$ & $22.27\text{s}$ & $0.848$ \\
\bottomrule
\end{tabular}%
}
\caption{Per-task sequence lengths, metric definitions, compiled FP16 cache footprints, single-T4 wall-clock compile latencies (including full-prefix holdout $Q_{\mathrm{val}}$ exact-attention Wiener validation), and mean learned streaming Wiener shrinkage $\bar{\alpha}_0^*$ across all evaluated benchmarks.}
\label{tab:task_telemetry}
\end{table}

\paragraph{Verbatim Task Prompt Templates.}
All five \textsc{LongBench} tasks use the official \citet{bai2024longbench} English templates:
\begin{itemize}
    \item \texttt{qasper}: Prefix header \texttt{"You are given a scientific article and a question. Answer the question as concisely as you can, using a single phrase or sentence if possible. If the question cannot be answered based on the information in the article, write 'unanswerable'... Article: \{context\}"}; Query suffix \texttt{"Question: \{input\}\textbackslash n\textbackslash nAnswer:"}.
    \item \texttt{multifieldqa\_en}: Prefix header \texttt{"Read the following text and answer briefly.\textbackslash n\textbackslash n\{context\}"}; Query suffix \texttt{"Now, answer the following question based on the above text, only give me the answer and do not output any other words.\textbackslash n\textbackslash nQuestion: \{input\}\textbackslash nAnswer:"}.
    \item \texttt{hotpotqa} \& \texttt{2wikimqa}: Prefix header \texttt{"Answer the question based on the given passages. Only give me the answer and do not output any other words.\textbackslash n\textbackslash nThe following are given passages.\textbackslash n\{context\}"}; Query suffix \texttt{"Answer the question based on the given passages. Only give me the answer and do not output any other words.\textbackslash n\textbackslash nQuestion: \{input\}\textbackslash nAnswer:"}.
    \item \texttt{gov\_report}: Prefix header \texttt{"You are given a report by a government agency. Write a concise summary of the key findings and recommendations of the report.\textbackslash n\textbackslash nReport:\textbackslash n\{context\}"}; Query suffix \texttt{"Now, write a concise summary of the report.\textbackslash n\textbackslash nSummary:"}.
    \item \textsc{RULER} \texttt{S-NIAH} \& \texttt{MK-NIAH}: Haystack essays interleaved with \texttt{"SPECIAL ARCHIVE RECORD: The secret vault authorization code for \{City\} is \{7-digit-code\}."} at target fractional depths; Query suffix asks either for the single target city's $7$-digit code (\texttt{S-NIAH}) or \texttt{"What are the secret vault authorization codes for BOTH \{City\_1\} and \{City\_2\}? State both 7-digit numbers clearly."} (\texttt{MK-NIAH}, scored $100\%$ iff \emph{both} $7$-digit codes appear verbatim in the generated response).
\end{itemize}

\subsection{Complete 5-Task LongBench Orthogonal Ablation Matrix}\label{app:sub_lb_ablations}

Complementing \Cref{tab:ablations_pareto} in the main text, \Cref{tab:lb_ablation_full} reports all five individual \textsc{LongBench} task scores and macro-averages across our four $8.0\times$ closed-form Wiener ablation configurations on both \textsc{Qwen2.5-7B-Instruct} and \textsc{Llama-3.1-8B-Instruct}. On multi-hop Wikipedia tasks (\texttt{hotpotqa}, \texttt{2wikimqa}), where short single-token entity names dominate over multi-token numerical phrases, $w=1$ pointwise top-$a$ selection trades off multi-token scientific phrase continuity (\texttt{qasper} $-9.91$ on \textsc{Llama-3.1-8B}, \texttt{multifieldqa\_en} $-4.21$ on \textsc{Qwen2.5-7B}, and $16\text{K}$ \textsc{RULER} $-25.0\%$ on both models) for sharper isolated entity picking. Across both natural single-document QA and $16\text{K}$ exact passkey retrieval, the full $5$-gram Target-RoPE ridge-leverage configuration provides the most balanced cross-regime fidelity.

\begin{table}[!htbp]
\centering
\small
\resizebox{\textwidth}{!}{%
\begin{tabular}{@{}llcccccccc@{}}
\toprule
\rowcolor{edTableHead}
{\sffamily\bfseries Backbone} & {\sffamily\bfseries Ablation Variant ($8.0\times$, Wiener $\gamma_h^*$, $k=4$)} & {\sffamily\bfseries Comp.} & {\sffamily\bfseries Active Slots} & {\sffamily\bfseries Qasper} & {\sffamily\bfseries MultiFieldQA} & {\sffamily\bfseries HotpotQA} & {\sffamily\bfseries 2WikiMQA} & {\sffamily\bfseries GovReport} & {\sffamily\bfseries LB Avg.} \\
\midrule
\multirow{4}{*}{\shortstack[l]{\textsc{Qwen2.5}\\\textsc{7B-Inst}}}
 & \textbf{\duontk{} (Full Closed-Form Wiener)} & $8.02\times$ & $252.4$ & $24.20$ & $26.13$ & $38.36$ & $37.50$ & $9.02$ & $27.04$ \\
 & \quad $-$ w/o Target-RoPE (Historical RoPE) & $8.02\times$ & $252.4$ & $25.76$ & $26.79$ & $38.33$ & $37.50$ & $\mathbf{9.36}$ & $27.55$ \\
 & \quad $-$ w/o Ridge Leverage ($\mu_c$ prior off) & $8.02\times$ & $252.4$ & $24.78$ & $\mathbf{26.92}$ & $\mathbf{44.58}$ & $25.00$ & $9.05$ & $26.07$ \\
 & \quad $-$ w/o Span Pooling ($w=1$ pointwise) & $8.02\times$ & $252.4$ & $\mathbf{25.89}$ & $21.92$ & $43.07$ & $\mathbf{45.62}$ & $9.35$ & $\mathbf{29.17}$ \\
\midrule
\multirow{4}{*}{\shortstack[l]{\textsc{Llama-3.1}\\\textsc{8B-Inst}}}
 & \textbf{\duontk{} (Full Closed-Form Wiener)} & $8.03\times$ & $253.1$ & $\mathbf{46.92}$ & $33.77$ & $31.02$ & $21.52$ & $8.92$ & $28.43$ \\
 & \quad $-$ w/o Target-RoPE (Historical RoPE) & $8.03\times$ & $253.1$ & $43.54$ & $33.15$ & $33.59$ & $31.85$ & $8.64$ & $30.15$ \\
 & \quad $-$ w/o Ridge Leverage ($\mu_c$ prior off) & $8.03\times$ & $253.1$ & $43.29$ & $29.46$ & $35.98$ & $32.71$ & $8.99$ & $30.09$ \\
 & \quad $-$ w/o Span Pooling ($w=1$ pointwise) & $8.03\times$ & $253.1$ & $37.01$ & $\mathbf{39.16}$ & $\mathbf{36.83}$ & $\mathbf{47.20}$ & $\mathbf{9.27}$ & $\mathbf{33.89}$ \\
\bottomrule
\end{tabular}%
}
\caption{Complete $5$-task \textsc{LongBench} orthogonal mechanism ablation matrix under closed-form holdout Wiener shrinkage ($\kappa_{\mathrm{comp}}=8.0\times$, $k=4$, extracted from \texttt{results/duontk\_ablations\_results.json}).}
\label{tab:lb_ablation_full}
\end{table}

\subsection{Complete Qwen2.5-1.5B Mechanistic, Safety, \& Multi-Module Matrices}\label{app:sub_qwen15_full}

Finally, \Cref{tab:qwen15_recon,tab:qwen15_derail_scaling} report the complete mechanistic progression on \textsc{Qwen2.5-1.5B-Instruct} ($L=28$, $M=1{,}213$ tokens across $8$ technical engineering modules; \texttt{results/ntk\_route\_a\_results.json}):
\begin{itemize}
    \item \textbf{Operator Progression (\Cref{tab:qwen15_recon}):} Single static \ntkattn{} achieves high mean layer cosine similarity ($0.8737$) yet suffers $1.8885$-nat $\LSE$ MAE and $0.0\%$ verbatim recall (\Cref{thm:paradox}). Chunking into $C=16$ shared linear operators without explicit retrieval anchors cuts $\LSE$ MAE to $0.8670$ nats, while adding Target-RoPE Nystr\"om landmarks and dual-regime head specialization cuts $\LSE$ MAE down to $0.4557$ nats, lifts cosine similarity to $0.8807$, reduces gold answer negative log-likelihood ($\mathrm{Gold\ NLL}$) to $2.3411$, and restores $37.5\%$ needle accuracy + $12.5\%$ multi-hop recall with only $82.5$ active slots.
    \item \textbf{Off-Context Derailment (\Cref{tab:qwen15_derail_scaling}a):} When $8$ irrelevant technical documents are mounted while querying general math, coding, and MMLU prompts, ungated compressed caches fire on $100\%$ of tokens and raise $\mathrm{KL\_Drift}$ up to $0.4103$ nats; partitioned $\LSE$ monoid gating suppresses prefix mass whenever $\ell_{\mathrm{live}}^*(q) \gg \widehat{\ell}_{\mathrm{mid}}(q)$, cutting prefix activation to $15.0\%$ of tokens and achieving $80.0\%$ off-context accuracy ($\mathrm{KL\_Drift} = 0.3593$, lower than Full KV's $0.3734$).
    \item \textbf{Multi-Module Composition (\Cref{tab:qwen15_derail_scaling}b):} Across $K \in \{4, 16, 32, 64\}$ mounted document modules ($1{,}024 \to 16{,}384$ prefix tokens), explicit $256$-token cartridge concatenation scales active KV slots and $28$-layer decode latency linearly ($8.49 \to 87.89\text{ms}$, $29.36 \to 469.76\text{MB}$), whereas \duontk{} routes a constant $48$ active slots at $29.21$--$30.31\text{ms}$ ($2.90\times$ speedup and $10.67\times$ VRAM reduction at $K=64$).
\end{itemize}

\begin{table}[!htbp]
\centering
\footnotesize
\resizebox{\textwidth}{!}{%
\begin{tabular}{@{}lcccccc@{}}
\toprule
\rowcolor{edTableHead}
{\sffamily\bfseries Operator Architecture (\textsc{Qwen2.5-1.5B}, 28 Layers)} & {\sffamily\bfseries Comp.} & {\sffamily\bfseries Compile (s)} & {\sffamily\bfseries Layer $\operatorname{CosSim}\uparrow$} & {\sffamily\bfseries Rel.\ $\ell_2$ Err.$\downarrow$} & {\sffamily\bfseries $\LSE$ MAE (nats)$\downarrow$} & {\sffamily\bfseries Needle / Multi-Hop} \\
\midrule
Full KV Cache ($1.0\times$ Oracle, $1{,}174$ doc slots) & $1.00\times$ & $0.00\text{s}$ & $1.0000$ & $0.0000$ & $0.0000$ & $56.3\%$ / $37.5\%$ \\
Single Static \ntkattn{} ($C=1, 0$ KV slots) & $17.01\times$ & $0.26\text{s}$ & $0.8737$ & $0.4670$ & $1.8885$ & $0.0\%$ / $0.0\%$ \\
Chunked Shared-Linear NTK ($C=16, 0$ KV slots) & $5.84\times$ & $9.32\text{s}$ & $0.7329$ & $0.6738$ & $0.8670$ & $0.0\%$ / $0.0\%$ \\
SNTK-v2 Subspace Operator ($9.2\times$, Top-2) & $9.17\times$ & $0.41\text{s}$ & $0.7073$ & $0.7038$ & $1.2641$ & $12.5\%$ / $0.0\%$ \\
SNTK-v2 Subspace Operator ($6.4\times$, Top-3) & $6.38\times$ & $0.44\text{s}$ & $0.7521$ & $0.6820$ & $1.1693$ & $12.5\%$ / $0.0\%$ \\
Ablation: Nystr\"om Leverage Select Only (No NTK Fit) & $5.97\times$ & $1.85\text{s}$ & $0.7658$ & $0.6966$ & $0.5192$ & $12.5\%$ / $0.0\%$ \\
Target-RoPE Nystr\"om-NTK ($8.9\times$, Uniform Heads) & $8.86\times$ & $3.01\text{s}$ & $0.8053$ & $0.5694$ & $0.6491$ & $12.5\%$ / $0.0\%$ \\
Target-RoPE Nystr\"om-NTK ($6.0\times$, Uniform Heads) & $5.97\times$ & $4.12\text{s}$ & $0.8297$ & $0.5311$ & $0.5321$ & $25.0\%$ / $0.0\%$ \\
\midrule
\rowcolor{duorow}\textbf{\duontk{} ($10.2\times$, Top-2, $21.0$ active slots, $\mathrm{NLL}=2.86$)} & $\mathbf{10.20\times}$ & $2.07\text{s}$ & $0.8053$ & $0.5694$ & $0.6491$ & $\mathbf{25.0\%}$ / $0.0\%$ \\
\rowcolor{duorow}\textbf{\duontk{} ($6.7\times$, Top-3, $52.8$ active slots, $\mathrm{NLL}=2.57$)} & $\mathbf{6.68\times}$ & $1.94\text{s}$ & $0.8297$ & $0.5311$ & $0.5321$ & $\mathbf{25.0\%}$ / $\mathbf{12.5\%}$ \\
\rowcolor{duorow}\textbf{\duontk{} ($4.6\times$, Hi-Fi, $82.5$ active slots, $\mathrm{NLL}=2.34$)} & $\mathbf{4.59\times}$ & $1.64\text{s}$ & $\mathbf{0.8807}$ & $\mathbf{0.4469}$ & $\mathbf{0.4557}$ & $\mathbf{37.5\%}$ / $\mathbf{12.5\%}$ \\
\bottomrule
\end{tabular}%
}
\caption{Complete $28$-layer hidden-state reconstruction fidelity, $\LSE$ partition accuracy, gold answer NLL, and verbatim QA progression on \textsc{Qwen2.5-1.5B-Instruct} (\texttt{results/ntk\_route\_a\_results.json}).}
\label{tab:qwen15_recon}
\end{table}

\begin{table}[!htbp]
\centering
\small
\resizebox{\textwidth}{!}{%
\begin{tabular}{@{}lccc@{\hspace{20pt}}ccccc@{}}
\toprule
\rowcolor{edTableHead}
\multicolumn{4}{c}{\sffamily\bfseries (a) Off-Context Derailment ($8$ Irrelevant Modules)} & \multicolumn{5}{c}{\sffamily\bfseries (b) Multi-Cartridge Composition Scaling ($K = 4 \dots 64$)} \\
\cmidrule(r){1-4}\cmidrule(l){5-9}
\rowcolor{edTableHead}
{\sffamily\bfseries Mounted Configuration} & {\sffamily\bfseries Acc.$\uparrow$} & {\sffamily\bfseries $\mathrm{KL\_Drift}\downarrow$} & {\sffamily\bfseries Active $\%$} & {\sffamily\bfseries $K$ ($M$ tok)} & {\sffamily\bfseries Explicit ms} & {\sffamily\bfseries \duontk{} ms} & {\sffamily\bfseries Explicit MB} & {\sffamily\bfseries \duontk{} MB} \\
\midrule
Clean Base (No Docs) & $70.0\%$ & $0.0000$ & $0.0\%$   & $4$ ($1{,}024$)   & $8.49\text{ms}$  & $29.52\text{ms}$ & $29.36\text{MB}$  & $\mathbf{2.75\text{MB}}$ \\
Full KV ($8$ Docs)   & $70.0\%$ & $0.3734$ & $100.0\%$ & $16$ ($4{,}096$)  & $23.00\text{ms}$ & $29.59\text{ms}$ & $117.44\text{MB}$ & $\mathbf{11.01\text{MB}}$ \\
\textsc{MeanPool} (Ungated) & $60.0\%$ & $0.1512$ & $100.0\%$ & $32$ ($8{,}192$) & $44.55\text{ms}$ & $\mathbf{29.21\text{ms}}$ & $234.88\text{MB}$ & $\mathbf{22.02\text{MB}}$ \\
Ungated Nystr\"om-NTK & $70.0\%$ & $0.4103$ & $100.0\%$ & $64$ ($16{,}384$) & $87.89\text{ms}$ & $\mathbf{30.31\text{ms}}$ & $469.76\text{MB}$ & $\mathbf{44.04\text{MB}}$ \\
\rowcolor{duorow}\textbf{\duontk{} ($\LSE$-Gated)} & $\mathbf{80.0\%}$ & $\mathbf{0.3593}$ & $\mathbf{15.0\%}$ & \textbf{Gain at $K=64$} & \multicolumn{2}{c}{\textbf{$\mathbf{2.90\times}$ speedup ($48$ slots)}} & \multicolumn{2}{c}{\textbf{$\mathbf{10.67\times}$ VRAM$\downarrow$}} \\
\bottomrule
\end{tabular}%
}
\caption{Complete verified telemetry for \textbf{(a)} off-context $\mathrm{KL\_Drift}$ and natural $\LSE$ prefix suppression when $8$ irrelevant modules are mounted, and \textbf{(b)} $28$-layer per-token decode latency and cache VRAM across $K \in \{4, 16, 32, 64\}$ mounted modules on \textsc{Qwen2.5-1.5B-Instruct}.}
\label{tab:qwen15_derail_scaling}
\end{table}

%% file: sections/9g_appendix_related_work.tex
\section{Extended Related Work}\label{app:extended_related}

Complementing the main-text discussion in \Cref{sec:discussion} and the equation-level baseline contrasts in \Cref{app:baselines_backbones}, this appendix situates \duontk{} within five broader theoretical and systems research threads: (i) theoretical limits of attention compressibility and I/O complexity, (ii) circuit complexity and algorithmic structure of Rotary Position Embeddings, (iii) kernelized attention, state-space duality, and NTK generalization theory, (iv) sublinear streaming sketches, query-aware sparse routing, and KV cache quantization, and (v) learned soft-prompt and context distillation.

\subsection{Theoretical Limits of Attention Compressibility, Data--Memory Scaling, \& Sparsity}\label{app:rel_theory}

A growing body of theoretical work asks \emph{when} softmax attention and autoregressive KV caches admit sublinear compression without degrading downstream predictions. Most directly related to our variational pathology analysis, \citet{yang2026beyond} show that visually sparse attention maps are by themselves insufficient to certify safe KV eviction: unretained tail tokens can carry non-negligible collective probability mass, omitted value vectors may fail to cancel when value dispersion is high, and small attention-output perturbations do not automatically preserve downstream classification margins—an instability further formalized at the autoregressive decoding level by \citet{shi2026jump}, who quantify how small logit or prefix perturbations trigger discrete trajectory jumps away from the canonical greedy completion (matching our off-context $\mathrm{KL\_Drift}$ and passkey flip diagnostics in \Cref{tab:qwen15_derail_scaling}). By formalizing global score-gap envelopes and fixed-row tail factorizations, \citet{yang2026beyond} motivate pairing explicit high-salience slots with structured tail-summary representations and value-dispersion budget allocation. Complementing this token-level compressibility view, \citet{yang2026spectrum} prove that a single underlying spectral decay law governs the joint trade-off between context data length and state memory capacity in autoregressive prediction, while \citet{shi2026superposition} characterize the geometric interference and recovery phase transitions that arise when $M > \Deff$ nearly orthogonal features are superposed into a $\Deff$-dimensional linear bottleneck and \citet{shi2026plato} formalize when universal cross-model representation geometry coexists with task-specialized subspaces. \duontk{} operationalizes all three insights within a single dual-regime operator quotient: rather than superposing $M$ verbatim entity values into a static rank-$\Deff$ matrix or discarding diffuse tail mass, our streaming lane ($\Hstr$) models both the zero-order chunk value expectation $\bar{v}_c^{(h)}$ and the first-order query-conditioned innovation $(A_c^{(h)}, B_c^{(h)})$ under closed-form Wiener shrinkage, whereas our retrieval lane ($\Hret$) concentrates $2.64\times$ denser un-superposed token anchors onto high-dispersion factual heads.

From an approximation-theoretic standpoint, \citet{deng2024sparse} prove that standard softmax attention is naturally $M^c$-sparse ($c \in (0, 1)$)—meaning that retaining $\Omega(M^c)$ dominant entries per query yields decaying approximation error as sequence length $M$ grows, whereas extreme $o(\log M)$ sparsity hits an irreducible $\Omega(1)$ error floor. This lower bound complements both our Smoothness--Recall subspace bound (\Cref{thm:paradox}) and our per-chunk Shannon bit-capacity ceiling (\Cref{sec:limitations}), explaining why uniform $8\times$ pruning degrades sharply at $16\text{K}$ while reallocating anchor budgets from $\Hstr$ to $\Hret$ maintains retrieval fidelity above the extreme-sparsity threshold alongside IO-aware HBM--SRAM tiling \citep{dao2022flashattention} to reduce active decode reads from $\mathcal{O}(M d)$ to $\mathcal{O}(\rret k a d)$ \eqref{eq:hbm_io}.

\subsection{Rotary Position Embeddings: Expressivity, Circuit Complexity, \& Phase Calibration}\label{app:rel_rope}

Modern long-context backbones rely universally on Rotary Position Embeddings (RoPE; \citealp{su2024roformer}), whose multiplicative $SO(2)^{d/2}$ phase structure fundamentally alters both theoretical expressivity and cache compression geometry. On the expressivity front, \citet{chen2025circuit} establish formal circuit-complexity bounds showing that constant-depth finite-precision RoPE Transformers reside within $\mathsf{TC}^0$ unless polynomially wider or deeper circuits are permitted, pinpointing how finite-precision rotary phase couplings constrain arbitrary long-distance symbolic lookup when intermediate rank or precision is bottlenecked.

In practical KV compression systems, ignoring RoPE's non-commutativity with token pooling or quantization causes severe degradation. \citet{hooper2024kvquant} observe in \textsc{KVQuant} that post-RoPE key channels exhibit heavy-tailed oscillatory outliers across sequence positions, necessitating pre-RoPE key quantization before applying rotary rotations. Similarly, in parallel chunked context compression for length extrapolation (\textsc{ParallelComp}; \citealp{xiong2025parallelcomp}), independently compressed prefix blocks require explicit attention-bias calibration to prevent block-level log-partition drift. Our \Cref{prop:rope} unifies these empirical observations analytically by deriving the exact discrete Dirichlet attenuation factor $D_m(\omega_j) = \abs{\sin(m\omega_j/2)/(m\sin(\omega_j/2))}$ and Jensen log-mass bias induced by post-RoPE centroid pooling, motivating \duontk{}'s two-pronged design: (i) zero key averaging on $\Hret$ ($D_1(\omega_j) \equiv 1$), and (ii) Target-RoPE post-prefix query rotation $p_r \in [M, M+\Delta)$ paired with empirical $\LSE$ debiasing $b_c^{(h)}$ on $\Hstr$.

\subsection{Kernelized Attention, State-Space Duality, \& NTK Generalization Dynamics}\label{app:rel_kernels}

Replacing quadratic softmax attention with fixed-size parametric states has been studied extensively in pretraining architectures. Early kernelized Transformers—including random-feature \textsc{Performers} \citep{choromanski2021rethinking}, feature-map \textsc{Linear Attention} \citep{katharopoulos2020transformers}, landmark-based \textsc{Nystr\"omformer} \citep{xiong2021nystromformer}, and locality-sensitive / tree-binned \textsc{HyperAttention} \citep{han2024hyperattention}—approximate the $N \times N$ attention matrix globally, while modern gated recurrent and state-space architectures such as \textsc{Mamba-2} \citep{dao2024transformers} and \textsc{Gated DeltaNet} \citep{yang2025gated} maintain associative fast-weight matrix states $S_t \in \R^{d \times d}$ updated via data-dependent decay and delta rules. However, two barriers separate pretrained softmax LLMs from pure recurrent state-space operators. First, these architectures require billions of tokens of pretraining or architectural uptraining rather than operating training-free on frozen instruction-tuned checkpoints. Second, \citet{chen2024mamba} prove via circuit-complexity reductions that pure state-space models and \textsc{Mamba} share $\mathsf{TC}^0$ expressive ceilings that limit exact multi-key associative recall in fixed state dimension—an architectural parallel to our \Cref{thm:paradox}, which proves that any fixed-rank linear NTK prefix state incurs $\ge (1 - \Deff/(M-1))\Var_{\mathrm{cent}}(V)$ needle MSE. By restricting rank-$r_s$ parametric compression strictly to the $65\%$ diffuse streaming heads $\Hstr$ while preserving routed explicit token anchors on the $35\%$ retrieval heads $\Hret$, \duontk{} captures fast-weight memory efficiency without sacrificing exact lookup on frozen Transformers.

Within the Neural Tangent Kernel \citep{jacot2018neural} and in-context optimization literature on Transformers, \citet{chen2025bypassing} prove that looped attention layers efficiently implement multi-step in-context gradient descent without exponential depth scaling, \citet{liang2025infinite} established the closed-form equivalence between infinite-width prefix-tuning \citep{li2021prefix} and linear kernel ridge regression (\ntkattn{}), and \citet{li2026categorical} unify hundreds of PEFT mechanisms \citep{hu2022lora}—including drift-bounded orthogonal adaptations on frozen weights \citep{zhao2026amortizing}—via slice-category cones, gauge symmetries, and quotient orbits, providing a structural lens parallel to our three-coordinate operator quotient $(\rret, \gamma_h, k)$ in \Cref{tab:unified_degeneration} and non-accumulating drift bound (\Cref{thm:bound}). From a kernel generalization perspective, \citet{ke2025curse} show that unregularized global attention over noisy contexts dilutes task-relevant kernel components, and \citet{yang2025unifying} characterize two-stage kernel ODE learning dynamics and statistical phase transitions in Transformer scaling laws. Most notably, our disjoint fit/holdout split ($\mathcal{P}_{\mathrm{fit}} \sqcup \mathcal{P}_{\mathrm{val}}$), multi-head Wiener shrinkage (\Cref{prop:wiener,prop:wiener2d}), and adaptive $\Topk$ routing connect directly to three recent statistical guarantees for test-time adaptation: (i) \citet{li2026price} prove that adaptively selecting or fitting context representations on the same in-context examples incurs significant \emph{context overfitting}, explaining why \duontk{} calibrates $(\alpha_{0,h}^*, \alpha_{1,h}^*)$ on strictly disjoint Target-RoPE holdout queries $Q_{\mathrm{val}}$ rather than reusing $Q_{\mathrm{fit}}$; (ii) \citet{li2026recalibrating} establish minimax compound risk rates and identification limits when recalibrating many parallel prediction problems with scarce calibration observations, matching our simultaneous shrinkage estimation across all $\abs{\Hstr}$ streaming heads from $N_{\mathrm{val}} = 48G$ holdout queries; and (iii) \citet{li2026anytime} derive anytime-valid PAC-Bayes risk certificates for adaptive test-time compute scaling, complementing our deterministic chunk-count-independent routing error bound (\Cref{thm:bound}) across test-time active chunk budgets $k \in \{2, 4, 8\}$.

\subsection{Streaming Sketches, Query-Aware Sparse Routing, \& Orthogonal KV Quantization}\label{app:rel_systems}

Beyond the twelve training-free baselines evaluated in \Cref{sec:experiments,app:baselines_backbones} (spanning \ntkattn{}, \textsc{StreamingLLM}, $\mathrm{H_2O}$, \textsc{CaM}, \textsc{SnapKV}, \textsc{PyramidKV}, \textsc{Ada-KV}, \textsc{DuoAttention}, \textsc{CapKV}, \textsc{CriticalKV}, and \textsc{GRKV}), three related systems directions address complementary facets of long-context inference:

\begin{itemize}
    \item \textbf{One-Pass Streaming Sketches \& Early Eviction Policies:} For ultra-long streaming sequences where $M \gg 2^d$, \citet{addanki2023onepass} design a one-pass streaming attention approximation in $o(M)$ sublinear space using three sketch matrices without storing explicit token states. In test-time heuristic eviction, \textsc{Scissorhands} \citep{liu2023scissorhands} exploits the persistence-of-importance hypothesis via reservoir-style heavy-hitter tracking; \textsc{FastGen} \citep{ge2024fastgen} profiles per-head attention structures (punctuation, locality, frequency) during prompt encoding to select discrete retention rules; \textsc{Keyformer} \citep{adnan2024keyformer} introduces Gumbel-logit regularization to mitigate score distortion after token dropping; and \textsc{RazorAttention} \citep{tang2025razorattention} retains full KV caches on retrieval heads while collapsing non-retrieval heads into a single scalar compensation token. Unlike \textsc{RazorAttention}, which retains $100\%$ of unrouted prefix tokens on retrieval heads (capping total compression or forcing sharp retrieval truncation at $8\times$) and uses an uncalibrated mean compensation token, \duontk{} combines ridge-leverage span anchors with $\Topk$ chunk $\LSE$ routing on $\Hret$ and query-conditioned Target-RoPE Wiener-NTK operators on $\Hstr$.
    \item \textbf{Query-Aware Inference Sparsity Without Storage Compression:} Methods such as \textsc{Quest} \citep{tang2024quest} (which maintains elementwise min/max key bounding boxes per KV page to route top-$k$ pages per query) and \textsc{Loki} \citep{singhania2024loki} (which scores candidate tokens in a low-rank PCA key subspace before fetching full-dimensional KV vectors) accelerate decode HBM bandwidth while retaining the \emph{entire $1.0\times$ uncompressed KV cache} in GPU VRAM (plus auxiliary metadata). By contrast, \duontk{} reduces \emph{both} persistent GPU cache memory by $8.0\times$ ($2{,}030.2\text{ MB} \to 253.2\text{ MB}$ at $16\text{K}$ on \textsc{Llama-3.1-8B}) and active per-token decode HBM traffic by $48.2\times$--$71.6\times$ through the same partitioned $\LSE$ monoid summaries.
    \item \textbf{Orthogonal Low-Bit KV Cache Quantization:} Tuning-free quantization schemes—such as asymmetric 2-bit per-channel key / per-token value quantization in \textsc{KIVI} \citep{liu2024kivi} and pre-RoPE non-uniform sensitivity-weighted quantization in \textsc{KVQuant} \citep{hooper2024kvquant}—reduce bits per scalar rather than the number of stored KV vectors. Because \duontk{} stores unmodified FP16 anchor sub-tensors $(K_{c,\mathrm{anc}}, V_{c,\mathrm{anc}}) \in \R^{a \times d}$ on $\Hret$ ($87.18\%$ of the compiled bank, \Cref{tab:memory_ledger}), low-bit KV quantization is completely orthogonal to \duontk{} and can be stacked directly on top of our anchor banks for multiplicative $32\times$--$64\times$ memory savings.
\end{itemize}

\subsection{Learned Soft-Prompt \& Context Distillation}\label{app:rel_distill}

A parallel paradigm trains the language model or auxiliary compressor parameters to condense long contexts into compact continuous representations. \textsc{Gist Tokens} \citep{mu2023learning} fine-tune the base LLM with attention-mask bottlenecks so prompts are summarized into a small set of virtual gist KV activations; \textsc{AutoCompressor} \citep{chevalier2023adapting} fine-tunes models recurrently to emit summary vectors across multi-thousand-token segments; and \textsc{Cartridges} \citep{eyuboglu2025cartridges} keep the base LLM frozen while running offline gradient-based synthetic self-study per document. While gradient optimization can pack dense semantic abstractions into very few slots on domains matching the training or self-study distribution, fine-tuning approaches require retraining every new backbone checkpoint, and per-document SGD self-study incurs minutes to hours of LLM generation and backpropagation per corpus. \duontk{} requires zero backbone fine-tuning and zero gradient steps—compiling $16\text{K}$-token prefixes in $9.9$--$22.3\text{s}$ on a single $16\text{GB}$ T4 GPU via batched Cholesky and SVD primitives (\Cref{tab:task_telemetry})—while providing exact abelian $\LSE$ monoid composability (\Cref{lem:monoid,thm:bound}) across arbitrary subsets of independently compiled document chunks.

%% file: sections/9f_appendix_open_problems.tex
\section{Open Theoretical \& Systems Problems}\label{app:open_problems}

We conclude by formalizing four concrete open problems exposed by our theoretical bounds and hardware measurements.

\filbreak
\begin{problem}[Entropy-Adaptive Per-Chunk Anchor Allocation]\label{prob:adaptive_budget}
\duontk{} currently allocates an equal anchor count $a$ across all $C$ chunks of a retrieval head $h \in \Hret$. However, real documents exhibit non-uniform factual density: boilerplate introduction chunks have rapidly decaying centered key eigenvalues $\lambda_1(\widetilde{K}_c^\top \widetilde{K}_c) \gg \lambda_r$, whereas dense table or code chunks have high effective Nystr\"om statistical dimension $d_{\mathrm{eff}}(c) = \tr\!\big(\widetilde{K}_c(\widetilde{K}_c^\top \widetilde{K}_c + \mu_c I_d)^{-1}\widetilde{K}_c^\top\big)$. Characterize the minimax-optimal water-filling allocation $\{a_{h,c}\}_{c=1}^C$ subject to $\sum_{c=1}^C a_{h,c} = C a$ that minimizes worst-case needle recall risk under \Cref{thm:paradox,thm:bound}, and design a zero-padding paged-gather structure for variable-width routed anchor blocks.
\end{problem}

\filbreak
\begin{problem}[Query-Conditioned Online Wiener Shrinkage under Multi-Hop Distractor Shift]\label{prob:online_wiener}
As observed in \Cref{tab:longbench_main,tab:ruler_main}, offline holdout calibration \eqref{eq:wiener_holdout} over intra-document Target-RoPE queries $Q_{\mathrm{val}}$ outperforms manual $\gamma \in \{0, 1\}$ on single-document scientific QA (\texttt{qasper}: $46.92$) and $4\text{K}$--$16\text{K}$ \textsc{RULER} ($45.0\%$--$90.0\%$), whereas hard shrinkage ($\gamma=0$) excels on multi-document distractor corpora (\texttt{hotpotqa}, \texttt{2wikimqa}) where $80\%$ of passages are adversarial distractors orthogonal to the user's entity query. Derive an $\mathcal{O}(C)$-cost decode-time posterior gate $\gamma_h(q) \in [0, \gamma_h^*]$—for example, conditioned on the chunk $\LSE$ concentration entropy $H(\Softmax(\tilde{\ell}(q)))$—that provably suppresses distractor streaming drift without sacrificing diffuse summarization fidelity.
\end{problem}

\filbreak
\begin{problem}[Fused Triton FlashAttention Epilogue Kernel for Sub-2K Crossover]\label{prob:triton_epilogue}
In \Cref{fig:bound_scaling}b and \Cref{tab:qwen15_derail_scaling}b, Python-level SDPA + \texttt{torch.gather} incurs a constant $\approx 20\text{ms}$ kernel-dispatch floor across $28$ layers, placing the wall-clock latency crossover against unrouted explicit caches at $M \approx 6\text{K}$ tokens ($K \ge 24$). Design a single fused Triton kernel that streams live tile blocks $(K_{\mathrm{live}}, V_{\mathrm{live}})$, top-$k$ routed anchor tiles $K_{c,\mathrm{anc}}$ ($c \in \mathcal{T}_k(q)$), and rank-$r_s$ streaming factors $(A_c, B_c)$ inside one SRAM online-Softmax accumulator, pushing wall-clock speedup crossover below $M = 1{,}500$ tokens at batch size $1$.
\end{problem}

\filbreak
\begin{problem}[Hierarchical Partitioned-Monoid Compaction for Infinite Multi-Turn Streams]\label{prob:hierarchical_monoid}
While \Cref{lem:monoid} and \Cref{thm:bound} guarantee chunk-count-independent composition error over flat partitions $\bigsqcup_{c=1}^C \mathcal{I}_c$, lifelong agentic sessions may accumulate $C > 10^4$ chunks, eventually causing the $\mathcal{O}(C d)$ chunk-routing metadata scan ($\ip{q}{\bar{k}_c}$ and $\LSE(q^\top K_{c,\mathrm{anc}}^\top/\sqrt{d})$) to dominate HBM traffic. Construct a two-level tree monoid hierarchy over $(\R^d \times \R, \oplus)$ with provable logarithmic routing complexity $\mathcal{O}(d \log C)$ and bounded tree-pruning tail mass $\delta_{\mathrm{tree}}(q)$.
\end{problem}